\documentclass[letterpaper]{article} 
\usepackage{aaai2027}  
\usepackage[hyphens]{url}  
\usepackage{graphicx} 
\usepackage{natbib}  
\usepackage{caption} 
\usepackage{algorithm}
\usepackage{algorithmic}

\usepackage{newfloat}
\usepackage{amsmath}
\usepackage{amsfonts}
\usepackage{amsmath}
\usepackage{amssymb}
\usepackage{listings}
\usepackage{colortbl}

\usepackage{graphicx}  
\usepackage{booktabs}
\usepackage{tabularx}
\usepackage{multirow}
\usepackage{colortbl}
\usepackage{amsmath}
\usepackage{amssymb}

\usepackage{array}       
\usepackage{xcolor} 
\usepackage{amsmath}     

\DeclareCaptionStyle{ruled}{labelfont=normalfont,labelsep=colon,strut=off} 
\floatstyle{ruled}
\newfloat{listing}{tb}{lst}{}
\floatname{listing}{Listing}

\usepackage{booktabs}

\title{Multi-Aspect Affective Representation Enhancement for Low-Shot Single-Source Domain Generalization in Visual Emotion Recognition}
\author{
    Tingxun Liu,
    Wei Song\corresponding,
    Yanling Du
}
\affiliations{
    \textsuperscript{}College of Information Technology, Shanghai Ocean University\\

    m250752229@st.shou.edu.cn, wsong@shou.edu.cn, yldu@shou.edu.cn
}

\begin{document}

\maketitle

\begin{abstract}
Cross-Domain Visual Emotion Recognition (CDVER) is a critical yet challenging task. Existing CDVER methods typically rely on abundant labeled source-domain data or access to target-domain data for model training, limiting their applicability in new real-world scenarios. To address this limitation, we introduce Low-Shot Single-Source Domain Generalization for Visual Emotion Recognition (LSSDG-VER) task, where only a few labeled samples per class from a single source domain are available, and the model is required to generalize to multiple stylistically heterogeneous target domains without access to target-domain data. To improve the generalization performance under this setting, we propose MAARE, a Multi-Aspect Affective Representation Enhancement method for LSSDG-VER. 
The proposed method consists of an Affective Multi-Aspect Discriminative Representation Encoder (AMDRE) and an Emotion Semantic Synthesizer (ESS). 
AMDRE first initializes semantic queries using fixed semantic anchors derived from CLIP, and uses them to guide the extraction of emotion-related visual cues from six predefined aspects: human actions, objects, scenes, facial expressions, brightness, and color. This design alleviates the excessive compression of certain local affective cues in global visual representations. 
ESS employs a mixture-of-experts (MoE) mechanism to adaptively weight all aspect experts according to the input image and models dependencies between global visual semantics and aspect-specific affective semantics to enhance emotion-discriminative representations. 
Experiments across multiple target domains demonstrate that the proposed method effectively improves overall generalization under the low-shot single-source setting and achieves state-of-the-art results on SER30K and Abstract, two target domains exhibiting substantial style gaps relative to the source domain.
\end{abstract}

\section{Introduction}
\begin{figure}[t]
\centering
\includegraphics[width=1\columnwidth]{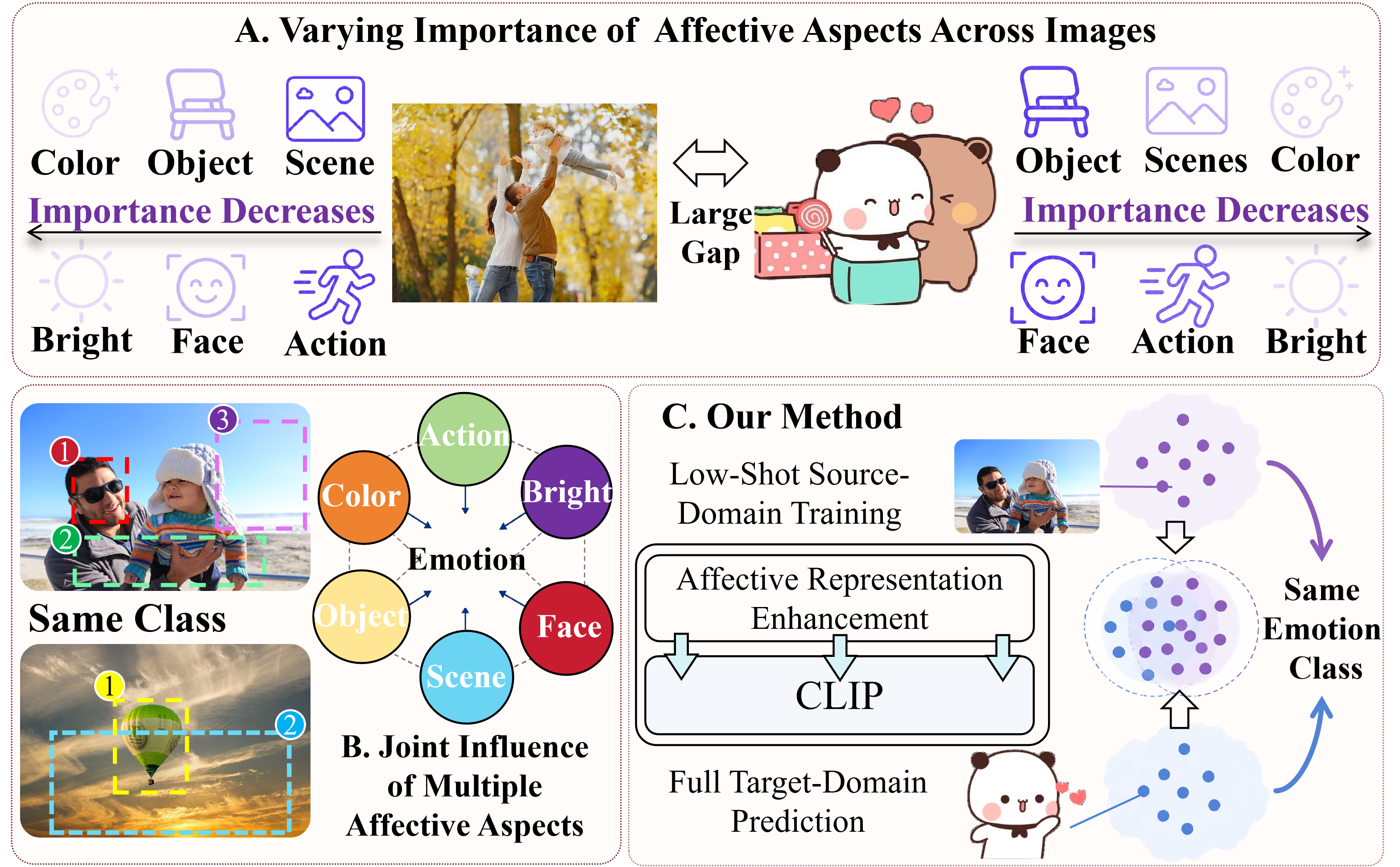}
\caption{Illustration of the variability (A) and interplay of multi-aspect affective cues (B) in CDVER and an overview of the proposed method (C), where the blue and purple regions denote visual affective representations of the same emotion class from different domains.}
\label{motivation}
\end{figure}

Visual Emotion Recognition (VER) establishes the complex relationship between visual content and human emotions \cite{a5,FI,a7,Emovit}. 
However, due to the substantial gaps in style, scene, statistical distribution among different types of images such as real-world pictures, emojis, and art paintings, supervised VER models struggle to accurately recognize emotions in unseen domains.

Cross-domain visual emotion recognition (CDVER) aims to bridge the gap between the source domain and the target domain. Specifically, domain generalization (DG) \cite{DG,DG2} learns transferable knowledge from labeled source domains without target-domain access, whereas unsupervised domain adaptation (UDA) \cite{UDA3,UDA4,UDA2cn} exploits labeled source-domain data and unlabeled target-domain data for cross-domain knowledge transfer. Nevertheless, CDVER still faces several unresolved challenges. As illustrated in Figure \ref{motivation}(A) and (B), the factors eliciting emotions in different images not only vary greatly in importance, but their joint effect on emotional expression is also highly variable.


Most existing CDVER studies assume access to abundant labeled data in the source domain. However, the difficulty of annotating affective images \cite{EmoSet} restricts the practical applicability of these methods. Under low-shot supervision, the available samples are insufficient to cover the rich attribute variations within each class, leading models to learn biased class representations. When this source-domain representation bias is compounded by target-domain style variation, models must contend not only with training-data scarcity but also with unreliable representations arising from insufficient coverage of intra-class variation, ultimately limiting their generalization performance \cite{FSDG1,OSLO}.
To this end, we introduce \textbf{Low-Shot Single-Source Domain Generalization for Visual Emotion Recognition (LSSDG-VER)}, a challenging task that extends conventional CDVER, requires learning a domain-generalizable emotion classifier from limited supervision in a single source domain during training and performs inference in target domains with diverse visual styles.

In recent years, richer and more generalized visual-semantic knowledge can be obtained through large-scale image-text contrastive pre-training, like CLIP \cite{CLIP}.
However, psychological studies suggest that emotions conveyed by visual content are often elicited by specific semantics \cite{emoyuyi,emoyuyi1}. CLIP primarily relies on global visual representations to capture holistic semantics and therefore is inadequate to characterize local and heterogeneous emotion-eliciting factors. Existing VER studies further indicate that different image regions contribute unequally to emotion perception and that relying solely on global appearance representations is insufficient \cite{feiquanju,EmoSet}. Moreover, the relevance of affective cues is input-dependent, and some cues may be uninformative or induce spurious correlations \cite{importROI,yinchumoe,duoguanxi}. Furthermore, as illustrated in Figure \ref{motivation}(B), the same emotion may also be aroused by different factors across images and is often jointly determined by the associations and semantic interactions among subjects, actions, objects, scenes, and visual attributes \cite{MASP,SceneObject,KCDP,18VSA}. Therefore, adaptively selecting informative affective cues and further modeling inter-aspect dependencies are essential for learning stable and generalizable affective representations.

Motivated by these observations, we propose MAARE, a Multi-Aspect Affective Representation Enhancement method for LSSDG-VER. The method constructs representations around six predefined semantic aspects—human actions, objects, scenes, facial expressions, brightness, and color—and organizes emotion recognition as structured aspect-wise modeling. A MoE router then assigns input-dependent weights to all aspect representations to adjust their contributions to subsequent fusion. Finally, the model captures global–aspect interactions and injects the fused aspect information into the global visual representation derived from CLIP. This design preserves the general semantic priors encoded by CLIP while strengthening emotion-discriminative representations, thereby improving generalization to stylistically distinct unseen domains.
Our main contributions are summarized as follows:

\begin{itemize}
    \item We introduce the problem of low-shot single-source domain generalization for visual emotion recognition. This setting uses only a few labeled source-domain samples per class during model training and requires the model to generalize to multiple stylistically distinct target domains.
    \item We propose MAARE, which comprises an Affective Multi-Aspect Discriminative Representation Encoder (AMDRE) and an Emotion Semantic Synthesizer (ESS). AMDRE uses semantic anchors to guide aspect-level affective-cue extraction, while ESS integrates these cues through input-dependent expert weighting and global-aspect relational fusion.  
    \item We conduct comparative evaluations under 1-shot and 5-shot settings, as well as extensive ablation studies. The experimental results demonstrate that our model improves overall generalization across multiple cross-domain datasets and establishes new state-of-the-art performance on datasets that exhibit substantial style shifts.
\end{itemize}

\section{Related Work}
\subsection{Visual Emotion Recognition}
VER inherently integrates multiple visual cues such as scene context, objects, actions, and visual style, differing from facial expression recognition that primarily focuses on local facial regions\cite{facial}. 
Prior studies have enhanced emotion representations through multi-layer semantic dependencies, scene–object relationships, and emotional attributes, confirming the importance of such cues for image emotion understanding \cite{feiquanju,SceneObject,EmoSet,MASP}. To alleviate cross-dataset distribution shifts, methods such as EmotionGAN and CycleEmotionGAN perform visual emotion domain adaptation through emotion distribution alignment and image translation, BBA extends the paradigm to source-free domain adaptation, and KCDP leverages vision–language knowledge with counterfactual augmentation for visual emotion transfer \cite{zhao2018emotiongan,zhao2019cycleemotiongan,bba,KCDP}. However, all these methods require access to unlabeled target data during adaptation, rendering them impractical for domain generalization where the target domain remains completely unseen. More recently, CLIP/VLM-based methods exploit textual semantic priors to strengthen emotion understanding via diverse prompt learning, dual-branch prompt and residual adaptation, and emotion visual instruction tuning \cite{wu2024mppclip,Emovit}; nonetheless, they still predominantly target VER under the same distribution and domain.

\subsection{Domain Generalization}
Domain generalization (DG) aims to generalize to unseen distributions without target-domain access. Most DG methods are developed for object recognition, where changes in color or texture are often treated as nuisance factors. In visual emotion recognition (VER), however, color, brightness, and scene atmosphere are themselves emotion-bearing cues, making aggressive style perturbation potentially destructive. CLIP-based vision--language alignment provides a promising basis for few-shot DG, yet prompt-learning methods such as CoOp, CoCoOp~\cite{zhou2022coop,zhou2022cocoop}, and PromptSRC~\cite{khattak2023promptsrc} may overfit the scarce source distribution and weaken CLIP’s out-of-distribution generalization~\cite{clap24}. Although recent studies explore language supervision, style-aware prompting, feature disentanglement, and meta-learning~\cite{bose2024stylip,cheng2024dpr,wen2025diverseprompt,FSDG1,OSLO}, they do not explicitly address VER with a single low-shot source domain, shared closed-set labels, and completely unseen targets.

\section{Method}

\begin{figure*}[t]
\centering
\includegraphics[width=0.99\textwidth]{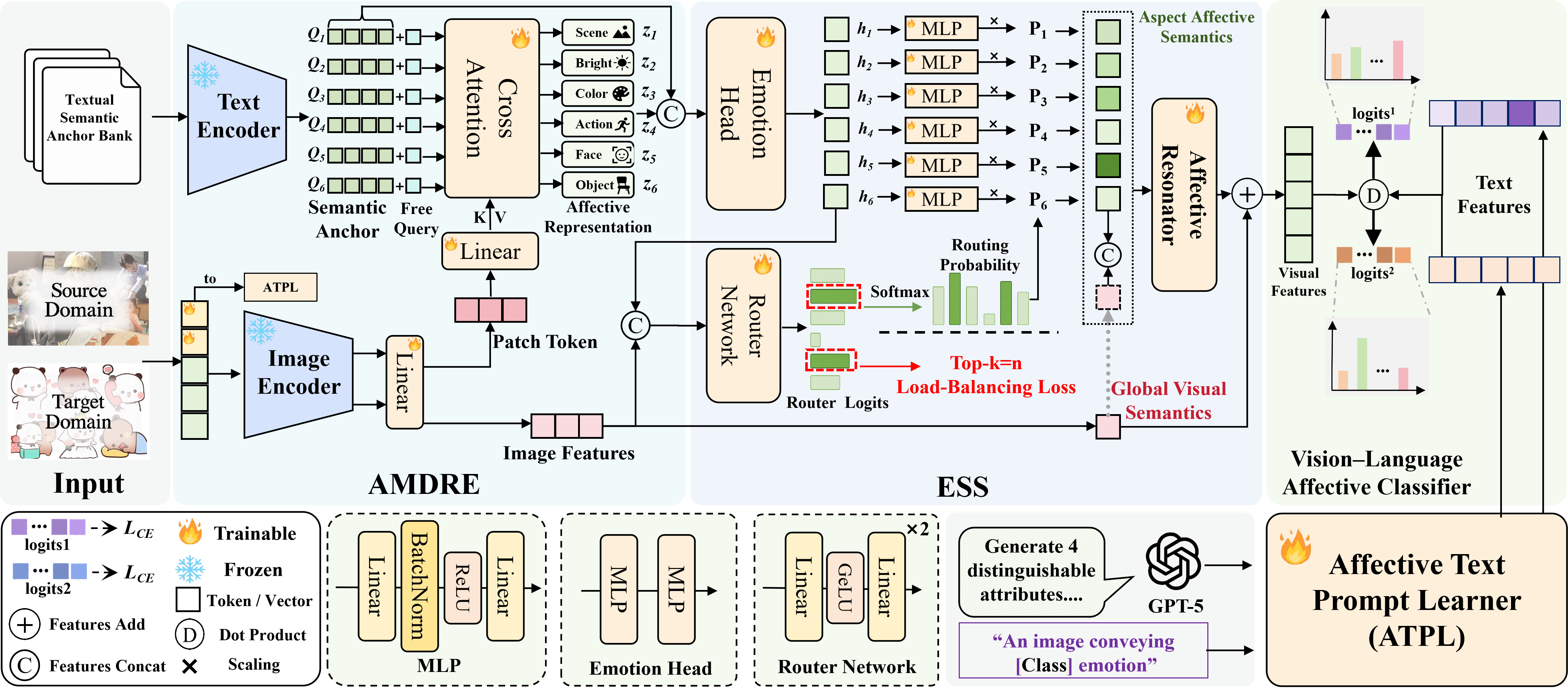} 
\caption{Overview of MAARE, encompassing AMDRE, ESS, ATPL, and a Vision‑Language Affective Classifier. Specifically, AMDRE initializes queries using CLIP’s fixed semantic anchors to guide affective-cue extraction from six aspects; ESS estimates the weights of emotional cues via MoE, while simultaneously fusing global and aspect semantics to obtain visual representations. In the text branch, the model constructs two types of prompts for each category under ATPL. Subsequently, the vision and text encoders produce image and prompt embeddings, respectively, and the classifier computes their cosine similarities to obtain emotion predictions.Target-domain images are used only for inference after training.}
\label{f2}
\end{figure*}

The overall framework of MAARE is illustrated in Figure \ref{f2}. The framework mainly consists of AMDRE and ESS, which enable cross‑domain emotion recognition on given target domains under few‑shot conditions. In addition, an Affective Text Prompt Learner (ATPL) provides attribute-enhanced text features for auxiliary supervision during training. 

\subsection{Problem Statement} 
Given a source domain dataset \(\mathcal{D}_s=\{(\mathbf x_i^s,y_i^s)\}_{i=1}^{N_s}\) containing \(C\) emotion categories and \(\mathcal{D}_t=\{(\mathbf x_j^t,y_j^t)\}_{j=1}^{N_t}\) an evaluation-only target domain, they share the same closed-set label space \(\mathcal Y_s=\mathcal Y_t\) but follow different joint distributions \(P_s(\mathbf X^s,Y^s)\neq P_t(\mathbf X^t,Y^t)\).
The goal is to train a model with only \(K\) training samples per emotion category from the labeled \(\mathcal{D}_s\), where \(K\in\{1,5\}\), and evaluate its emotion recognition performance on the unseen test samples from \(\mathcal{D}_t\).

\subsection{Affective Multi-Aspect Discriminative Representation Encoder }

\textbf{Aspect anchors and semantic queries.}
AMDRE uses six groups of aspect-specific semantic queries to guide the extraction of visual evidence related to facial expressions, objects, scenes, human actions, brightness, and color. For each aspect \(v\), the frozen CLIP text encoder \(F_t\) maps the \(m\)-th semantic description \(s_{v,m}\) into the shared vision--language embedding space, and \(\ell_2\) normalization produces the corresponding semantic anchor \(\mathbf{a}_{v,m}=\operatorname{Norm}\!\left(F_t(s_{v,m})\right)\).

To accommodate task-specific variations, each anchor $\mathbf{a}_{v,m}$ 
is augmented with a learnable residual $\boldsymbol{\delta}_{v,m}$. An 
additional free query $\mathbf{q}_v^{\mathrm{free}}$ captures affective 
evidence beyond the predefined semantics. The query group is
\begin{equation}
\mathbf{Q}_v
=
\left[
\operatorname{Norm}
\left(
\mathbf{a}_{v,1}+\boldsymbol{\delta}_{v,1}
\right);
\ldots;
\operatorname{Norm}
\left(
\mathbf{q}_v^{\mathrm{free}}
\right)
\right].
\label{eq:semantic_queries}
\end{equation}

\textbf{Shared patch-wise cross-attention.}
The projection layer $\mathbf{W}_p$ maps the raw patch features 
$\mathbf{H}_i^{\mathrm{raw}}$ from $768$ to $d=512$ dimensions:
$\mathbf{H}_i=\mathbf{H}_i^{\mathrm{raw}}\mathbf{W}_p$. All $V=6$ 
aspect branches use distinct query groups but share a multi-head 
cross-attention module to limit model capacity under low-shot supervision:
\begin{equation}
\mathbf{Z}_{i,v}
=
\operatorname{MHA}\left(
\mathbf{Q}_v,
\mathbf{H}_i,
\mathbf{H}_i
\right)
\label{eq:aspect_cross_attention}
\end{equation}

Here, $\mathbf{Z}_{i,v}\in\mathbb{R}^{(M_s+1)\times d}$ contains the 
responses of the $M_s=4$ semantic queries and one free query. A learnable 
vector $\mathbf{u}_v$ produces aggregation weights 
$\boldsymbol{\alpha}_v=\operatorname{softmax}(\mathbf{u}_v)$, yielding
\begin{equation}
\mathbf{z}_{i,v}
=
\sum_{m=1}^{M_s+1}
\alpha_{v,m}\mathbf{Z}_{i,v,m}
\label{eq:aspect_summary}
\end{equation}

To preserve aspect-specific semantics, we compute 
$\overline{\mathbf{a}}_v=
\operatorname{Norm}\left(
M_s^{-1}\sum_{m=1}^{M_s}\mathbf{a}_{v,m}
\right)$. The visual summary $\mathbf{z}_{i,v}$ and aspect anchor 
$\overline{\mathbf{a}}_v$ are concatenated and processed by the shared 
projection head $g_{\mathrm{asp}}$ to obtain the corresponding expert input:
\begin{equation}
\mathbf{h}_{i,v}
=
g_{\mathrm{asp}}\left(
\left[
\mathbf{z}_{i,v};
\overline{\mathbf{a}}_v
\right]
\right)
\label{eq:expert_input}
\end{equation}
\subsection{Emotion Semantic Synthesizer}
\textbf{Adaptive affective-cue routing.}
Given the \(V=6\) aspect representations produced by AMDRE, ESS assigns an independent expert \(E_v\) to each aspect and transforms the corresponding aspect input \(\mathbf{h}_{i,v}\) into a normalized expert representation \(\mathbf{e}_{i,v}=\operatorname{Norm}\!\left(E_v(\mathbf{h}_{i,v})\right)\), where \(v=1,\ldots,V\).
The experts do not share parameters, enabling aspect-specific transformations. The router $g_r$ takes the CLIP global feature and mean aspect representation as input:
$\mathbf{r}_i=g_r\left([\mathbf{f}_i^0;V^{-1}\sum_{v=1}^{V}\mathbf{h}_{i,v}]\right)$,
with global routing probabilities
$\mathbf{p}_i=\operatorname{softmax}(\mathbf{r}_i)$.
It selects
$\mathcal{S}_i=\operatorname{TopK}(\mathbf{r}_i,k)$,
where $k=2$ by default, and locally normalizes the selected logits as
$\pi_{i,v}=\exp(r_{i,v})/\sum_{j\in\mathcal{S}_i}\exp(r_{i,j})$.
The resulting sparse representation
$\mathbf{e}_i^{\mathrm{sp}}=\sum_{v\in\mathcal{S}_i}\pi_{i,v}\mathbf{e}_{i,v}$
provides fusion-level supervision and routing statistics to encourage expert specialization.

Top-\(k\) selection is used only for auxiliary supervision and load statistics during training. The fusion path used for final prediction always retains all expert representations and weights them using the global routing probabilities; inference therefore uses dense expert aggregation.
\begin{equation}
\widetilde{\mathbf{e}}_{i,v}
=
p_{i,v}\mathbf{e}_{i,v}
\label{eq:routed_expert}
\end{equation}

\textbf{Global--aspect semantic fusion.}
The CLIP global representation is used as an aggregation token and combined with the routed expert tokens:
$\mathbf{T}_i^0=[\mathbf{f}_i^0,\widetilde{\mathbf{e}}_{i,1},\ldots,\widetilde{\mathbf{e}}_{i,V}]
+\mathbf{E}_{\mathrm{pos}}+\mathbf{E}_{\mathrm{type}}$,
where $\mathbf{E}_{\mathrm{pos}}$ and $\mathbf{E}_{\mathrm{type}}$ are learnable positional and token-type embeddings. Affective Resonator (A Transformer encoder) $F_{\mathrm{fuse}}$ models global--aspect dependencies.

To avoid repeatedly adding the identity component already preserved by Transformer residual connections, we isolate the interaction increment as
$\boldsymbol{\Delta}_i=F_{\mathrm{fuse}}(\mathbf{T}_i^0)_0-\mathbf{T}_{i,0}^0$.
It is projected by $g_{\Delta}$, scaled by the non-negative coefficient
$\operatorname{Softplus}(s_{\gamma})$, and injected into the original CLIP representation:
\begin{equation}
\widehat{\mathbf{f}}_i
=
\operatorname{Norm}\left(
\operatorname{LN}\left[
\mathbf{f}_i^0
+
\operatorname{Softplus}(s_{\gamma})
g_{\Delta}(\boldsymbol{\Delta}_i)
\right]
\right)
\label{eq:fused_visual_representation}
\end{equation}

\subsection{Affective Text Prompt Learner}
Drawing inspiration from OSLoPrompt~\cite{OSLO}, we retain an auxiliary Affective Text Prompt Learner (ATPL) during training. For each emotion category, GPT-5 generates \(N_a\) attribute descriptions, which are encoded by the frozen text encoder \(F_t\) and aggregated through self-attention into category-level attribute representations. Conditioned on the fused visual feature \(\widehat{\mathbf f}_i\), ATPL retrieves sample-relevant attribute semantics and produces the attribute-enhanced text feature \(\mathbf t_{i,c}^{\mathrm{attr}}\) for auxiliary classification.

In the main branch, the generic category text feature is obtained as \(\mathbf t_c=\operatorname{Norm}(F_t(\mathbf P^c))\). Both \(\mathbf t_c\) and \(\mathbf t_{i,c}^{\mathrm{attr}}\) are matched with \(\widehat{\mathbf f}_i\) to compute classification logits. Cross-entropy over the generic branch yields the primary loss \(\mathcal L_{\mathrm{cls}}\), while the attribute-enhanced branch provides auxiliary supervision. During inference, ATPL is removed and only the generic category text branch is retained.

\begin{table*}[t]
\centering
{\small
\setlength{\tabcolsep}{3pt}
\renewcommand{\arraystretch}{1.05}
\begin{tabular*}{\textwidth}
{@{\extracolsep{\fill}}ll*{7}{c}|*{7}{c}@{}}
\toprule
\multirow{2}{*}{\textbf{Method}}
& \multirow{2}{*}{\textbf{Venue}}
& \multicolumn{7}{c|}{\textbf{Source-Domain 5-Shot}}
& \multicolumn{7}{c}{\textbf{Source-Domain 1-Shot}} \\
\cmidrule(lr){3-9}
\cmidrule(lr){10-16}
& 
& \textbf{R} & \textbf{S} & \textbf{P} & \textbf{A}
& \textbf{U} & \textbf{F} & \textbf{Avg}
& \textbf{R} & \textbf{S} & \textbf{P} & \textbf{A}
& \textbf{U} & \textbf{F} & \textbf{Avg} \\
\midrule

KCDP*
& CVPR 2025
& 55.75 & 57.71 & 35.84 & 47.14 & 47.84 & -- & --
& 55.75 & 57.71 & 35.84 & 47.14 & 47.84 & -- & -- \\

CLIP
& ICML 2021
& 42.40 & 47.30 & 18.20 & 35.70 & 41.60 & 46.00 & 38.53
& 42.40 & 47.30 & 18.20 & 35.70 & 41.60 & \textbf{46.00} & 38.53 \\

\midrule

PromptSRC
& ICCV 2023
& \cellcolor{gray!15}54.90
& 52.90
& 26.22
& 39.42
& 46.84
& 45.46
& \cellcolor{gray!15}44.29
& \textbf{47.92}
& 43.84
& 22.58
& \cellcolor{gray!15}38.72
& \textbf{43.52}
& 38.48
& 39.18 \\

SPG
& ECCV 2024
& 38.42 & 37.46 & 19.08 & 29.20 & 33.60 & 30.26 & 31.34
& 39.12 & 37.16 & 24.64 & 28.50 & 34.80 & 32.06 & 32.71 \\

MMA
& {CVPR} 2024
& 49.80
& \cellcolor{gray!15}56.54
& 22.07
& 37.07
& 38.07
& 35.62
& 39.86
& 41.68
& \cellcolor{gray!15}54.12
& 13.36
& 33.20
& 34.78
& 28.73
& 34.31 \\

LwEIB
& IJCV 2025
& 41.48
& 54.16
& 21.00
& \textbf{41.84}
& 42.31
& 39.07
& 39.98
& 41.38
& 53.68
& 21.29
& \textbf{41.81}
& 42.36
& 38.81
& \cellcolor{gray!15}39.89 \\

SkipT
& CVPR 2025
& 54.70
& 46.00
& 25.22
& 39.66
& 45.44
& \cellcolor{gray!15}47.32
& 43.06
& 44.42
& 45.04
& 17.06
& 36.86
& 41.48
& \cellcolor{gray!15}45.58
& 38.41 \\

MMRL++
& IJCV 2026
& \textbf{55.04}
& 47.34
& \cellcolor{gray!15}29.84
& 38.58
& \cellcolor{gray!15}47.60
& 46.70
& 44.18
& \cellcolor{gray!15}46.98
& 40.84
& \cellcolor{gray!15}26.36
& 36.44
& \cellcolor{gray!15}42.60
& 43.62
& 39.47 \\

\midrule

MAARE
& --
& 54.31
& \textbf{60.11}
& \textbf{42.21}
& \cellcolor{gray!15}39.83
& \textbf{49.00}
& \textbf{48.48}
& \textbf{48.99}
& 45.45
& \textbf{54.27}
& \textbf{38.21}
& 34.94
& 41.42
& 43.52
& \textbf{42.97} \\

\bottomrule
\end{tabular*}
}
\caption{
Comparison under the source-domain 5-shot and 1-shot settings.
KCDP* reports the original domain generalization results with full source-domain training \cite{KCDP}, which is used only for reference.
CLIP is a zero-shot baseline without task-specific training.
Bold denotes the best, and shaded cells denote the second-best. Since FI does not provide a publicly available fixed test partition, we use all available FI images for target-domain evaluation.
}
\label{tab:lssdg_comparison}
\end{table*}

\subsection{Optimization Objective}

The overall optimization objective jointly supervises category recognition, aspect-specific representation learning, and expert routing. It consists of three complementary terms: the base objective \(\mathcal{L}_{\mathrm{base}}\), the aspect representation objective \(\mathcal{L}_{\mathrm{aspect}}\), and the routing objective \(\mathcal{L}_{\mathrm{moe}}\). 

\begin{equation}
\mathcal{L}_{\mathrm{total}}=\mathcal{L}_{\mathrm{base}}+\mathcal{L}_{\mathrm{aspect}}+\mathcal{L}_{\mathrm{moe}}
\label{eq:total_objective}
\end{equation}


\textbf{Base recognition and prompting constraints.}
Following \cite{OSLO}, we retain the base recognition and prompting objective, which consists of the primary classification loss \(\mathcal{L}_{\mathrm{cls}}\), the attribute-enhanced auxiliary classification loss \(\mathcal{L}_{\mathrm{sty}}\), and the text-representation alignment loss \(\mathcal{L}_{\mathrm{align}}\).
 
 The base objective is defined as:
\begin{equation}
\mathcal{L}_{\mathrm{base}}
=
\mathcal{L}_{\mathrm{cls}}
+
\lambda_{\mathrm{sty}}\mathcal{L}_{\mathrm{sty}}
+
\lambda_{\mathrm{align}}\mathcal{L}_{\mathrm{align}}
\label{eq:base_objective}
\end{equation}

\textbf{Aspect representation constraints.}
To encourage each aspect expert to retain emotion-discriminative information, an aspect-level supervised contrastive loss \(\mathcal{L}_{\mathrm{sup}}^{\mathrm{asp}}\) is applied independently to the normalized expert representations \(\{\mathbf{e}_{i,v}\}_{i=1}^{B}\) and then averaged over the \(V\) aspects. An aspect decorrelation loss \(\mathcal{L}_{\mathrm{orth}}\) regularizes the cosine Gram matrix of the normalized aspect summaries toward the identity matrix, encouraging complementary rather than redundant evidence. Moreover, the query regularizer \(\mathcal{L}_{q}\) penalizes the residual parameters \(\boldsymbol{\delta}_{v,m}\), preventing the semantic queries from drifting excessively from their pretrained anchors under low-shot supervision. Combined constraints:
\begin{equation}
\mathcal{L}_{\mathrm{aspect}}=\lambda_{\mathrm{asp}}\mathcal{L}_{\mathrm{sup}}^{\mathrm{asp}}+\lambda_{\mathrm{orth}}\mathcal{L}_{\mathrm{orth}}+\lambda_{q}\mathcal{L}_{q}
\label{eq:aspect_objective}
\end{equation}

\textbf{Routing regularization.}
The fusion-level supervised contrastive loss \(\mathcal{L}_{\mathrm{sup}}^{\mathrm{fuse}}\) is imposed on the Top-\(k\) sparse representation \(\mathbf{e}_{i}^{\mathrm{sp}}\), encouraging the router to select expert combinations that remain discriminative across samples of the same emotion category. To prevent persistent routing collapse, the load-balancing term \(\mathcal{L}_{\mathrm{bal}}\) jointly considers the batch-wise mean soft probability \(\overline{p}_{v}=B^{-1}\sum_{i=1}^{B}p_{i,v}\) and the Top-\(k\) activation frequency \(f_v\), and is computed as \(\mathcal{L}_{\mathrm{bal}}=V\sum_{v=1}^{V}f_v\overline{p}_v\). The routing objective is:
\begin{equation}
\mathcal{L}_{\mathrm{moe}}=\lambda_{\mathrm{fuse}}\mathcal{L}_{\mathrm{sup}}^{\mathrm{fuse}}+\lambda_{\mathrm{bal}}\mathcal{L}_{\mathrm{bal}}
\label{eq:moe_objective}
\end{equation}

We set the loss coefficients to $\lambda_{\mathrm{sty}}=0.33$, $\lambda_{\mathrm{align}}=1.0$, $\lambda_{\mathrm{bal}}=0.01$, $\lambda_{\mathrm{fuse}}=0.1$, $\lambda_{\mathrm{asp}}=0.1$, $\lambda_{\mathrm{orth}}=0.01$, and $\lambda_{\mathrm{q}}=0.01$.

Under the strict 1-shot setting, no distinct same-class positive pair is available in the training set. We therefore disable\(\mathcal{L}_{\mathrm{sup}}^{\mathrm{asp}}\) and \(\mathcal{L}_{\mathrm{sup}}^{\mathrm{fuse}}\)by explicitly setting them to zero. The \(1\)-shot model is therefore optimized primarily by the classification and prompting constraints, aspect decorrelation, query regularization, and routing load balancing.

\subsection{Training and Inference}

During training, \(K\) samples are randomly selected from each source-domain category. The image and text encoders of CLIP ViT-B/32 remain frozen, while the prompt parameters, AMDRE, ESS, and all auxiliary heads are jointly optimized using AdamW. A smaller learning rate is used for the multi-aspect extractor to stabilize the semantic queries. 



At inference, the six aspect representations are fused using sample-level routing weights into \(\widehat{\mathbf{f}}^{\,t}\), and the prediction is \(\widehat{y}_i^{\,t}=\operatorname*{arg\,max}_{c\in\mathcal{C}}\left(\widehat{\mathbf{f}_i}^{\,t}\right)^{\top}\mathbf{t}_{c}\).

\section{Experiments}
\label{sec:lssdg_experiments}

\subsection{Datasets}
\label{subsec:lssdg_datasets}


We conduct experiments on VER datasets spanning multiple domains, including real-world scenes: EmoSet (E)~\cite{EmoSet}, FI (F)~\cite{FI}, and EmotionROI (R)~\cite{EmotionROI}; stickers: SER30K (S)~\cite{ser30k}; art photography: ArtPhoto (A)~\cite{abstract}, abstract paintings: Abstract (P)~\cite{abstract}, and mixed images: Emo8 (U)~\cite{Emo8}. We use EmoSet (E) as the source domain for training and directly generalize to the remaining target domains of R, S, A, P, U and F.
Since the original emotional categories of these datasets range from 6 to 8, we have unified the categories of all datasets into six\cite{KCDP} : surprise, happiness, disgust, fear, sadness and anger.

\subsection{Implementation Details}
\label{subsec:lssdg_implementation}

All experiments were conducted on a workstation equipped with an NVIDIA TITAN RTX GPU (24 GB memory). A pretrained CLIP ViT-B/32 is adopted as the base vision--language model. The batch size is set to 8, and each model is trained for 20 epochs using five random seeds from 42 to 46. The context length of the learnable prompts is set to 4. The learning rate is \(1.5\times10^{-3}\) for the prompt parameters and \(1\times10^{-3}\) for both the projection and cross-attention layers, with a weight decay of \(1\times10^{-4}\). We use classification accuracy (Acc) as the evaluation metric and additionally report the mean accuracy across all target domains (Avg) to assess overall cross-domain generalization. For a fair comparison, all competing methods use the same visual encoder configuration and \(K\)-shot sampling protocol. All reported results are averaged over five runs.

\subsection{Comparison with Existing Methods}
\label{subsec:lssdg_comparison}

Because dedicated LSSDG-VER methods remain scarce, we compare our method with representative recent methods for low-shot single-source domain generalization, including PromptSRC~\cite{khattak2023promptsrc}, SPG~\cite{bai2024soft}, MMA~\cite{MMA}, LwEIB~\cite{LwEIB}, SkipT~\cite{SKIP}, and MMRL++~\cite{MMRL++}.
We also include zero-shot CLIP~\cite{CLIP} without task-specific training and the full-shot training results reported in KCDP~\cite{KCDP} as reference baselines. 

Table~\ref{tab:lssdg_comparison} shows that our method achieves the highest average accuracy of 48.99\% and 42.97\% under 5-shot and 1-shot settings, surpassing PromptSRC and LwEIB by 4.7 and 3.08 percentage points, respectively. Zero-shot CLIP attains an average accuracy of only 38.53\%, and as low as 18.20\% on domain P, indicating that its global representation struggles to capture emotional cues in non-natural images. Furthermore, our method performs notably well on domains S and P, which exhibit large style discrepancies, benefiting from the aspect-enhanced emotional representation that compensates for the deficiencies of pre-trained models on non-natural domains. Under the more challenging 1-shot setting, our method maintains good overall generalization, the relatively lower performance on A, U, and F suggests that one labeled example per class is insufficient to cover their intra-class semantic and stylistic variations.

In summary, the proposed method achieves superior average performance under few-shot settings and demonstrates strong cross-domain generalization advantages.

\begin{figure}[t]
\centering
\includegraphics[width=0.495\columnwidth]{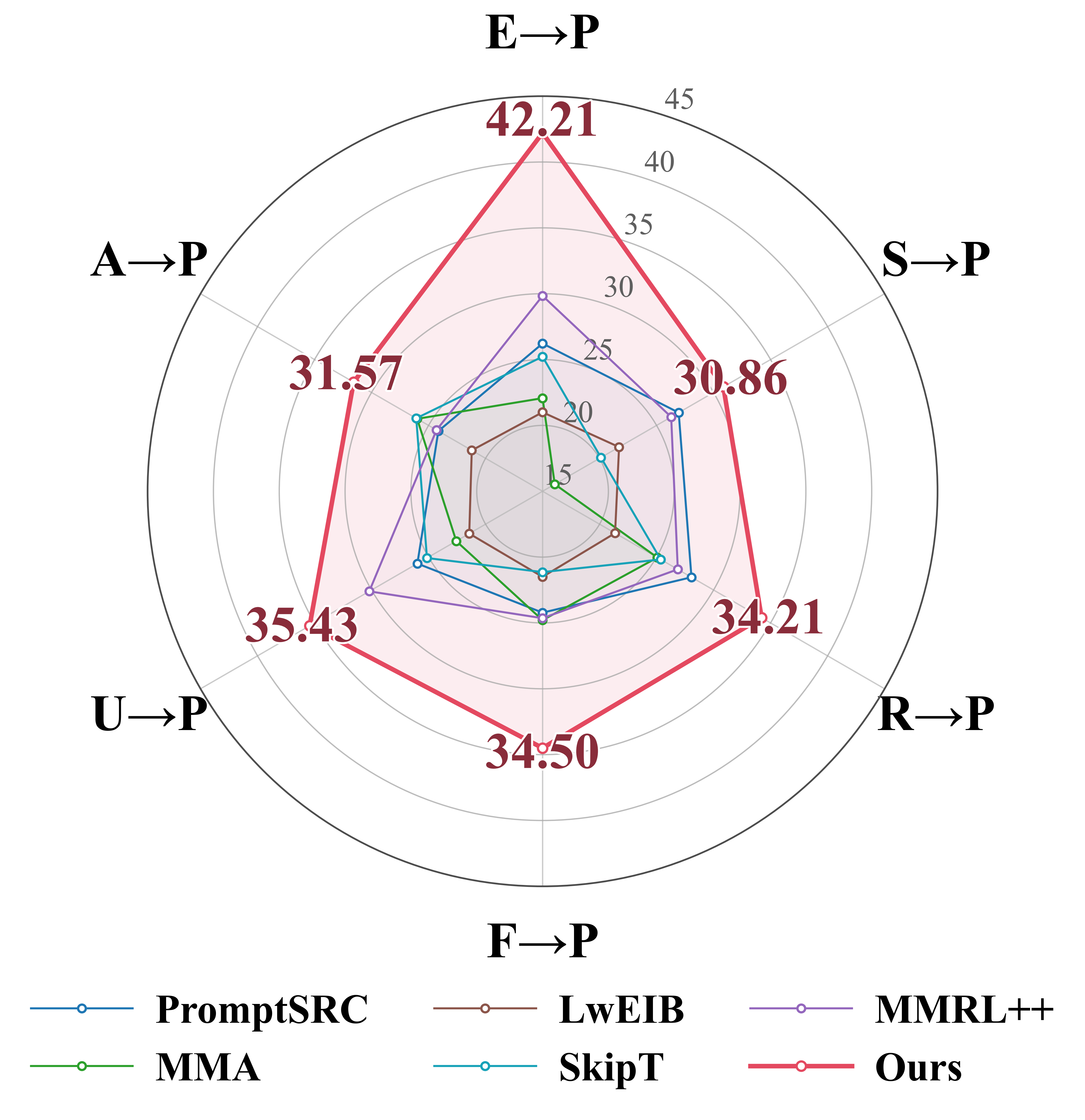}
\hfill
\includegraphics[width=0.495\columnwidth]{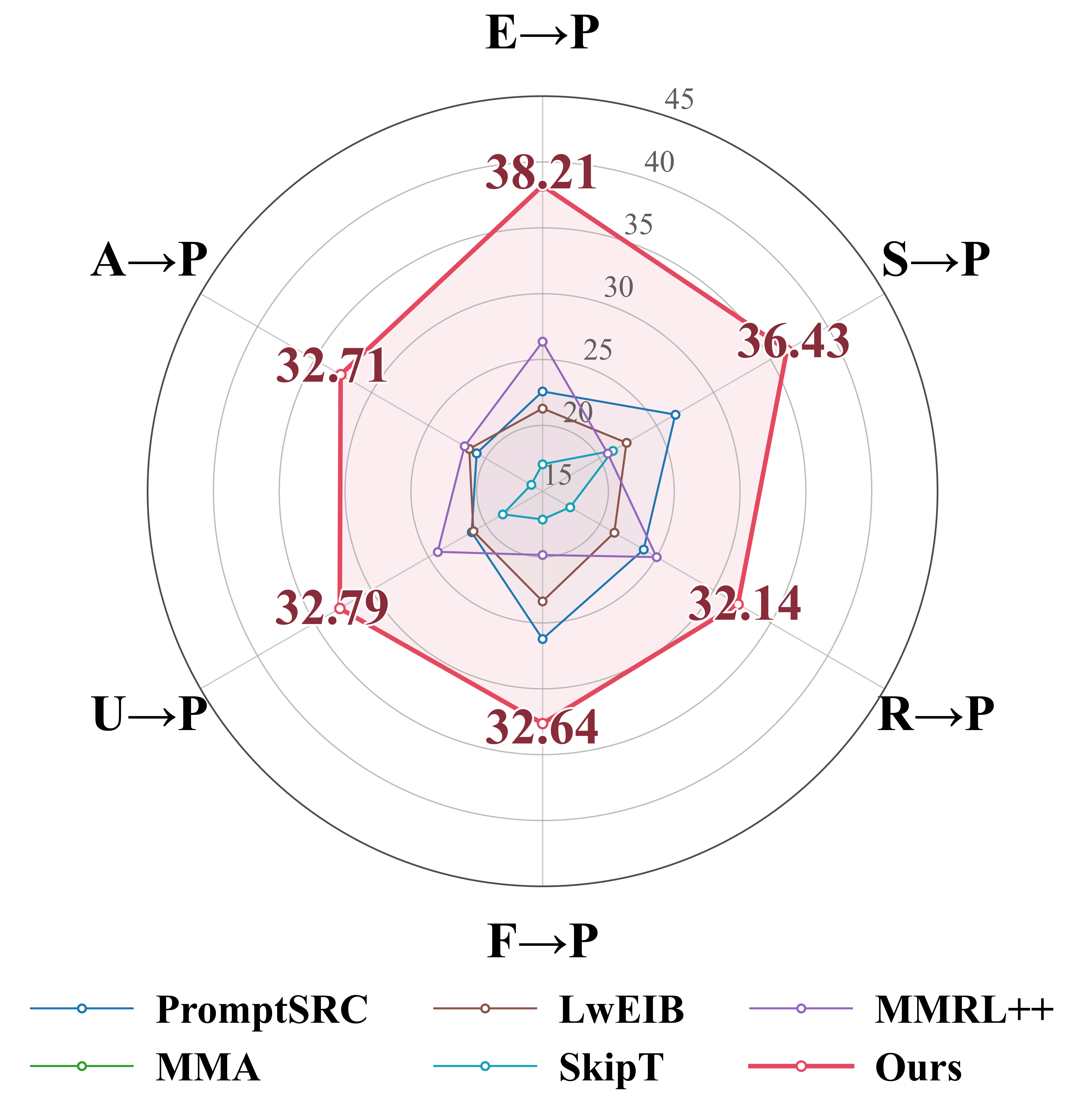}
\caption{Comparison of multiple methods when generalizing from different source domains to target domain P. Left: 5-shot setting; right: 1-shot setting.}
\label{fig:lssdg_source_transfer}
\end{figure}

We further evaluate source-domain robustness by fixing P as the unseen target and varying the source domain among E, S, R, F, U, and A. As shown in Fig.~\ref{fig:lssdg_source_transfer}, our method consistently achieves the best performance across all six transfer pairs under both 5-shot and 1-shot settings. Notably, it reaches 42.21\% on E$\rightarrow$P and 34.50\% on F$\rightarrow$P, outperforming the corresponding second-best methods by 12.37 and 9.71 percentage points. These results demonstrate that the proposed method remains effective across diverse source distributions and learns affective representations that transfer more reliably to the substantially shifted P domain.


\subsection{Ablation Studies}
\label{subsec:lssdg_ablation}

\textbf{Effectiveness of AMDRE and ESS.}
As shown in Table~\ref{tab:ablation_amdre_ess}, we compare the complete model with the baseline and two single-module variants. The baseline obtains an average accuracy of 46.10\% across five target domains. Adding only ESS or AMDRE increases the average accuracy to 46.33\% and 47.27\%, respectively, indicating that explicitly extracting aspect-level affective cues yields a more pronounced independent gain. When AMDRE and ESS are jointly employed, the model achieves the highest average accuracies of 49.09\%. Although the AMDRE-only variant slightly outperforms the full model on E→R and E→U, the complete model provides substantially larger gains on E→S and E→P and achieves the best overall cross-domain performance. These results demonstrate the complementarity of the two modules: AMDRE provides semantically guided aspect representations, whereas ESS adaptively synthesizes them according to the current image.

\begin{table}[t]
\centering
{\small
\begin{tabular*}{\columnwidth}{
@{\extracolsep{\fill}}
lcccccc
@{}
}
\toprule
\textbf{Variant} &
\textbf{R} &
\textbf{S} &
\textbf{P} &
\textbf{A} &
\textbf{U} &
\textbf{Avg.} \\
\midrule
Baseline & 52.46 & 55.32 & 35.79 & 39.01 & 47.91 & 46.10 \\
w/ ESS   & 51.55 & 57.57 & 37.29 & 37.44 & 47.82 & 46.33 \\
w/ AMDRE & \textbf{54.92} & 56.89 & 36.36 & 38.86 &
\textbf{49.31} & 47.27 \\
w/ Both  & 54.31 & \textbf{60.11} & \textbf{42.21} &
\textbf{39.83} & 49.00 & \textbf{49.09} \\
\bottomrule
\end{tabular*}
}
\caption{Component ablation under the 5-shot setting.The baseline is a closed-set adaptation of OSLoPrompt}
\label{tab:ablation_amdre_ess}
\end{table}

Table~\ref{tab:lssdg_extended_ablation} presents a comprehensive set of ablations and parameter analyses. We further investigate how query initialization, the number of affective aspects, the fusion strategy, and the number of expert output representations influence cross-domain performance. Unless otherwise stated, all results report the average accuracy under the 5-shot setting.

\begin{table*}[t]
\centering
{\small
\begin{tabularx}{\textwidth}{
    l
    >{\raggedright\arraybackslash}m{1.12in}
    >{\raggedright\arraybackslash}X
    *{6}{>{\centering\arraybackslash}m{0.47in}}
}
\toprule
\textbf{Module}
& \textbf{Analysis}
& \textbf{Configuration}
& \textbf{R}
& \textbf{S}
& \textbf{P}
& \textbf{A}
& \textbf{U}
& \textbf{Avg} \\
\midrule

\multirow{7}{*}{AMDRE}

& \multirow{2}{=}{Query initialization}
& Random
& 51.89
& 55.39
& 38.71
& 38.34
& 47.80
& 46.43 \\

&
& Semantic-anchor
& 54.31
& 60.11
& 42.21
& 39.83
& 49.00
& \textbf{49.09} \\
\cmidrule(lr){2-9}

& \multirow{4}{=}{Aspect combination and number}
& 2 aspects (A)
& 51.68
& 58.27
& 39.93
& 39.68
& 47.13
& 47.34 \\

&
& 2 aspects (B)
& 51.99
& 57.72
& 40.00
& 39.03
& 47.09
& 47.16 \\

&
& 4 aspects
& 51.82
& 58.87
& 40.14
& 39.03
& 46.62
& 47.30 \\

&
& 6 aspects
& 54.31
& 60.11
& 42.21
& 39.83
& 49.00
& \textbf{49.09} \\
\midrule

\multirow{7}{*}{ESS}
& \multirow{4}{=}{Fusion strategy}
& No fusion layer
& 54.98
& 58.84
& 36.64
& 38.91
& 49.24
& 47.72 \\

&
& Gated residual MoE
& 53.67
& 61.97
& 36.64
& 40.02
& 47.98
& 48.06 \\

&
& Global-query CA
& 51.14
& 57.40
& 38.07
& 37.52
& 48.13
& 46.45 \\
&
& Ours
& 54.31
& 60.11
& 42.21
& 39.83
& 49.00
& \textbf{49.09} \\
\cmidrule(lr){2-9}

& \multirow{3}{=}{No. of expert output representations}
& 2
& 50.91
& 56.68
& 39.36
& 38.71
& 47.71
& 46.67 \\

&
& 4
& 50.10
& 60.19
& 39.93
& 38.29
& 46.62
& 47.03 \\
&
& 6
& 54.31
& 60.11
& 42.21
& 39.83
& 49.00
& \textbf{49.09} \\
\bottomrule
\end{tabularx}
}

\caption{Additional ablation studies and parameter analysis.Each entry reports the mean accuracy over five runs. Avg denotes the average across R, S, P, A, and U under the 5-shot setting.}
\label{tab:lssdg_extended_ablation}
\end{table*}

\textbf{Effect of Query Initialization.} As shown in Table~\ref{tab:lssdg_extended_ablation}, semantic-anchor initialization improves the average accuracy from 46.43\% with random initialization to 49.09\%, yielding gains across all five target domains. In particular, it improves performance on E$\rightarrow$S and E$\rightarrow$P by 4.72 and 3.50 percentage points, respectively. These results indicate that emotion-related semantic priors provide stable starting points for the queries and alleviate insufficient query learning under limited supervision.

\textbf{Effect of the Number of Affective Aspects.} The two-aspect combinations A (colorfulness and scene) and B (object and brightness), as well as the four-aspect combination, achieve average accuracies of 47.34\%, 47.16\%, and 47.30\%.  Using all six aspects further improves the average accuracy to 49.09\%, outperforming the evaluated two-aspect and four-aspect configurations and supporting the use of this six-aspect combination within the current framework.

\textbf{Fusion Strategies.} We compare our fusion strategy with gated residual MoE fusion~\cite{moeRes} and global-query cross-attention fusion~\cite{MoECA}. The former performs well on S and A but provides limited gains on U, whereas the latter maintains relatively competitive performance on U but performs less favorably on R, S, P, and A. 
Directly combining all outputs of experts without fusing favors R and U.
In contrast, our method achieves the highest average accuracy of 49.09\%, demonstrating a better overall balance across different target domains.

\textbf{Number of Expert Representations.} Increasing the number of available expert representations from two to six improves the average accuracy by 2.42 percentage points. This shows that using the complete set of six aspect-specific expert representations with adaptive weighting enables more comprehensive modeling of diverse emotion-eliciting cues.

\begin{figure}[t]
    \centering
    \includegraphics[width=0.49\columnwidth]
    {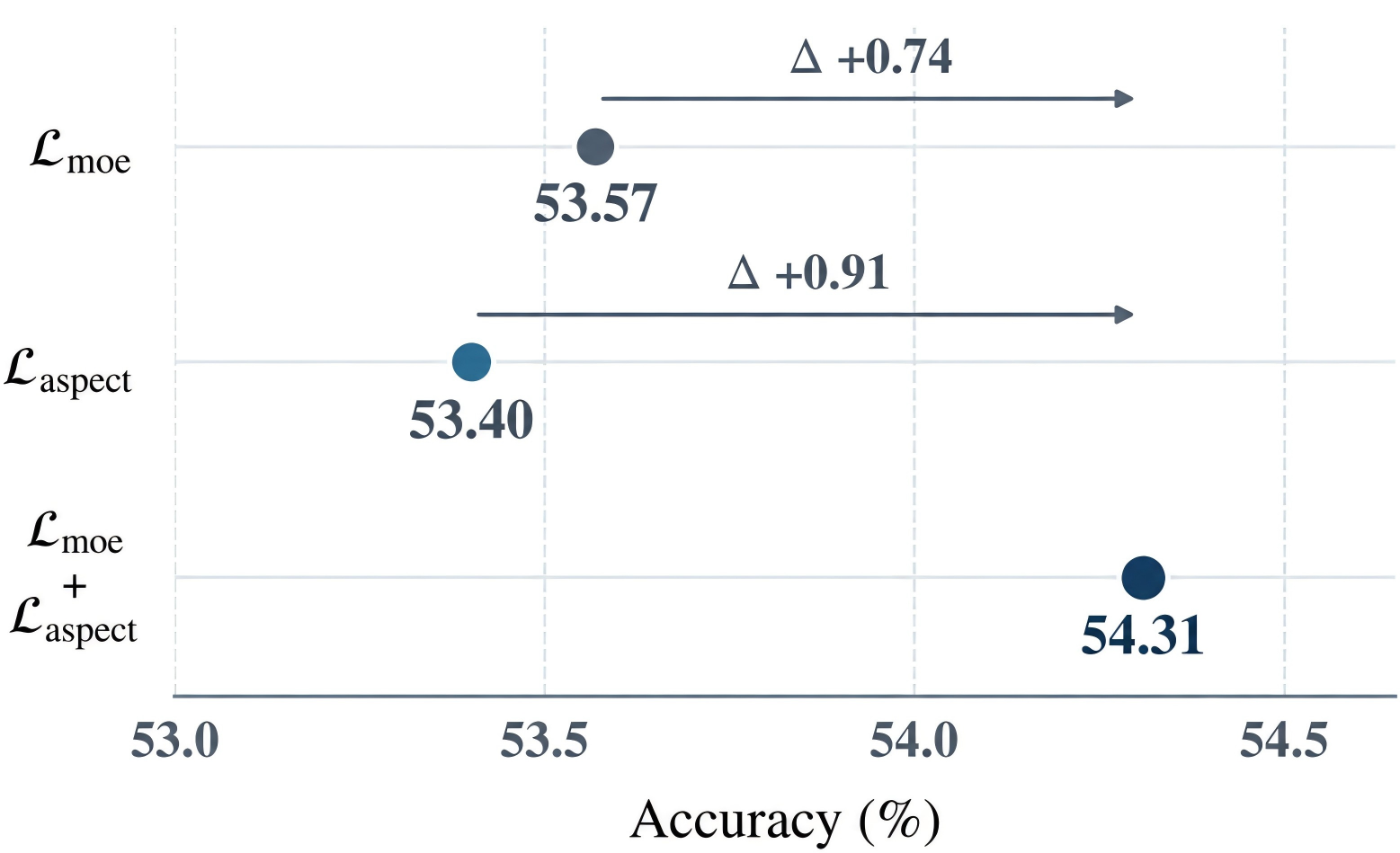}%
    \hfill
    \includegraphics[width=0.49\columnwidth]
    {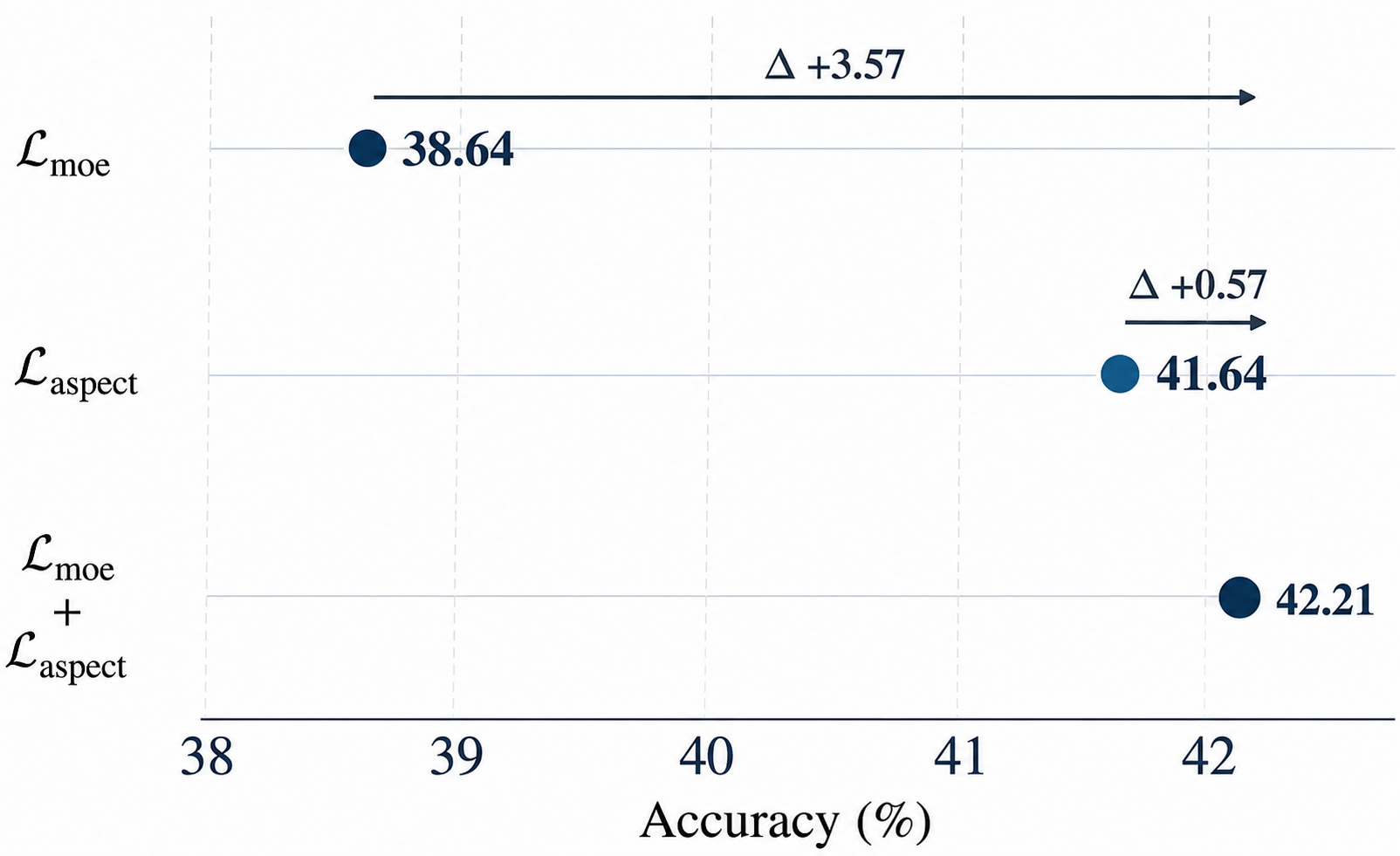}
    \caption{Effect of different loss terms on E$\rightarrow$R
    (left) and E$\rightarrow$P (right).}
    \label{fig:loss_effectiveness}
\end{figure}

\textbf{Effect of Loss Combinations.} As shown in Figure \ref{fig:loss_effectiveness}.using only the aspect-level constraint $\mathcal{L}_{\mathrm{aspect}}$ improves performance on P by 3.00 percentage points compared with using only $\mathcal{L}_{\mathrm{moe}}$. Combining both constraints yields the best performance of 54.31\% and 42.21\% on R and P, respectively. This indicates that $\mathcal{L}_{\mathrm{aspect}}$ enhances the discriminability and cross-domain robustness of aspect representations, while $\mathcal{L}_{\mathrm{moe}}$ stabilizes expert routing and mitigates imbalanced expert utilization during training, making the two objectives complementary.
\begin{figure}[t]
\centering
\includegraphics[width=0.50\columnwidth]
{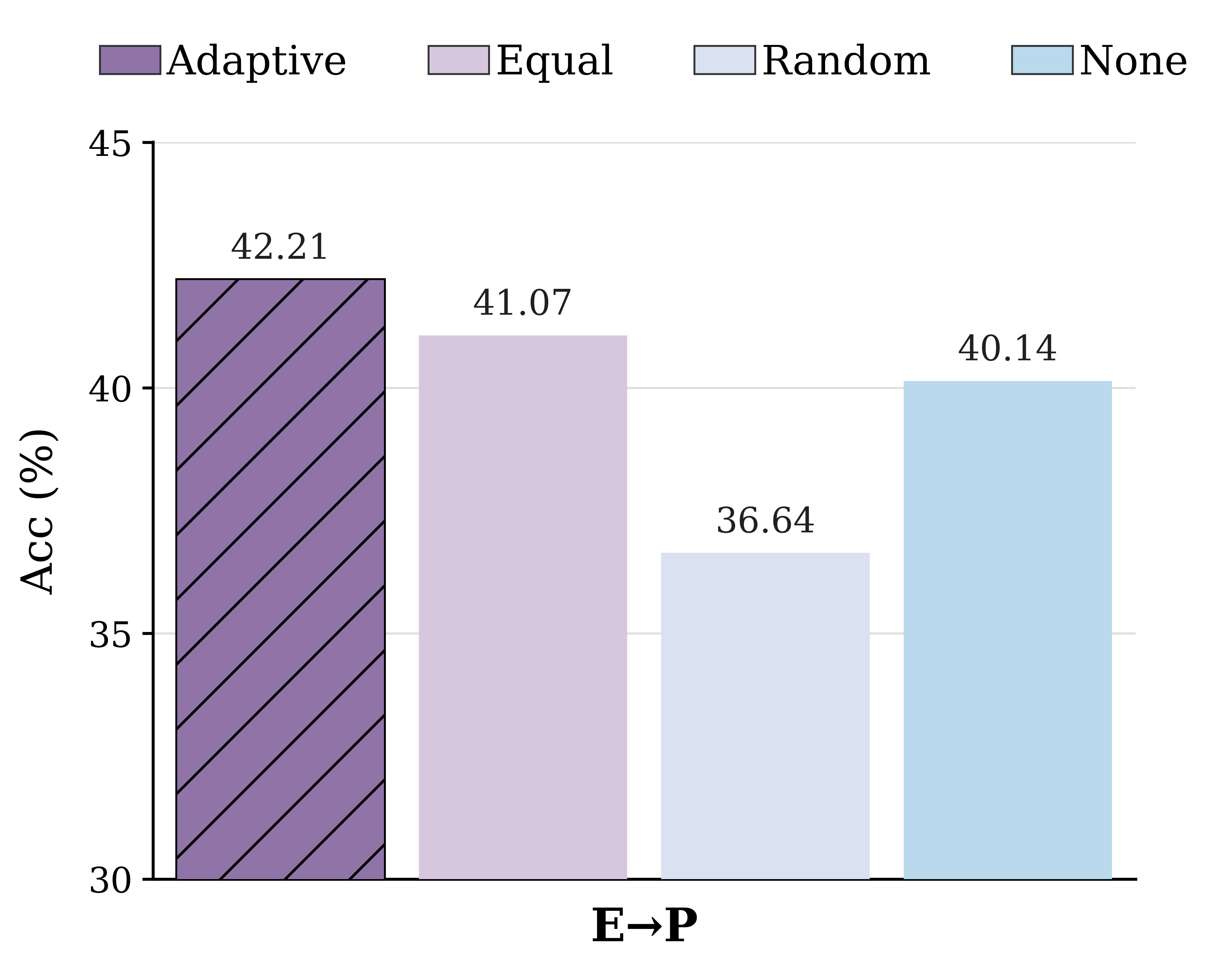}%
\hfill
\includegraphics[width=0.50\columnwidth]
{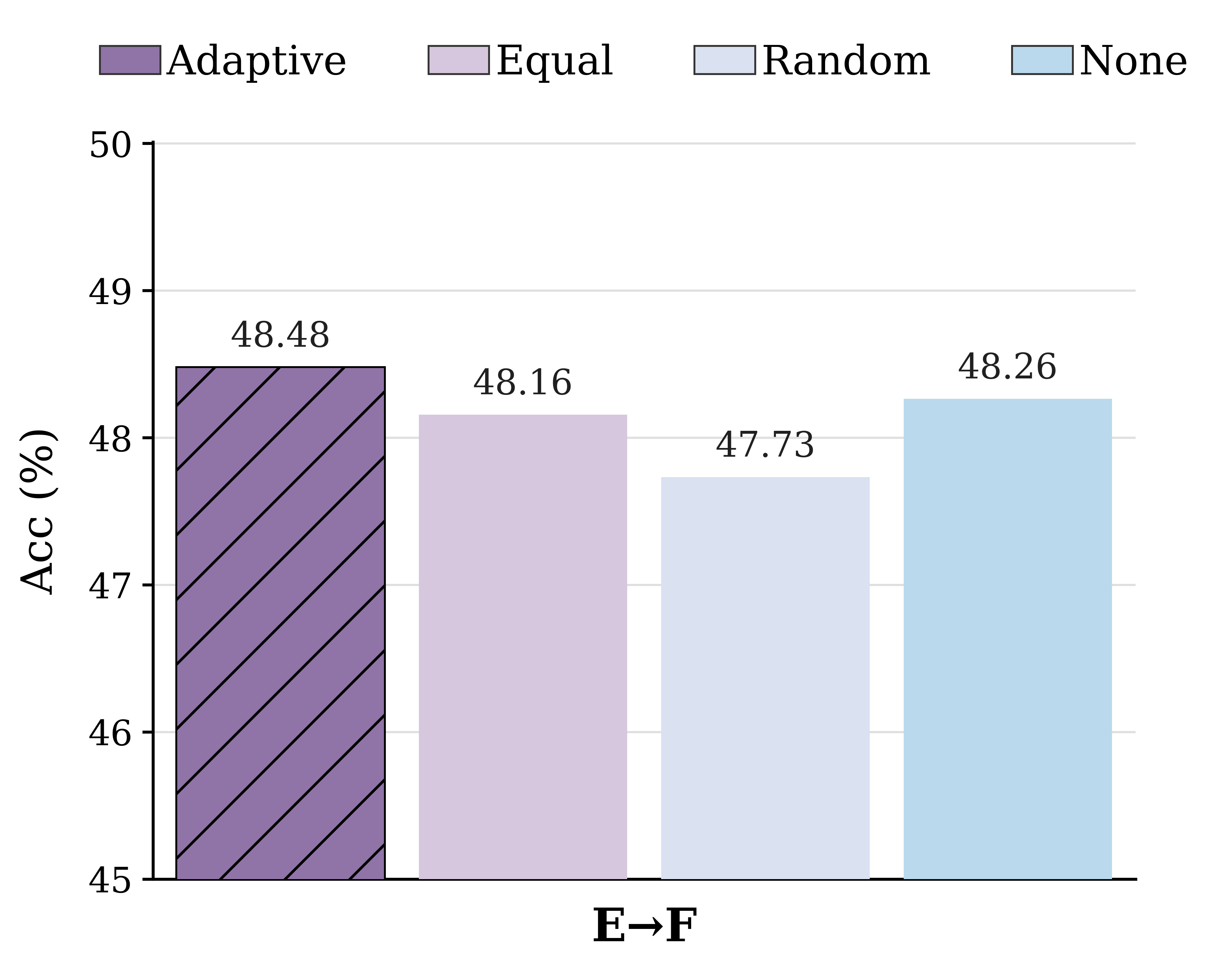}
\caption{Comparison of different weighting strategies.
Left: E$\rightarrow$P; right: E$\rightarrow$F.}
\label{fig:lssdg_weighting}
\end{figure}

\textbf{Comparison of four weighting strategies.}
We compare adaptive routing weights, uniform weights, random weights, and no weighting, as shown in Fig.~\ref{fig:lssdg_weighting}. Adaptive routing achieves the best results on both E→P and E→F, with accuracies of 42.21\% and 48.48\%, respectively. On E→P, adaptive routing exceeds uniform, random, and unweighted fusion by 1.14, 5.57, and 2.07 percentage points, respectively. This finding indicates that indiscriminate scaling of expert outputs can amplify emotion-eliciting cues that are irrelevant to the current sample or specific to the source domain.

\begin{figure}[t]
\centering
\includegraphics[width=\columnwidth]{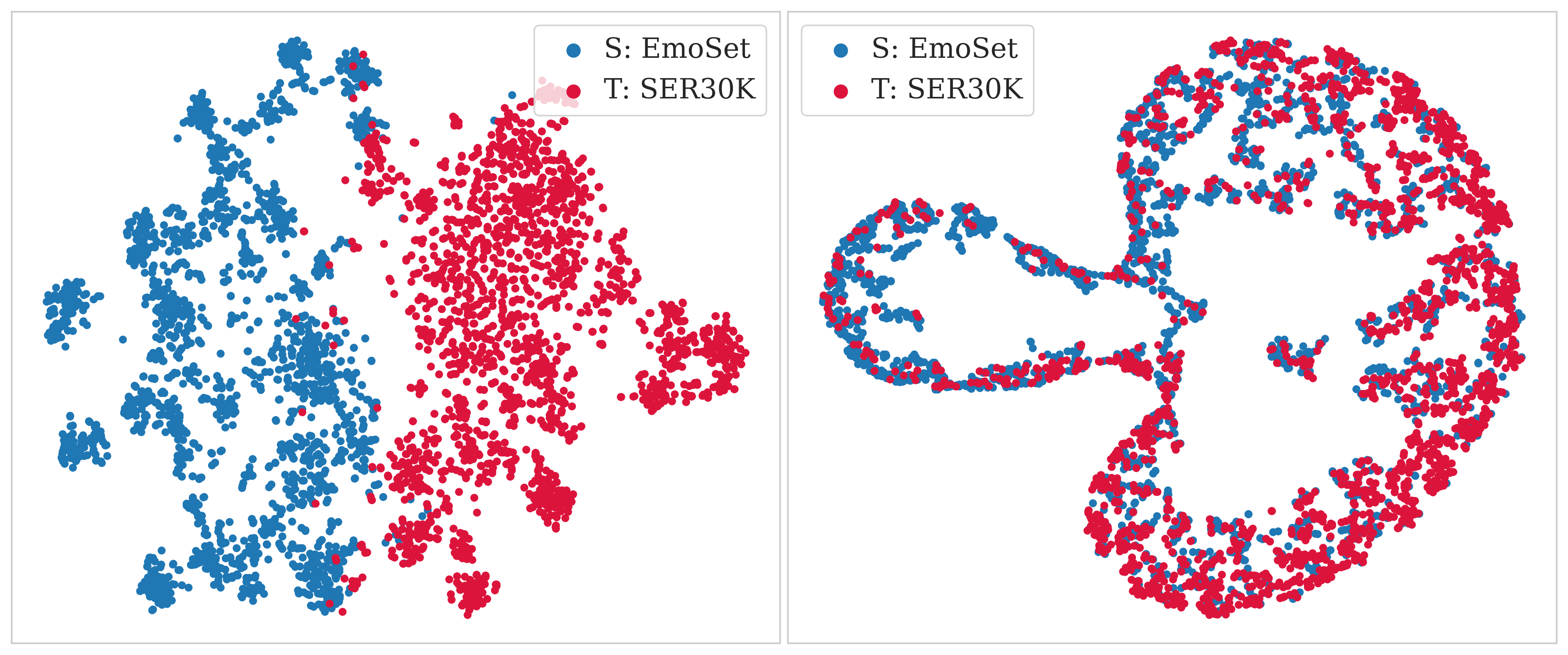}
\caption{Cross-domain t-SNE visualization of the original CLIP features
(left) and our multi-aspect fused features (right). Blue and red denote
source and target samples.}
\label{fig:lssdg_tsne}
\end{figure}

\textbf{Visualization of Visual Representations.} Figure~\ref{fig:lssdg_tsne} compares the original CLIP embeddings with our multi-aspect fused representations for E$\rightarrow$S. CLIP features remain clearly separated across domains, whereas the fused representations show substantially greater source--target overlap. The increased source-target overlap in the two-dimensional projection provides a qualitative observation of changes in the cross-domain organization of the representations.

\subsection{Additional Analysis}
\label{subsec:lssdg_additional}

We measured the discrepancy between the source domain E and two groups of target domains with markedly different gains—{A, R} and {S, P}—in the CLIP feature space using FID \cite{FID}, $MMD^2$ \cite{MMD}, and proxy A-distance (PAD) \cite{PAD}, where smaller values indicate smaller discrepancies. As shown in Table~\ref{tab:lssdg_discrepancy}, the overall feature-distribution discrepancies for E→R and E→A are relatively small, whereas E→S and E→P exhibit substantially larger discrepancies.
Thus, the proposed aspect-enhancement prove to be more effective for cross-domain visual emotion recognition under pronounced attribute-level style shifts.
\begin{table}[t]
\centering
{\small
\begin{tabular*}{\columnwidth}{@{\extracolsep{\fill}}lccc@{}}
\toprule
\textbf{Domain Pair} & \textbf{MMD\(^2\)} & \textbf{CLIP-FID} & \textbf{PAD} \\
\midrule
E→R & 0.1068 & 15.7095 &  1.4380 \\
E→A & 0.2164 & 27.3508 &  1.8264 \\
E→S & 0.6665 & 58.8522 &  1.9916 \\
E→P & 0.7962 & 68.0726 &  1.9762 \\
\bottomrule
\end{tabular*}
}
\caption{Domain discrepancies measured in the CLIP feature space.}
\label{tab:lssdg_discrepancy}
\end{table}

\FloatBarrier

\FloatBarrier

\section{Conclusion}
\label{sec:lssdg_conclusion}
This paper studies low-shot single-source domain generalization for visual emotion recognition using few labeled samples from one source domain without target-domain data during training. To this end, we develop MAARE, which comprises AMDRE and ESS. AMDRE guides affective-cue extraction through six predefined semantic aspects, while ESS integrates global and aspect-level information through dense expert weighting and relation-aware fusion. Experiments under the 1-shot and 5-shot settings show improved average recognition performance across the evaluated target domains, with particularly strong results on SER30K and Abstract.

\bibliography{aaai2027}


\onecolumn
\begingroup
\raggedbottom

\section*{\textbf{\boldmath Overview}}

This supplementary material provides additional implementation details and experimental analyses. Secs. S1--S5 describe the datasets, label mapping, semantic priors, and domain-discrepancy metrics. Sec. S6 reports detailed comparisons and ablation results. Secs. S7--S8 examine the roles of aspect priors and Top-k auxiliary supervision through controlled experiments. Finally, Secs. S9--S10 present linear probing and Fisher-ratio analyses of the learned representations.

\section*{\textbf{\boldmath S1\quad Dataset and Cross-Domain Experimental Protocol}}

\subsection*{\textbf{\boldmath S1.1\quad Overview of the Seven Datasets}}

The seven datasets cover real-world web photographs, stickers, artistic photographs, abstract paintings, and general images with diverse styles, resulting in substantial shifts in visual style and content distribution. For unified comparison, all available labels are mapped to a fixed six-class order: surprise, happy, disgust, fear, sadness, and anger. Table S1 also reports the dataset sizes documented in the literature.

\par\addvspace{6pt}
\noindent\begin{minipage}{\textwidth}
\centering
\begingroup
\fontsize{9.5}{9.975}\selectfont
\setlength{\tabcolsep}{3pt}
\renewcommand{\arraystretch}{1.05}
\setlength{\aboverulesep}{0pt}
\setlength{\belowrulesep}{0pt}
{\centering\fontsize{10}{11}\selectfont Table S1\quad Seven Visual Emotion Datasets and the Configurations Used in This Study\par}\vspace{4pt}
\begin{tabular*}{\textwidth}{@{\extracolsep{\fill}}*{4}{c}@{}}
\toprule[1pt]
\parbox[c]{\dimexpr0.123363\textwidth-2\tabcolsep\relax}{\centering\vspace{3pt}\strut \textbf{\boldmath Dataset}\strut\par\vspace{3pt}}
  & \parbox[c]{\dimexpr0.208768\textwidth-2\tabcolsep\relax}{\centering\vspace{3pt}\strut \textbf{\boldmath Visual Domain}\strut\par\vspace{3pt}}
  & \parbox[c]{\dimexpr0.227747\textwidth-2\tabcolsep\relax}{\centering\vspace{3pt}\strut \textbf{\boldmath Publicly Reported Size}\strut\par\vspace{3pt}}
  & \parbox[c]{\dimexpr0.440122\textwidth-2\tabcolsep\relax}{\centering\vspace{3pt}\strut \textbf{\boldmath Original Labels/Attributes}\strut\par\vspace{3pt}} \\
\midrule[0.5pt]
\parbox[c]{\dimexpr0.123363\textwidth-2\tabcolsep\relax}{\centering\vspace{3pt}\strut EmoSet\strut\par\vspace{3pt}}
  & \parbox[c]{\dimexpr0.208768\textwidth-2\tabcolsep\relax}{\centering\vspace{3pt}\strut Real-World/Web and Artistic Images\strut\par\vspace{3pt}}
  & \parbox[c]{\dimexpr0.227747\textwidth-2\tabcolsep\relax}{\centering\vspace{3pt}\strut 118,102 (Manually Annotated Subset)\strut\par\vspace{3pt}}
  & \parbox[c]{\dimexpr0.440122\textwidth-2\tabcolsep\relax}{\centering\vspace{3pt}\strut 8 Mikels Emotion Classes; Also Includes 6 Describable Attributes\strut\par\vspace{3pt}} \\
\parbox[c]{\dimexpr0.123363\textwidth-2\tabcolsep\relax}{\centering\vspace{3pt}\strut SER30K\strut\par\vspace{3pt}}
  & \parbox[c]{\dimexpr0.208768\textwidth-2\tabcolsep\relax}{\centering\vspace{3pt}\strut Sticker Images\strut\par\vspace{3pt}}
  & \parbox[c]{\dimexpr0.227747\textwidth-2\tabcolsep\relax}{\centering\vspace{3pt}\strut 30,739; 1,887 Topics\strut\par\vspace{3pt}}
  & \parbox[c]{\dimexpr0.440122\textwidth-2\tabcolsep\relax}{\centering\vspace{3pt}\strut 7 Classes: Surprise, Happiness, Disgust, Fear, Sadness, Anger, and Neutral\strut\par\vspace{3pt}} \\
\parbox[c]{\dimexpr0.123363\textwidth-2\tabcolsep\relax}{\centering\vspace{3pt}\strut EmotionROI\strut\par\vspace{3pt}}
  & \parbox[c]{\dimexpr0.208768\textwidth-2\tabcolsep\relax}{\centering\vspace{3pt}\strut Real-World Flickr Images\strut\par\vspace{3pt}}
  & \parbox[c]{\dimexpr0.227747\textwidth-2\tabcolsep\relax}{\centering\vspace{3pt}\strut 1,980 (330 per Class)\strut\par\vspace{3pt}}
  & \parbox[c]{\dimexpr0.440122\textwidth-2\tabcolsep\relax}{\centering\vspace{3pt}\strut 6 Ekman Classes; Also Provides Emotion Distributions and Region Cues\strut\par\vspace{3pt}} \\
\parbox[c]{\dimexpr0.123363\textwidth-2\tabcolsep\relax}{\centering\vspace{3pt}\strut Emo8\strut\par\vspace{3pt}}
  & \parbox[c]{\dimexpr0.208768\textwidth-2\tabcolsep\relax}{\centering\vspace{3pt}\strut General Mixed Styles\strut\par\vspace{3pt}}
  & \parbox[c]{\dimexpr0.227747\textwidth-2\tabcolsep\relax}{\centering\vspace{3pt}\strut 8,930\strut\par\vspace{3pt}}
  & \parbox[c]{\dimexpr0.440122\textwidth-2\tabcolsep\relax}{\centering\vspace{3pt}\strut 8 Mikels emotion classes:\strut\par\vspace{3pt}} \\
\parbox[c]{\dimexpr0.123363\textwidth-2\tabcolsep\relax}{\centering\vspace{3pt}\strut FI\strut\par\vspace{3pt}}
  & \parbox[c]{\dimexpr0.208768\textwidth-2\tabcolsep\relax}{\centering\vspace{3pt}\strut Flickr/Instagram Web Images\strut\par\vspace{3pt}}
  & \parbox[c]{\dimexpr0.227747\textwidth-2\tabcolsep\relax}{\centering\vspace{3pt}\strut 23,308\strut\par\vspace{3pt}}
  & \parbox[c]{\dimexpr0.440122\textwidth-2\tabcolsep\relax}{\centering\vspace{3pt}\strut 8 Mikels Emotion Classes\strut\par\vspace{3pt}} \\
\parbox[c]{\dimexpr0.123363\textwidth-2\tabcolsep\relax}{\centering\vspace{3pt}\strut ArtPhoto\strut\par\vspace{3pt}}
  & \parbox[c]{\dimexpr0.208768\textwidth-2\tabcolsep\relax}{\centering\vspace{3pt}\strut Artistic Photographs\strut\par\vspace{3pt}}
  & \parbox[c]{\dimexpr0.227747\textwidth-2\tabcolsep\relax}{\centering\vspace{3pt}\strut 806\strut\par\vspace{3pt}}
  & \parbox[c]{\dimexpr0.440122\textwidth-2\tabcolsep\relax}{\centering\vspace{3pt}\strut 8 Mikels Emotion Classes\strut\par\vspace{3pt}} \\
\parbox[c]{\dimexpr0.123363\textwidth-2\tabcolsep\relax}{\centering\vspace{3pt}\strut Abstract\strut\par\vspace{3pt}}
  & \parbox[c]{\dimexpr0.208768\textwidth-2\tabcolsep\relax}{\centering\vspace{3pt}\strut Abstract Paintings\strut\par\vspace{3pt}}
  & \parbox[c]{\dimexpr0.227747\textwidth-2\tabcolsep\relax}{\centering\vspace{3pt}\strut 228 (Original Benchmark); 279 (KCDP)\strut\par\vspace{3pt}}
  & \parbox[c]{\dimexpr0.440122\textwidth-2\tabcolsep\relax}{\centering\vspace{3pt}\strut 8 Mikels Emotion Classes\strut\par\vspace{3pt}} \\
\bottomrule[1pt]
\end{tabular*}
\endgroup
\end{minipage}\par
\addvspace{6pt}

\par\addvspace{6pt}
\noindent\begin{minipage}{\textwidth}
\centering
\includegraphics[width=0.98\textwidth]{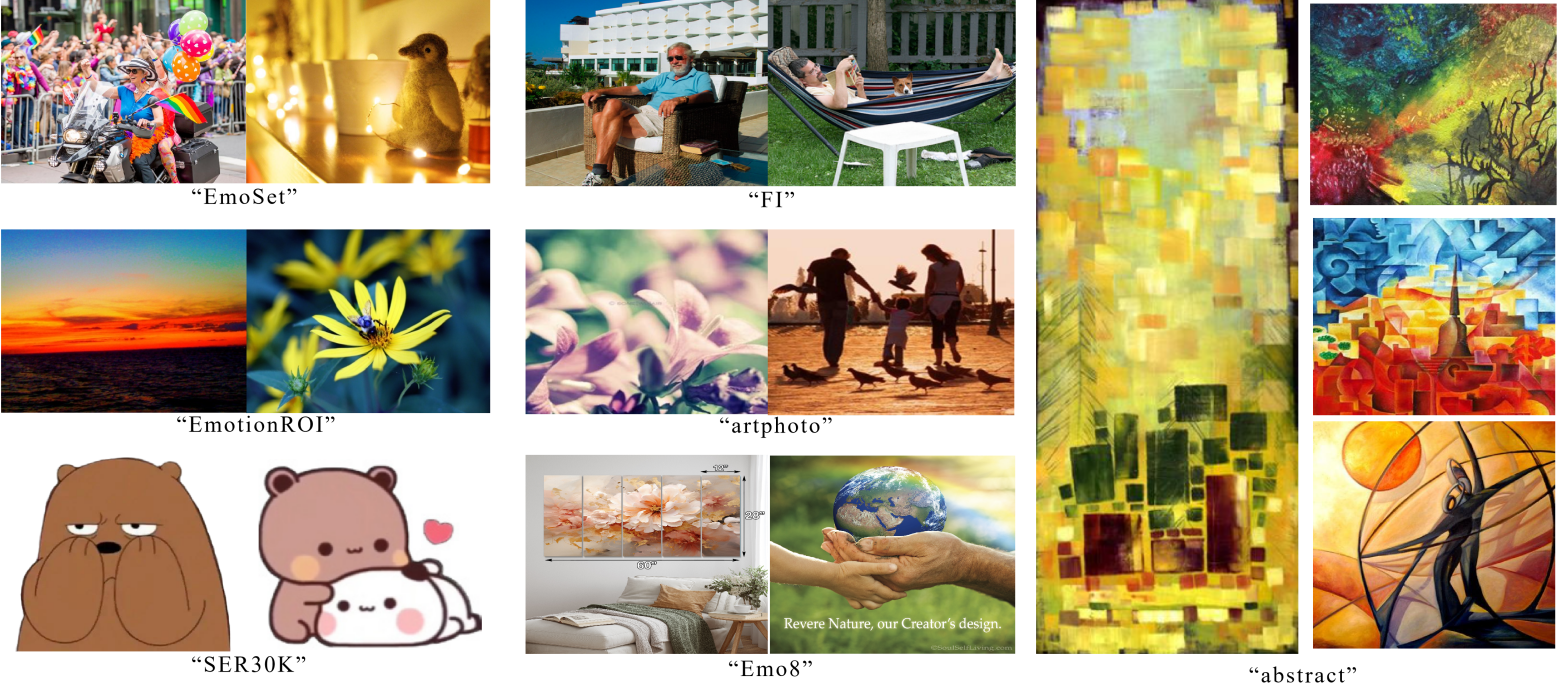}

\par\vspace{4pt}
{\centering\fontsize{10}{11}\selectfont Figure S1\quad Seven Visual Emotion Datasets\par}\vspace{4pt}
\end{minipage}\par
\addvspace{6pt}

\section*{\textbf{\boldmath S2\quad Unified Six-Class Label Space and Class Mapping}}

\subsection*{\textbf{\boldmath S2.1\quad Unified Label Order}}

\par\addvspace{6pt}
\noindent\begin{minipage}{\textwidth}
\centering
\begingroup
\fontsize{9.5}{9.975}\selectfont
\setlength{\tabcolsep}{3pt}
\renewcommand{\arraystretch}{1.05}
\setlength{\aboverulesep}{0pt}
\setlength{\belowrulesep}{0pt}
{\centering\fontsize{10}{11}\selectfont Table S2\quad Unified Six-Class Emotion Space\par}\vspace{4pt}
\begin{tabular*}{\textwidth}{@{\extracolsep{\fill}}*{4}{c}@{}}
\toprule[1pt]
\parbox[c]{\dimexpr0.052192\textwidth-2\tabcolsep\relax}{\centering\vspace{3pt}\strut \textbf{\boldmath ID}\strut\par\vspace{3pt}}
  & \parbox[c]{\dimexpr0.118618\textwidth-2\tabcolsep\relax}{\centering\vspace{3pt}\strut \textbf{\boldmath Unified Class}\strut\par\vspace{3pt}}
  & \parbox[c]{\dimexpr0.474473\textwidth-2\tabcolsep\relax}{\centering\vspace{3pt}\strut \textbf{\boldmath Aliases}\strut\par\vspace{3pt}}
  & \parbox[c]{\dimexpr0.354717\textwidth-2\tabcolsep\relax}{\centering\vspace{3pt}\strut \textbf{\boldmath Mapping Rule}\strut\par\vspace{3pt}} \\
\midrule[0.5pt]
\parbox[c]{\dimexpr0.052192\textwidth-2\tabcolsep\relax}{\centering\vspace{3pt}\strut 0\strut\par\vspace{3pt}}
  & \parbox[c]{\dimexpr0.118618\textwidth-2\tabcolsep\relax}{\centering\vspace{3pt}\strut surprise\strut\par\vspace{3pt}}
  & \parbox[c]{\dimexpr0.474473\textwidth-2\tabcolsep\relax}{\centering\vspace{3pt}\strut surprise, surprised, awe,excitement,excited\strut\par\vspace{3pt}}
  & \parbox[c]{\dimexpr0.354717\textwidth-2\tabcolsep\relax}{\centering\vspace{3pt}\strut awe and excitement are merged into surprise\strut\par\vspace{3pt}} \\
\parbox[c]{\dimexpr0.052192\textwidth-2\tabcolsep\relax}{\centering\vspace{3pt}\strut 1\strut\par\vspace{3pt}}
  & \parbox[c]{\dimexpr0.118618\textwidth-2\tabcolsep\relax}{\centering\vspace{3pt}\strut happy\strut\par\vspace{3pt}}
  & \parbox[c]{\dimexpr0.474473\textwidth-2\tabcolsep\relax}{\centering\vspace{3pt}\strut happy,happiness,joy,amusement,contentment,content\strut\par\vspace{3pt}}
  & \parbox[c]{\dimexpr0.354717\textwidth-2\tabcolsep\relax}{\centering\vspace{3pt}\strut amusement and contentment are merged into happy\strut\par\vspace{3pt}} \\
\parbox[c]{\dimexpr0.052192\textwidth-2\tabcolsep\relax}{\centering\vspace{3pt}\strut 2\strut\par\vspace{3pt}}
  & \parbox[c]{\dimexpr0.118618\textwidth-2\tabcolsep\relax}{\centering\vspace{3pt}\strut disgust\strut\par\vspace{3pt}}
  & \parbox[c]{\dimexpr0.474473\textwidth-2\tabcolsep\relax}{\centering\vspace{3pt}\strut disgust,disgusted\strut\par\vspace{3pt}}
  & \parbox[c]{\dimexpr0.354717\textwidth-2\tabcolsep\relax}{\centering\vspace{3pt}\strut Synonym Normalization\strut\par\vspace{3pt}} \\
\parbox[c]{\dimexpr0.052192\textwidth-2\tabcolsep\relax}{\centering\vspace{3pt}\strut 3\strut\par\vspace{3pt}}
  & \parbox[c]{\dimexpr0.118618\textwidth-2\tabcolsep\relax}{\centering\vspace{3pt}\strut fear\strut\par\vspace{3pt}}
  & \parbox[c]{\dimexpr0.474473\textwidth-2\tabcolsep\relax}{\centering\vspace{3pt}\strut fear,fearful\strut\par\vspace{3pt}}
  & \parbox[c]{\dimexpr0.354717\textwidth-2\tabcolsep\relax}{\centering\vspace{3pt}\strut Synonym Normalization\strut\par\vspace{3pt}} \\
\parbox[c]{\dimexpr0.052192\textwidth-2\tabcolsep\relax}{\centering\vspace{3pt}\strut 4\strut\par\vspace{3pt}}
  & \parbox[c]{\dimexpr0.118618\textwidth-2\tabcolsep\relax}{\centering\vspace{3pt}\strut sadness\strut\par\vspace{3pt}}
  & \parbox[c]{\dimexpr0.474473\textwidth-2\tabcolsep\relax}{\centering\vspace{3pt}\strut sadness,sad\strut\par\vspace{3pt}}
  & \parbox[c]{\dimexpr0.354717\textwidth-2\tabcolsep\relax}{\centering\vspace{3pt}\strut Synonym Normalization\strut\par\vspace{3pt}} \\
\parbox[c]{\dimexpr0.052192\textwidth-2\tabcolsep\relax}{\centering\vspace{3pt}\strut 5\strut\par\vspace{3pt}}
  & \parbox[c]{\dimexpr0.118618\textwidth-2\tabcolsep\relax}{\centering\vspace{3pt}\strut anger\strut\par\vspace{3pt}}
  & \parbox[c]{\dimexpr0.474473\textwidth-2\tabcolsep\relax}{\centering\vspace{3pt}\strut anger,angry\strut\par\vspace{3pt}}
  & \parbox[c]{\dimexpr0.354717\textwidth-2\tabcolsep\relax}{\centering\vspace{3pt}\strut Synonym Normalization\strut\par\vspace{3pt}} \\
\bottomrule[1pt]
\end{tabular*}
\endgroup
\end{minipage}\par
\addvspace{6pt}

Our mapping strategy is informed by this study\makebox[1em][c]{:}Knowledge-Aligned Counterfactual-Enhancement Diffusion Perception for Unsupervised Cross-Domain Visual Emotion Recognition\textquotedbl{} (CVPR 2025).For SER30K, samples labeled as Neutral are excluded to ensure consistency with the unified six-class emotion space.

Training, evaluation, attribute embeddings, and confusion matrices all follow the fixed order in Table S2. In particular, dimensions0--5of the class axis in attribute\_EMO.npy are aligned with the classifier output order.

\subsection*{\textbf{\boldmath S2.2\quad Mapping from the Mikels Eight Classes to the Unified Six Classes}}

\par\addvspace{6pt}
\noindent\begin{minipage}{\textwidth}
\centering
\begingroup
\fontsize{9.5}{9.975}\selectfont
\setlength{\tabcolsep}{3pt}
\renewcommand{\arraystretch}{1.05}
\setlength{\aboverulesep}{0pt}
\setlength{\belowrulesep}{0pt}
{\centering\fontsize{10}{11}\selectfont Table S3\quad Eight-to-Six Class Mapping for FI, EmoSet, ArtPhoto, and Abstract\par}\vspace{4pt}
\begin{tabular*}{\textwidth}{@{\extracolsep{\fill}}*{4}{c}@{}}
\toprule[1pt]
\parbox[c]{\dimexpr0.208768\textwidth-2\tabcolsep\relax}{\centering\vspace{3pt}\strut \textbf{\boldmath Original Eight Classes}\strut\par\vspace{3pt}}
  & \parbox[c]{\dimexpr0.199279\textwidth-2\tabcolsep\relax}{\centering\vspace{3pt}\strut \textbf{\boldmath Unified Six Classes}\strut\par\vspace{3pt}}
  & \parbox[c]{\dimexpr0.094895\textwidth-2\tabcolsep\relax}{\centering\vspace{3pt}\strut \textbf{\boldmath Unified ID}\strut\par\vspace{3pt}}
  & \parbox[c]{\dimexpr0.497058\textwidth-2\tabcolsep\relax}{\centering\vspace{3pt}\strut \textbf{\boldmath Processing}\strut\par\vspace{3pt}} \\
\midrule[0.5pt]
\parbox[c]{\dimexpr0.208768\textwidth-2\tabcolsep\relax}{\centering\vspace{3pt}\strut Amusement\strut\par\vspace{3pt}}
  & \parbox[c]{\dimexpr0.199279\textwidth-2\tabcolsep\relax}{\centering\vspace{3pt}\strut happy\strut\par\vspace{3pt}}
  & \parbox[c]{\dimexpr0.094895\textwidth-2\tabcolsep\relax}{\centering\vspace{3pt}\strut 1\strut\par\vspace{3pt}}
  & \parbox[c]{\dimexpr0.497058\textwidth-2\tabcolsep\relax}{\centering\vspace{3pt}\strut Merged as a Positive High-Valence Emotion\strut\par\vspace{3pt}} \\
\parbox[c]{\dimexpr0.208768\textwidth-2\tabcolsep\relax}{\centering\vspace{3pt}\strut Anger\strut\par\vspace{3pt}}
  & \parbox[c]{\dimexpr0.199279\textwidth-2\tabcolsep\relax}{\centering\vspace{3pt}\strut anger\strut\par\vspace{3pt}}
  & \parbox[c]{\dimexpr0.094895\textwidth-2\tabcolsep\relax}{\centering\vspace{3pt}\strut 5\strut\par\vspace{3pt}}
  & \parbox[c]{\dimexpr0.497058\textwidth-2\tabcolsep\relax}{\centering\vspace{3pt}\strut Retained\strut\par\vspace{3pt}} \\
\parbox[c]{\dimexpr0.208768\textwidth-2\tabcolsep\relax}{\centering\vspace{3pt}\strut Awe\strut\par\vspace{3pt}}
  & \parbox[c]{\dimexpr0.199279\textwidth-2\tabcolsep\relax}{\centering\vspace{3pt}\strut surprise\strut\par\vspace{3pt}}
  & \parbox[c]{\dimexpr0.094895\textwidth-2\tabcolsep\relax}{\centering\vspace{3pt}\strut 0\strut\par\vspace{3pt}}
  & \parbox[c]{\dimexpr0.497058\textwidth-2\tabcolsep\relax}{\centering\vspace{3pt}\strut Wonder/Awe Is Merged into Surprise\strut\par\vspace{3pt}} \\
\parbox[c]{\dimexpr0.208768\textwidth-2\tabcolsep\relax}{\centering\vspace{3pt}\strut Contentment\strut\par\vspace{3pt}}
  & \parbox[c]{\dimexpr0.199279\textwidth-2\tabcolsep\relax}{\centering\vspace{3pt}\strut happy\strut\par\vspace{3pt}}
  & \parbox[c]{\dimexpr0.094895\textwidth-2\tabcolsep\relax}{\centering\vspace{3pt}\strut 1\strut\par\vspace{3pt}}
  & \parbox[c]{\dimexpr0.497058\textwidth-2\tabcolsep\relax}{\centering\vspace{3pt}\strut Contentment Is Merged into Happy\strut\par\vspace{3pt}} \\
\parbox[c]{\dimexpr0.208768\textwidth-2\tabcolsep\relax}{\centering\vspace{3pt}\strut Disgust\strut\par\vspace{3pt}}
  & \parbox[c]{\dimexpr0.199279\textwidth-2\tabcolsep\relax}{\centering\vspace{3pt}\strut disgust\strut\par\vspace{3pt}}
  & \parbox[c]{\dimexpr0.094895\textwidth-2\tabcolsep\relax}{\centering\vspace{3pt}\strut 2\strut\par\vspace{3pt}}
  & \parbox[c]{\dimexpr0.497058\textwidth-2\tabcolsep\relax}{\centering\vspace{3pt}\strut Retained\strut\par\vspace{3pt}} \\
\parbox[c]{\dimexpr0.208768\textwidth-2\tabcolsep\relax}{\centering\vspace{3pt}\strut Excitement\strut\par\vspace{3pt}}
  & \parbox[c]{\dimexpr0.199279\textwidth-2\tabcolsep\relax}{\centering\vspace{3pt}\strut surprise\strut\par\vspace{3pt}}
  & \parbox[c]{\dimexpr0.094895\textwidth-2\tabcolsep\relax}{\centering\vspace{3pt}\strut 0\strut\par\vspace{3pt}}
  & \parbox[c]{\dimexpr0.497058\textwidth-2\tabcolsep\relax}{\centering\vspace{3pt}\strut Excitement Is Merged into Surprise\strut\par\vspace{3pt}} \\
\parbox[c]{\dimexpr0.208768\textwidth-2\tabcolsep\relax}{\centering\vspace{3pt}\strut Fear\strut\par\vspace{3pt}}
  & \parbox[c]{\dimexpr0.199279\textwidth-2\tabcolsep\relax}{\centering\vspace{3pt}\strut fear\strut\par\vspace{3pt}}
  & \parbox[c]{\dimexpr0.094895\textwidth-2\tabcolsep\relax}{\centering\vspace{3pt}\strut 3\strut\par\vspace{3pt}}
  & \parbox[c]{\dimexpr0.497058\textwidth-2\tabcolsep\relax}{\centering\vspace{3pt}\strut Retained\strut\par\vspace{3pt}} \\
\parbox[c]{\dimexpr0.208768\textwidth-2\tabcolsep\relax}{\centering\vspace{3pt}\strut Sadness\strut\par\vspace{3pt}}
  & \parbox[c]{\dimexpr0.199279\textwidth-2\tabcolsep\relax}{\centering\vspace{3pt}\strut sadness\strut\par\vspace{3pt}}
  & \parbox[c]{\dimexpr0.094895\textwidth-2\tabcolsep\relax}{\centering\vspace{3pt}\strut 4\strut\par\vspace{3pt}}
  & \parbox[c]{\dimexpr0.497058\textwidth-2\tabcolsep\relax}{\centering\vspace{3pt}\strut Retained\strut\par\vspace{3pt}} \\
\bottomrule[1pt]
\end{tabular*}
\endgroup
\end{minipage}\par
\addvspace{6pt}

\section*{\textbf{\boldmath S3\quad GPT-5-Generated Class-Level Attribute Texts}}

\subsection*{\textbf{\boldmath S3.1\quad Generation and Usage}}

GPT-5 is used to generate four attribute descriptions for each emotion class. The final results are stored in clip/attribute\_input\_example.json, comprising six classes\ensuremath{\times}four descriptions = 24 descriptions. These descriptions broadly cover facial expressions, human actions, scenes, and object/interaction evidence. They are not obtained through online GPT-5 calls during inference; instead, they are generated offline, manually fixed, and then converted into semantic vectors by the CLIP text encoder.

The GPT-5 generation prompt is as follows: \textquotedbl{}Generate 4 distinguishable attributes for category [X] in an image. The attributes are: Facial Expression, Human Action, Scene Type, and Object Class.\textquotedbl{}

\par\addvspace{6pt}
\noindent\begin{minipage}{\textwidth}
\centering
\begingroup
\fontsize{9.5}{9.975}\selectfont
\setlength{\tabcolsep}{3pt}
\renewcommand{\arraystretch}{1.05}
\setlength{\aboverulesep}{0pt}
\setlength{\belowrulesep}{0pt}
{\centering\fontsize{10}{11}\selectfont Table S4\quad The GPT-5-Generated and Fixed Class-Level Attribute Descriptions\par}\vspace{4pt}
\begin{tabular*}{\textwidth}{@{\extracolsep{\fill}}*{2}{c}@{}}
\toprule[1pt]
\parbox[c]{\dimexpr0.170810\textwidth-2\tabcolsep\relax}{\centering\vspace{3pt}\strut \textbf{\boldmath EmotionCategory}\strut\par\vspace{3pt}}
  & \parbox[c]{\dimexpr0.829190\textwidth-2\tabcolsep\relax}{\centering\vspace{3pt}\strut \textbf{\boldmath Attributes}\strut\par\vspace{3pt}} \\
\midrule[0.5pt]
\parbox[c]{\dimexpr0.170810\textwidth-2\tabcolsep\relax}{\centering\vspace{3pt}\strut surprise\strut\par\vspace{3pt}}
  & \parbox[c]{\dimexpr0.829190\textwidth-2\tabcolsep\relax}{\centering\vspace{3pt}\strut raised eyebrows, open mouth; sudden recoil or freeze response; unexpected event scene (explosion, reveal moment); unusual object or anomaly (gift box, sudden appearance item)\strut\par\vspace{3pt}} \\
\parbox[c]{\dimexpr0.170810\textwidth-2\tabcolsep\relax}{\centering\vspace{3pt}\strut happy\strut\par\vspace{3pt}}
  & \parbox[c]{\dimexpr0.829190\textwidth-2\tabcolsep\relax}{\centering\vspace{3pt}\strut smiling, raised cheeks; jumping, laughing, hugging; festive or celebratory scene (party, sunshine park); balloons / gifts / celebratory objects\strut\par\vspace{3pt}} \\
\parbox[c]{\dimexpr0.170810\textwidth-2\tabcolsep\relax}{\centering\vspace{3pt}\strut disgust\strut\par\vspace{3pt}}
  & \parbox[c]{\dimexpr0.829190\textwidth-2\tabcolsep\relax}{\centering\vspace{3pt}\strut wrinkled nose, curled lip; pulling away or rejecting something; dirty or unpleasant environment (garbage, decay); spoiled food / contaminated object\strut\par\vspace{3pt}} \\
\parbox[c]{\dimexpr0.170810\textwidth-2\tabcolsep\relax}{\centering\vspace{3pt}\strut fear\strut\par\vspace{3pt}}
  & \parbox[c]{\dimexpr0.829190\textwidth-2\tabcolsep\relax}{\centering\vspace{3pt}\strut wide eyes, raised eyebrows; cowering or backing away; dark or threatening environment (night alley, forest); threatening figure or danger source (monster, weapon silhouette)\strut\par\vspace{3pt}} \\
\parbox[c]{\dimexpr0.170810\textwidth-2\tabcolsep\relax}{\centering\vspace{3pt}\strut sadness\strut\par\vspace{3pt}}
  & \parbox[c]{\dimexpr0.829190\textwidth-2\tabcolsep\relax}{\centering\vspace{3pt}\strut downcast eyes, frown; slumped posture or crying; isolated or empty scene (rainy street, empty room); personal belongings (lost items, broken photo frame)\strut\par\vspace{3pt}} \\
\parbox[c]{\dimexpr0.170810\textwidth-2\tabcolsep\relax}{\centering\vspace{3pt}\strut anger\strut\par\vspace{3pt}}
  & \parbox[c]{\dimexpr0.829190\textwidth-2\tabcolsep\relax}{\centering\vspace{3pt}\strut furrowed brows, clenched jaw; yelling or pointing aggressively; conflict scene (argument or confrontation); broken objects / tense interpersonal interaction\strut\par\vspace{3pt}} \\
\bottomrule[1pt]
\end{tabular*}
\endgroup
\end{minipage}\par
\addvspace{6pt}

For encoding, each description is tokenized and encoded by CLIP to obtain a 512-dimensional text embedding. The embeddings are L2-normalized and arranged as [class, attribute slot, dimension]. During training, the model performs image-conditioned weighted aggregation over the four attributes of each class and then fuses the result with the visual representation.

\section*{\textbf{\boldmath S4\quad Multi-Aspect Semantic Descriptions for the Six Aspects}}

We use six predefined semantic aspects to guide affective representation learning: facial expression, objects, scenes, human actions, brightness, and colorfulness. Four fixed English query prototypes are specified for each aspect in masp\_query\_prototypes.json, yielding 24 prototypes in total. These texts are distinct from the GPT-5-generated class-level attributes.

\par\addvspace{6pt}
\noindent\begin{minipage}{\textwidth}
\centering
\begingroup
\fontsize{9.5}{9.975}\selectfont
\setlength{\tabcolsep}{3pt}
\renewcommand{\arraystretch}{1.05}
\setlength{\aboverulesep}{0pt}
\setlength{\belowrulesep}{0pt}
{\centering\fontsize{10}{11}\selectfont Table S5\quad Four Fixed Query Prototypes for Each of the Six Aspects (24 in Total)\par}\vspace{4pt}
\begin{tabular*}{\textwidth}{@{\extracolsep{\fill}}*{2}{c}@{}}
\toprule[1pt]
\parbox[c]{\dimexpr0.156576\textwidth-2\tabcolsep\relax}{\centering\vspace{3pt}\strut \textbf{\boldmath Aspect}\strut\par\vspace{3pt}}
  & \parbox[c]{\dimexpr0.843424\textwidth-2\tabcolsep\relax}{\centering\vspace{3pt}\strut \textbf{\boldmath Semantic Descriptions}\strut\par\vspace{3pt}} \\
\midrule[0.5pt]
\parbox[c]{\dimexpr0.156576\textwidth-2\tabcolsep\relax}{\centering\vspace{3pt}\strut Facial Expression\strut\par\vspace{3pt}}
  & \parbox[c]{\dimexpr0.843424\textwidth-2\tabcolsep\relax}{\centering\vspace{3pt}\strut a person's visible facial expression; emotion-related cues in the eyes and eyebrows; emotion-related cues in the mouth and cheeks; the most emotionally expressive face in an image\strut\par\vspace{3pt}} \\
\parbox[c]{\dimexpr0.156576\textwidth-2\tabcolsep\relax}{\centering\vspace{3pt}\strut Object\strut\par\vspace{3pt}}
  & \parbox[c]{\dimexpr0.843424\textwidth-2\tabcolsep\relax}{\centering\vspace{3pt}\strut the main visible objects and entities in an image; foreground objects that attract visual attention; objects that carry emotional meaning in an image; interactions among salient objects in an image\strut\par\vspace{3pt}} \\
\parbox[c]{\dimexpr0.156576\textwidth-2\tabcolsep\relax}{\centering\vspace{3pt}\strut Scene\strut\par\vspace{3pt}}
  & \parbox[c]{\dimexpr0.843424\textwidth-2\tabcolsep\relax}{\centering\vspace{3pt}\strut the overall scene and setting of an image; the background environment and surroundings; the indoor or outdoor place shown in an image; the spatial context in which an event occurs\strut\par\vspace{3pt}} \\
\parbox[c]{\dimexpr0.156576\textwidth-2\tabcolsep\relax}{\centering\vspace{3pt}\strut Human Action\strut\par\vspace{3pt}}
  & \parbox[c]{\dimexpr0.843424\textwidth-2\tabcolsep\relax}{\centering\vspace{3pt}\strut a person's visible action in an image; a person's body pose and posture; a person's gesture and movement; a person's interaction with people or objects\strut\par\vspace{3pt}} \\
\parbox[c]{\dimexpr0.156576\textwidth-2\tabcolsep\relax}{\centering\vspace{3pt}\strut Brightness\strut\par\vspace{3pt}}
  & \parbox[c]{\dimexpr0.843424\textwidth-2\tabcolsep\relax}{\centering\vspace{3pt}\strut the overall illumination level of an image; bright and highlighted regions in an image; dark and shadowed regions in an image; the contrast between light and dark areas\strut\par\vspace{3pt}} \\
\parbox[c]{\dimexpr0.156576\textwidth-2\tabcolsep\relax}{\centering\vspace{3pt}\strut Colorfulness\strut\par\vspace{3pt}}
  & \parbox[c]{\dimexpr0.843424\textwidth-2\tabcolsep\relax}{\centering\vspace{3pt}\strut the overall color saturation of an image; vivid and intense colors in an image; muted and desaturated colors in an image; the dominant color palette and color richness\strut\par\vspace{3pt}} \\
\bottomrule[1pt]
\end{tabular*}
\endgroup
\end{minipage}\par
\addvspace{6pt}

\section*{\textbf{\boldmath S5\quad Computation of MMD, Fr\'{e}chet Distance, and PAD}}

\subsection*{\textbf{\boldmath S5.1\quad Shared Sampling and Feature Protocol}}

The MMD/FID and PAD scripts first load source- and target-domain samples separately and then perform approximately class-balanced sampling in the unified six-class space. This strategy reduces contamination of the estimated domain discrepancy by differences in class priors. Lower values of all three metrics generally indicate smaller domain discrepancies.

\par\addvspace{6pt}
\noindent\begin{minipage}{\textwidth}
\centering
\begingroup
\fontsize{9.5}{9.975}\selectfont
\setlength{\tabcolsep}{3pt}
\renewcommand{\arraystretch}{1.05}
\setlength{\aboverulesep}{0pt}
\setlength{\belowrulesep}{0pt}
{\centering\fontsize{10}{11}\selectfont Table S6\quad Implementation Summary of the Three Domain-Discrepancy Metrics\par}\vspace{4pt}
\begin{tabular*}{\textwidth}{@{\extracolsep{\fill}}*{4}{c}@{}}
\toprule[1pt]
\parbox[c]{\dimexpr0.085405\textwidth-2\tabcolsep\relax}{\centering\vspace{3pt}\strut \textbf{\boldmath Metric}\strut\par\vspace{3pt}}
  & \parbox[c]{\dimexpr0.213513\textwidth-2\tabcolsep\relax}{\centering\vspace{3pt}\strut \textbf{\boldmath Input Feature}\strut\par\vspace{3pt}}
  & \parbox[c]{\dimexpr0.322642\textwidth-2\tabcolsep\relax}{\centering\vspace{3pt}\strut \textbf{\boldmath Estimator}\strut\par\vspace{3pt}}
  & \parbox[c]{\dimexpr0.378440\textwidth-2\tabcolsep\relax}{\centering\vspace{3pt}\strut \textbf{\boldmath Numerical Interpretation}\strut\par\vspace{3pt}} \\
\midrule[0.5pt]
\parbox[c]{\dimexpr0.085405\textwidth-2\tabcolsep\relax}{\centering\vspace{3pt}\strut MMD\textsuperscript{2}\strut\par\vspace{3pt}}
  & \parbox[c]{\dimexpr0.213513\textwidth-2\tabcolsep\relax}{\centering\vspace{3pt}\strut Raw CLIP image\_512;\strut\par\vspace{3pt}}
  & \parbox[c]{\dimexpr0.322642\textwidth-2\tabcolsep\relax}{\centering\vspace{3pt}\strut Unbiased quadratic estimator with a mixture of RBF kernels\strut\par\vspace{3pt}}
  & \parbox[c]{\dimexpr0.378440\textwidth-2\tabcolsep\relax}{\centering\vspace{3pt}\strut Lower values indicate closer domain distributions; the unbiased finite-sample estimate may be slightly below 0\strut\par\vspace{3pt}} \\
\parbox[c]{\dimexpr0.085405\textwidth-2\tabcolsep\relax}{\centering\vspace{3pt}\strut FID\strut\par\vspace{3pt}}
  & \parbox[c]{\dimexpr0.213513\textwidth-2\tabcolsep\relax}{\centering\vspace{3pt}\strut The same batch of unnormalized CLIP/CLS features\strut\par\vspace{3pt}}
  & \parbox[c]{\dimexpr0.322642\textwidth-2\tabcolsep\relax}{\centering\vspace{3pt}\strut Fr\'{e}chet Distance between gaussian means and covariances\strut\par\vspace{3pt}}
  & \parbox[c]{\dimexpr0.378440\textwidth-2\tabcolsep\relax}{\centering\vspace{3pt}\strut Lower values indicate closer distributions\strut\par\vspace{3pt}} \\
\parbox[c]{\dimexpr0.085405\textwidth-2\tabcolsep\relax}{\centering\vspace{3pt}\strut PAD\strut\par\vspace{3pt}}
  & \parbox[c]{\dimexpr0.213513\textwidth-2\tabcolsep\relax}{\centering\vspace{3pt}\strut PAD-CLIP 512-dimensional features \strut\par\vspace{3pt}}
  & \parbox[c]{\dimexpr0.322642\textwidth-2\tabcolsep\relax}{\centering\vspace{3pt}\strut Train a binary domain discriminator and compute 2(1\ensuremath{-}2\ensuremath{\varepsilon}) Using the held-out Error \ensuremath{\varepsilon}\strut\par\vspace{3pt}}
  & \parbox[c]{\dimexpr0.378440\textwidth-2\tabcolsep\relax}{\centering\vspace{3pt}\strut Clipped to [0, 2]; 0 Indicates indistinguishable domains, whereas 2 indicates perfectly distinguishable domains\strut\par\vspace{3pt}} \\
\bottomrule[1pt]
\end{tabular*}
\endgroup
\end{minipage}\par
\addvspace{6pt}

\section*{\textbf{\boldmath S6\quad Complete Experimental Results}}

This section provides the complete statistical results that are rounded to two decimal places in the main paper due to space constraints. Unless otherwise specified, all results report classification accuracy over five random seeds (\%, mean \ensuremath{\pm} standard deviation). R, S, P, A, U, and F denote EmotionROI, SER30K, Abstract, ArtPhoto, Emo8, and FI, respectively; Avg is the arithmetic mean across the target domains.

\subsection*{\textbf{\boldmath S6.1\quad Component Ablation Study}}

\par\addvspace{6pt}
\noindent\begin{minipage}{\textwidth}
\centering
\begingroup
\fontsize{9.5}{9.975}\selectfont
\setlength{\tabcolsep}{3pt}
\renewcommand{\arraystretch}{1.05}
\setlength{\aboverulesep}{0pt}
\setlength{\belowrulesep}{0pt}
{\centering\fontsize{10}{11}\selectfont Table S7\quad Complete Component Ablation Results for AMDRE and ESS (EmoSet\ensuremath{\rightarrow}Five Target Domains, 5-Shot)\par}\vspace{4pt}
\begin{tabular*}{\textwidth}{@{\extracolsep{\fill}}*{7}{c}@{}}
\toprule[1pt]
\parbox[c]{\dimexpr0.170810\textwidth-2\tabcolsep\relax}{\centering\vspace{3pt}\strut \textbf{\boldmath Variant}\strut\par\vspace{3pt}}
  & \parbox[c]{\dimexpr0.147087\textwidth-2\tabcolsep\relax}{\centering\vspace{3pt}\strut \textbf{\boldmath R}\strut\par\vspace{3pt}}
  & \parbox[c]{\dimexpr0.147087\textwidth-2\tabcolsep\relax}{\centering\vspace{3pt}\strut \textbf{\boldmath S}\strut\par\vspace{3pt}}
  & \parbox[c]{\dimexpr0.147087\textwidth-2\tabcolsep\relax}{\centering\vspace{3pt}\strut \textbf{\boldmath P}\strut\par\vspace{3pt}}
  & \parbox[c]{\dimexpr0.147087\textwidth-2\tabcolsep\relax}{\centering\vspace{3pt}\strut \textbf{\boldmath A}\strut\par\vspace{3pt}}
  & \parbox[c]{\dimexpr0.147087\textwidth-2\tabcolsep\relax}{\centering\vspace{3pt}\strut \textbf{\boldmath U}\strut\par\vspace{3pt}}
  & \parbox[c]{\dimexpr0.093755\textwidth-2\tabcolsep\relax}{\centering\vspace{3pt}\strut \textbf{\boldmath Avg}\strut\par\vspace{3pt}} \\
\midrule[0.5pt]
\parbox[c]{\dimexpr0.170810\textwidth-2\tabcolsep\relax}{\centering\vspace{3pt}\strut Baseline\strut\par\vspace{3pt}}
  & \parbox[c]{\dimexpr0.147087\textwidth-2\tabcolsep\relax}{\centering\vspace{3pt}\strut 52.46\ensuremath{\pm}3.35\strut\par\vspace{3pt}}
  & \parbox[c]{\dimexpr0.147087\textwidth-2\tabcolsep\relax}{\centering\vspace{3pt}\strut 55.32\ensuremath{\pm}5.26\strut\par\vspace{3pt}}
  & \parbox[c]{\dimexpr0.147087\textwidth-2\tabcolsep\relax}{\centering\vspace{3pt}\strut 35.79\ensuremath{\pm}2.16\strut\par\vspace{3pt}}
  & \parbox[c]{\dimexpr0.147087\textwidth-2\tabcolsep\relax}{\centering\vspace{3pt}\strut 39.01\ensuremath{\pm}2.47\strut\par\vspace{3pt}}
  & \parbox[c]{\dimexpr0.147087\textwidth-2\tabcolsep\relax}{\centering\vspace{3pt}\strut 47.91\ensuremath{\pm}2.04\strut\par\vspace{3pt}}
  & \parbox[c]{\dimexpr0.093755\textwidth-2\tabcolsep\relax}{\centering\vspace{3pt}\strut 46.10\strut\par\vspace{3pt}} \\
\parbox[c]{\dimexpr0.170810\textwidth-2\tabcolsep\relax}{\centering\vspace{3pt}\strut w/ ESS\strut\par\vspace{3pt}}
  & \parbox[c]{\dimexpr0.147087\textwidth-2\tabcolsep\relax}{\centering\vspace{3pt}\strut 51.55\ensuremath{\pm}4.12\strut\par\vspace{3pt}}
  & \parbox[c]{\dimexpr0.147087\textwidth-2\tabcolsep\relax}{\centering\vspace{3pt}\strut 57.57\ensuremath{\pm}6.01\strut\par\vspace{3pt}}
  & \parbox[c]{\dimexpr0.147087\textwidth-2\tabcolsep\relax}{\centering\vspace{3pt}\strut 37.29\ensuremath{\pm}2.77\strut\par\vspace{3pt}}
  & \parbox[c]{\dimexpr0.147087\textwidth-2\tabcolsep\relax}{\centering\vspace{3pt}\strut 37.44\ensuremath{\pm}2.54\strut\par\vspace{3pt}}
  & \parbox[c]{\dimexpr0.147087\textwidth-2\tabcolsep\relax}{\centering\vspace{3pt}\strut 47.82\ensuremath{\pm}4.79\strut\par\vspace{3pt}}
  & \parbox[c]{\dimexpr0.093755\textwidth-2\tabcolsep\relax}{\centering\vspace{3pt}\strut 46.33\strut\par\vspace{3pt}} \\
\parbox[c]{\dimexpr0.170810\textwidth-2\tabcolsep\relax}{\centering\vspace{3pt}\strut w/ AMDRE\strut\par\vspace{3pt}}
  & \parbox[c]{\dimexpr0.147087\textwidth-2\tabcolsep\relax}{\centering\vspace{3pt}\strut 54.92\ensuremath{\pm}2.41\strut\par\vspace{3pt}}
  & \parbox[c]{\dimexpr0.147087\textwidth-2\tabcolsep\relax}{\centering\vspace{3pt}\strut 56.89\ensuremath{\pm}4.14\strut\par\vspace{3pt}}
  & \parbox[c]{\dimexpr0.147087\textwidth-2\tabcolsep\relax}{\centering\vspace{3pt}\strut 36.36\ensuremath{\pm}5.28\strut\par\vspace{3pt}}
  & \parbox[c]{\dimexpr0.147087\textwidth-2\tabcolsep\relax}{\centering\vspace{3pt}\strut 38.86\ensuremath{\pm}1.85\strut\par\vspace{3pt}}
  & \parbox[c]{\dimexpr0.147087\textwidth-2\tabcolsep\relax}{\centering\vspace{3pt}\strut 49.31\ensuremath{\pm}2.59\strut\par\vspace{3pt}}
  & \parbox[c]{\dimexpr0.093755\textwidth-2\tabcolsep\relax}{\centering\vspace{3pt}\strut 47.27\strut\par\vspace{3pt}} \\
\parbox[c]{\dimexpr0.170810\textwidth-2\tabcolsep\relax}{\centering\vspace{3pt}\strut w/ Both \strut\par\vspace{3pt}}
  & \parbox[c]{\dimexpr0.147087\textwidth-2\tabcolsep\relax}{\centering\vspace{3pt}\strut 54.31\ensuremath{\pm}2.96\strut\par\vspace{3pt}}
  & \parbox[c]{\dimexpr0.147087\textwidth-2\tabcolsep\relax}{\centering\vspace{3pt}\strut 60.11\ensuremath{\pm}4.64\strut\par\vspace{3pt}}
  & \parbox[c]{\dimexpr0.147087\textwidth-2\tabcolsep\relax}{\centering\vspace{3pt}\strut 42.21\ensuremath{\pm}2.85\strut\par\vspace{3pt}}
  & \parbox[c]{\dimexpr0.147087\textwidth-2\tabcolsep\relax}{\centering\vspace{3pt}\strut 39.83\ensuremath{\pm}2.22\strut\par\vspace{3pt}}
  & \parbox[c]{\dimexpr0.147087\textwidth-2\tabcolsep\relax}{\centering\vspace{3pt}\strut 49.00\ensuremath{\pm}3.63\strut\par\vspace{3pt}}
  & \parbox[c]{\dimexpr0.093755\textwidth-2\tabcolsep\relax}{\centering\vspace{3pt}\strut 49.09\strut\par\vspace{3pt}} \\
\bottomrule[1pt]
\end{tabular*}
\par\vspace{3pt}{\centering\fontsize{10}{11}\selectfont Baseline denotes the closed-set OSLoPrompt adaptation used in the main paper. The main paper reports the w/ AMDRE and w/ Both variants.\par}
\endgroup
\end{minipage}\par
\addvspace{6pt}

\subsection*{\textbf{\boldmath S6.2\quad Comparison of Fusion Strategies}}

\par\addvspace{6pt}
\noindent\begin{minipage}{\textwidth}
\centering
\begingroup
\fontsize{9.5}{9.975}\selectfont
\setlength{\tabcolsep}{3pt}
\renewcommand{\arraystretch}{1.05}
\setlength{\aboverulesep}{0pt}
\setlength{\belowrulesep}{0pt}
{\centering\fontsize{10}{11}\selectfont Table S8\quad Results for Different Fusion Strategies (EmoSet\ensuremath{\rightarrow}Six Target Domains, 5-Shot)\par}\vspace{4pt}
\begin{tabular*}{\textwidth}{@{\extracolsep{\fill}}*{7}{c}@{}}
\toprule[1pt]
\parbox[c]{\dimexpr0.208768\textwidth-2\tabcolsep\relax}{\centering\vspace{3pt}\strut \textbf{\boldmath Fusion strategy}\strut\par\vspace{3pt}}
  & \parbox[c]{\dimexpr0.131904\textwidth-2\tabcolsep\relax}{\centering\vspace{3pt}\strut \textbf{\boldmath R}\strut\par\vspace{3pt}}
  & \parbox[c]{\dimexpr0.131904\textwidth-2\tabcolsep\relax}{\centering\vspace{3pt}\strut \textbf{\boldmath S}\strut\par\vspace{3pt}}
  & \parbox[c]{\dimexpr0.131904\textwidth-2\tabcolsep\relax}{\centering\vspace{3pt}\strut \textbf{\boldmath P}\strut\par\vspace{3pt}}
  & \parbox[c]{\dimexpr0.131904\textwidth-2\tabcolsep\relax}{\centering\vspace{3pt}\strut \textbf{\boldmath A}\strut\par\vspace{3pt}}
  & \parbox[c]{\dimexpr0.131904\textwidth-2\tabcolsep\relax}{\centering\vspace{3pt}\strut \textbf{\boldmath U}\strut\par\vspace{3pt}}
  & \parbox[c]{\dimexpr0.131712\textwidth-2\tabcolsep\relax}{\centering\vspace{3pt}\strut \textbf{\boldmath F}\strut\par\vspace{3pt}} \\
\midrule[0.5pt]
\parbox[c]{\dimexpr0.208768\textwidth-2\tabcolsep\relax}{\centering\vspace{3pt}\strut Baseline\strut\par\vspace{3pt}}
  & \parbox[c]{\dimexpr0.131904\textwidth-2\tabcolsep\relax}{\centering\vspace{3pt}\strut 52.46\ensuremath{\pm}3.35\strut\par\vspace{3pt}}
  & \parbox[c]{\dimexpr0.131904\textwidth-2\tabcolsep\relax}{\centering\vspace{3pt}\strut 55.32\ensuremath{\pm}5.26\strut\par\vspace{3pt}}
  & \parbox[c]{\dimexpr0.131904\textwidth-2\tabcolsep\relax}{\centering\vspace{3pt}\strut 35.79\ensuremath{\pm}2.16\strut\par\vspace{3pt}}
  & \parbox[c]{\dimexpr0.131904\textwidth-2\tabcolsep\relax}{\centering\vspace{3pt}\strut 39.01\ensuremath{\pm}2.47\strut\par\vspace{3pt}}
  & \parbox[c]{\dimexpr0.131904\textwidth-2\tabcolsep\relax}{\centering\vspace{3pt}\strut 47.91\ensuremath{\pm}2.04\strut\par\vspace{3pt}}
  & \parbox[c]{\dimexpr0.131712\textwidth-2\tabcolsep\relax}{\centering\vspace{3pt}\strut 46.69\ensuremath{\pm}5.02\strut\par\vspace{3pt}} \\
\parbox[c]{\dimexpr0.208768\textwidth-2\tabcolsep\relax}{\centering\vspace{3pt}\strut No fusion layer\strut\par\vspace{3pt}}
  & \parbox[c]{\dimexpr0.131904\textwidth-2\tabcolsep\relax}{\centering\vspace{3pt}\strut 54.98\ensuremath{\pm}2.20\strut\par\vspace{3pt}}
  & \parbox[c]{\dimexpr0.131904\textwidth-2\tabcolsep\relax}{\centering\vspace{3pt}\strut 58.84\ensuremath{\pm}4.61\strut\par\vspace{3pt}}
  & \parbox[c]{\dimexpr0.131904\textwidth-2\tabcolsep\relax}{\centering\vspace{3pt}\strut 36.64\ensuremath{\pm}4.86\strut\par\vspace{3pt}}
  & \parbox[c]{\dimexpr0.131904\textwidth-2\tabcolsep\relax}{\centering\vspace{3pt}\strut 38.91\ensuremath{\pm}2.27\strut\par\vspace{3pt}}
  & \parbox[c]{\dimexpr0.131904\textwidth-2\tabcolsep\relax}{\centering\vspace{3pt}\strut 49.24\ensuremath{\pm}2.10\strut\par\vspace{3pt}}
  & \parbox[c]{\dimexpr0.131712\textwidth-2\tabcolsep\relax}{\centering\vspace{3pt}\strut Not reported\strut\par\vspace{3pt}} \\
\parbox[c]{\dimexpr0.208768\textwidth-2\tabcolsep\relax}{\centering\vspace{3pt}\strut Gated residual MoE\strut\par\vspace{3pt}}
  & \parbox[c]{\dimexpr0.131904\textwidth-2\tabcolsep\relax}{\centering\vspace{3pt}\strut 53.67\ensuremath{\pm}2.70\strut\par\vspace{3pt}}
  & \parbox[c]{\dimexpr0.131904\textwidth-2\tabcolsep\relax}{\centering\vspace{3pt}\strut 61.97\ensuremath{\pm}4.08\strut\par\vspace{3pt}}
  & \parbox[c]{\dimexpr0.131904\textwidth-2\tabcolsep\relax}{\centering\vspace{3pt}\strut 36.64\ensuremath{\pm}3.87\strut\par\vspace{3pt}}
  & \parbox[c]{\dimexpr0.131904\textwidth-2\tabcolsep\relax}{\centering\vspace{3pt}\strut 40.02\ensuremath{\pm}2.32\strut\par\vspace{3pt}}
  & \parbox[c]{\dimexpr0.131904\textwidth-2\tabcolsep\relax}{\centering\vspace{3pt}\strut 47.98\ensuremath{\pm}3.75\strut\par\vspace{3pt}}
  & \parbox[c]{\dimexpr0.131712\textwidth-2\tabcolsep\relax}{\centering\vspace{3pt}\strut 48.16\ensuremath{\pm}5.53\strut\par\vspace{3pt}} \\
\parbox[c]{\dimexpr0.208768\textwidth-2\tabcolsep\relax}{\centering\vspace{3pt}\strut Global-query CA\strut\par\vspace{3pt}}
  & \parbox[c]{\dimexpr0.131904\textwidth-2\tabcolsep\relax}{\centering\vspace{3pt}\strut 51.14\ensuremath{\pm}4.42\strut\par\vspace{3pt}}
  & \parbox[c]{\dimexpr0.131904\textwidth-2\tabcolsep\relax}{\centering\vspace{3pt}\strut 57.40\ensuremath{\pm}6.81\strut\par\vspace{3pt}}
  & \parbox[c]{\dimexpr0.131904\textwidth-2\tabcolsep\relax}{\centering\vspace{3pt}\strut 38.07\ensuremath{\pm}4.86\strut\par\vspace{3pt}}
  & \parbox[c]{\dimexpr0.131904\textwidth-2\tabcolsep\relax}{\centering\vspace{3pt}\strut 37.52\ensuremath{\pm}2.78\strut\par\vspace{3pt}}
  & \parbox[c]{\dimexpr0.131904\textwidth-2\tabcolsep\relax}{\centering\vspace{3pt}\strut 48.13\ensuremath{\pm}5.26\strut\par\vspace{3pt}}
  & \parbox[c]{\dimexpr0.131712\textwidth-2\tabcolsep\relax}{\centering\vspace{3pt}\strut 47.16\ensuremath{\pm}4.34\strut\par\vspace{3pt}} \\
\parbox[c]{\dimexpr0.208768\textwidth-2\tabcolsep\relax}{\centering\vspace{3pt}\strut \textbf{\boldmath Ours}\strut\par\vspace{3pt}}
  & \parbox[c]{\dimexpr0.131904\textwidth-2\tabcolsep\relax}{\centering\vspace{3pt}\strut \textbf{\boldmath 54.31\ensuremath{\pm}2.96}\strut\par\vspace{3pt}}
  & \parbox[c]{\dimexpr0.131904\textwidth-2\tabcolsep\relax}{\centering\vspace{3pt}\strut \textbf{\boldmath 60.11\ensuremath{\pm}4.64}\strut\par\vspace{3pt}}
  & \parbox[c]{\dimexpr0.131904\textwidth-2\tabcolsep\relax}{\centering\vspace{3pt}\strut \textbf{\boldmath 42.21\ensuremath{\pm}2.85}\strut\par\vspace{3pt}}
  & \parbox[c]{\dimexpr0.131904\textwidth-2\tabcolsep\relax}{\centering\vspace{3pt}\strut \textbf{\boldmath 39.83\ensuremath{\pm}2.22}\strut\par\vspace{3pt}}
  & \parbox[c]{\dimexpr0.131904\textwidth-2\tabcolsep\relax}{\centering\vspace{3pt}\strut \textbf{\boldmath 49.00\ensuremath{\pm}3.63}\strut\par\vspace{3pt}}
  & \parbox[c]{\dimexpr0.131712\textwidth-2\tabcolsep\relax}{\centering\vspace{3pt}\strut \textbf{\boldmath 48.48\ensuremath{\pm}6.67}\strut\par\vspace{3pt}} \\
\bottomrule[1pt]
\end{tabular*}
\endgroup
\end{minipage}\par
\addvspace{6pt}

\subsection*{\textbf{\boldmath S6.3\quad Analysis of the Number of Affective Aspects}}

\par\addvspace{6pt}
\noindent\begin{minipage}{\textwidth}
\centering
\begingroup
\fontsize{9.5}{9.975}\selectfont
\setlength{\tabcolsep}{3pt}
\renewcommand{\arraystretch}{1.05}
\setlength{\aboverulesep}{0pt}
\setlength{\belowrulesep}{0pt}
{\centering\fontsize{10}{11}\selectfont Table S9\quad Complete Results for Different Numbers of Affective Aspects (EmoSet\ensuremath{\rightarrow}Five Target Domains, 5-Shot)\par}\vspace{4pt}
\begin{tabular*}{\textwidth}{@{\extracolsep{\fill}}*{7}{c}@{}}
\toprule[1pt]
\parbox[c]{\dimexpr0.208768\textwidth-2\tabcolsep\relax}{\centering\vspace{3pt}\strut \textbf{\boldmath Aspect setting}\strut\par\vspace{3pt}}
  & \parbox[c]{\dimexpr0.131904\textwidth-2\tabcolsep\relax}{\centering\vspace{3pt}\strut \textbf{\boldmath R}\strut\par\vspace{3pt}}
  & \parbox[c]{\dimexpr0.131904\textwidth-2\tabcolsep\relax}{\centering\vspace{3pt}\strut \textbf{\boldmath S}\strut\par\vspace{3pt}}
  & \parbox[c]{\dimexpr0.131904\textwidth-2\tabcolsep\relax}{\centering\vspace{3pt}\strut \textbf{\boldmath P}\strut\par\vspace{3pt}}
  & \parbox[c]{\dimexpr0.131904\textwidth-2\tabcolsep\relax}{\centering\vspace{3pt}\strut \textbf{\boldmath A}\strut\par\vspace{3pt}}
  & \parbox[c]{\dimexpr0.131904\textwidth-2\tabcolsep\relax}{\centering\vspace{3pt}\strut \textbf{\boldmath U}\strut\par\vspace{3pt}}
  & \parbox[c]{\dimexpr0.131712\textwidth-2\tabcolsep\relax}{\centering\vspace{3pt}\strut \textbf{\boldmath Avg}\strut\par\vspace{3pt}} \\
\midrule[0.5pt]
\parbox[c]{\dimexpr0.208768\textwidth-2\tabcolsep\relax}{\centering\vspace{3pt}\strut Baseline\strut\par\vspace{3pt}}
  & \parbox[c]{\dimexpr0.131904\textwidth-2\tabcolsep\relax}{\centering\vspace{3pt}\strut 52.46\ensuremath{\pm}3.35\strut\par\vspace{3pt}}
  & \parbox[c]{\dimexpr0.131904\textwidth-2\tabcolsep\relax}{\centering\vspace{3pt}\strut 55.32\ensuremath{\pm}5.26\strut\par\vspace{3pt}}
  & \parbox[c]{\dimexpr0.131904\textwidth-2\tabcolsep\relax}{\centering\vspace{3pt}\strut 35.79\ensuremath{\pm}2.16\strut\par\vspace{3pt}}
  & \parbox[c]{\dimexpr0.131904\textwidth-2\tabcolsep\relax}{\centering\vspace{3pt}\strut 39.01\ensuremath{\pm}2.47\strut\par\vspace{3pt}}
  & \parbox[c]{\dimexpr0.131904\textwidth-2\tabcolsep\relax}{\centering\vspace{3pt}\strut 47.91\ensuremath{\pm}2.04\strut\par\vspace{3pt}}
  & \parbox[c]{\dimexpr0.131712\textwidth-2\tabcolsep\relax}{\centering\vspace{3pt}\strut 46.10\strut\par\vspace{3pt}} \\
\parbox[c]{\dimexpr0.208768\textwidth-2\tabcolsep\relax}{\centering\vspace{3pt}\strut 2 aspects (A)\strut\par\vspace{3pt}}
  & \parbox[c]{\dimexpr0.131904\textwidth-2\tabcolsep\relax}{\centering\vspace{3pt}\strut 51.68\ensuremath{\pm}4.62\strut\par\vspace{3pt}}
  & \parbox[c]{\dimexpr0.131904\textwidth-2\tabcolsep\relax}{\centering\vspace{3pt}\strut 58.27\ensuremath{\pm}4.03\strut\par\vspace{3pt}}
  & \parbox[c]{\dimexpr0.131904\textwidth-2\tabcolsep\relax}{\centering\vspace{3pt}\strut 39.93\ensuremath{\pm}2.85\strut\par\vspace{3pt}}
  & \parbox[c]{\dimexpr0.131904\textwidth-2\tabcolsep\relax}{\centering\vspace{3pt}\strut 39.68\ensuremath{\pm}1.00\strut\par\vspace{3pt}}
  & \parbox[c]{\dimexpr0.131904\textwidth-2\tabcolsep\relax}{\centering\vspace{3pt}\strut 47.13\ensuremath{\pm}3.10\strut\par\vspace{3pt}}
  & \parbox[c]{\dimexpr0.131712\textwidth-2\tabcolsep\relax}{\centering\vspace{3pt}\strut 47.34\strut\par\vspace{3pt}} \\
\parbox[c]{\dimexpr0.208768\textwidth-2\tabcolsep\relax}{\centering\vspace{3pt}\strut 2 aspects (B)\strut\par\vspace{3pt}}
  & \parbox[c]{\dimexpr0.131904\textwidth-2\tabcolsep\relax}{\centering\vspace{3pt}\strut 51.99\ensuremath{\pm}3.74\strut\par\vspace{3pt}}
  & \parbox[c]{\dimexpr0.131904\textwidth-2\tabcolsep\relax}{\centering\vspace{3pt}\strut 57.72\ensuremath{\pm}3.78\strut\par\vspace{3pt}}
  & \parbox[c]{\dimexpr0.131904\textwidth-2\tabcolsep\relax}{\centering\vspace{3pt}\strut 40.00\ensuremath{\pm}4.28\strut\par\vspace{3pt}}
  & \parbox[c]{\dimexpr0.131904\textwidth-2\tabcolsep\relax}{\centering\vspace{3pt}\strut 39.03\ensuremath{\pm}2.33\strut\par\vspace{3pt}}
  & \parbox[c]{\dimexpr0.131904\textwidth-2\tabcolsep\relax}{\centering\vspace{3pt}\strut 47.09\ensuremath{\pm}3.71\strut\par\vspace{3pt}}
  & \parbox[c]{\dimexpr0.131712\textwidth-2\tabcolsep\relax}{\centering\vspace{3pt}\strut 47.16\strut\par\vspace{3pt}} \\
\parbox[c]{\dimexpr0.208768\textwidth-2\tabcolsep\relax}{\centering\vspace{3pt}\strut 4 aspects\strut\par\vspace{3pt}}
  & \parbox[c]{\dimexpr0.131904\textwidth-2\tabcolsep\relax}{\centering\vspace{3pt}\strut 51.82\ensuremath{\pm}2.05\strut\par\vspace{3pt}}
  & \parbox[c]{\dimexpr0.131904\textwidth-2\tabcolsep\relax}{\centering\vspace{3pt}\strut 58.87\ensuremath{\pm}4.28\strut\par\vspace{3pt}}
  & \parbox[c]{\dimexpr0.131904\textwidth-2\tabcolsep\relax}{\centering\vspace{3pt}\strut 40.14\ensuremath{\pm}3.47\strut\par\vspace{3pt}}
  & \parbox[c]{\dimexpr0.131904\textwidth-2\tabcolsep\relax}{\centering\vspace{3pt}\strut 39.03\ensuremath{\pm}2.62\strut\par\vspace{3pt}}
  & \parbox[c]{\dimexpr0.131904\textwidth-2\tabcolsep\relax}{\centering\vspace{3pt}\strut 46.62\ensuremath{\pm}3.10\strut\par\vspace{3pt}}
  & \parbox[c]{\dimexpr0.131712\textwidth-2\tabcolsep\relax}{\centering\vspace{3pt}\strut 47.30\strut\par\vspace{3pt}} \\
\parbox[c]{\dimexpr0.208768\textwidth-2\tabcolsep\relax}{\centering\vspace{3pt}\strut \textbf{\boldmath 6 aspects}\strut\par\vspace{3pt}}
  & \parbox[c]{\dimexpr0.131904\textwidth-2\tabcolsep\relax}{\centering\vspace{3pt}\strut \textbf{\boldmath 54.31\ensuremath{\pm}2.96}\strut\par\vspace{3pt}}
  & \parbox[c]{\dimexpr0.131904\textwidth-2\tabcolsep\relax}{\centering\vspace{3pt}\strut \textbf{\boldmath 60.11\ensuremath{\pm}4.64}\strut\par\vspace{3pt}}
  & \parbox[c]{\dimexpr0.131904\textwidth-2\tabcolsep\relax}{\centering\vspace{3pt}\strut \textbf{\boldmath 42.21\ensuremath{\pm}2.85}\strut\par\vspace{3pt}}
  & \parbox[c]{\dimexpr0.131904\textwidth-2\tabcolsep\relax}{\centering\vspace{3pt}\strut \textbf{\boldmath 39.83\ensuremath{\pm}2.22}\strut\par\vspace{3pt}}
  & \parbox[c]{\dimexpr0.131904\textwidth-2\tabcolsep\relax}{\centering\vspace{3pt}\strut \textbf{\boldmath 49.00\ensuremath{\pm}3.63}\strut\par\vspace{3pt}}
  & \parbox[c]{\dimexpr0.131712\textwidth-2\tabcolsep\relax}{\centering\vspace{3pt}\strut \textbf{\boldmath 49.09}\strut\par\vspace{3pt}} \\
\bottomrule[1pt]
\end{tabular*}
\par\vspace{3pt}{\centering\fontsize{10}{11}\selectfont Combination A uses colorfulness + scene; Combination B uses object+brightness; the four-aspect setting uses object scene human\_action brightness;\par}
\endgroup
\end{minipage}\par
\addvspace{6pt}

\subsection*{\textbf{\boldmath S6.4\quad Comparison of Expert Weighting Strategies}}

\par\addvspace{6pt}
\noindent\begin{minipage}{\textwidth}
\centering
\begingroup
\fontsize{9.5}{9.975}\selectfont
\setlength{\tabcolsep}{3pt}
\renewcommand{\arraystretch}{1.05}
\setlength{\aboverulesep}{0pt}
\setlength{\belowrulesep}{0pt}
{\centering\fontsize{10}{11}\selectfont Table S10\quad Complete Results for Different Weighting Strategies (5-Shot)\par}\vspace{4pt}
\begin{tabular*}{\textwidth}{@{\extracolsep{\fill}}*{3}{c}@{}}
\toprule[1pt]
\parbox[c]{\dimexpr0.384323\textwidth-2\tabcolsep\relax}{\centering\vspace{3pt}\strut \textbf{\boldmath Weighting strategy}\strut\par\vspace{3pt}}
  & \parbox[c]{\dimexpr0.307933\textwidth-2\tabcolsep\relax}{\centering\vspace{3pt}\strut \textbf{\boldmath P (Abstract)}\strut\par\vspace{3pt}}
  & \parbox[c]{\dimexpr0.307744\textwidth-2\tabcolsep\relax}{\centering\vspace{3pt}\strut \textbf{\boldmath F (FI)}\strut\par\vspace{3pt}} \\
\midrule[0.5pt]
\parbox[c]{\dimexpr0.384323\textwidth-2\tabcolsep\relax}{\centering\vspace{3pt}\strut \textbf{\boldmath Adaptive weighting}\strut\par\vspace{3pt}}
  & \parbox[c]{\dimexpr0.307933\textwidth-2\tabcolsep\relax}{\centering\vspace{3pt}\strut \textbf{\boldmath 42.21\ensuremath{\pm}2.85}\strut\par\vspace{3pt}}
  & \parbox[c]{\dimexpr0.307744\textwidth-2\tabcolsep\relax}{\centering\vspace{3pt}\strut \textbf{\boldmath 48.48\ensuremath{\pm}6.67}\strut\par\vspace{3pt}} \\
\parbox[c]{\dimexpr0.384323\textwidth-2\tabcolsep\relax}{\centering\vspace{3pt}\strut Uniform weighting\strut\par\vspace{3pt}}
  & \parbox[c]{\dimexpr0.307933\textwidth-2\tabcolsep\relax}{\centering\vspace{3pt}\strut 41.07\ensuremath{\pm}1.41\strut\par\vspace{3pt}}
  & \parbox[c]{\dimexpr0.307744\textwidth-2\tabcolsep\relax}{\centering\vspace{3pt}\strut 48.16\ensuremath{\pm}4.06\strut\par\vspace{3pt}} \\
\parbox[c]{\dimexpr0.384323\textwidth-2\tabcolsep\relax}{\centering\vspace{3pt}\strut Random weighting\strut\par\vspace{3pt}}
  & \parbox[c]{\dimexpr0.307933\textwidth-2\tabcolsep\relax}{\centering\vspace{3pt}\strut 36.64\ensuremath{\pm}3.52\strut\par\vspace{3pt}}
  & \parbox[c]{\dimexpr0.307744\textwidth-2\tabcolsep\relax}{\centering\vspace{3pt}\strut 47.73\ensuremath{\pm}6.49\strut\par\vspace{3pt}} \\
\parbox[c]{\dimexpr0.384323\textwidth-2\tabcolsep\relax}{\centering\vspace{3pt}\strut No weighting\strut\par\vspace{3pt}}
  & \parbox[c]{\dimexpr0.307933\textwidth-2\tabcolsep\relax}{\centering\vspace{3pt}\strut 40.14\ensuremath{\pm}2.68\strut\par\vspace{3pt}}
  & \parbox[c]{\dimexpr0.307744\textwidth-2\tabcolsep\relax}{\centering\vspace{3pt}\strut 48.26\ensuremath{\pm}5.89\strut\par\vspace{3pt}} \\
\bottomrule[1pt]
\end{tabular*}
\endgroup
\end{minipage}\par
\addvspace{6pt}

\subsection*{\textbf{\boldmath S6.5\quad Query Initialization}}

\par\addvspace{6pt}
\noindent\begin{minipage}{\textwidth}
\centering
\begingroup
\fontsize{9.5}{9.975}\selectfont
\setlength{\tabcolsep}{3pt}
\renewcommand{\arraystretch}{1.05}
\setlength{\aboverulesep}{0pt}
\setlength{\belowrulesep}{0pt}
{\centering\fontsize{10}{11}\selectfont Table S11. Effect of Different Query Initialization Strategies on Cross-Domain Performance.\par}\vspace{4pt}
\begin{tabular*}{\textwidth}{@{\extracolsep{\fill}}*{6}{c}@{}}
\toprule[1pt]
\parbox[c]{\dimexpr0.218258\textwidth-2\tabcolsep\relax}{\centering\vspace{3pt}\strut \textbf{\boldmath Aspect setting}\strut\par\vspace{3pt}}
  & \parbox[c]{\dimexpr0.156386\textwidth-2\tabcolsep\relax}{\centering\vspace{3pt}\strut \textbf{\boldmath R}\strut\par\vspace{3pt}}
  & \parbox[c]{\dimexpr0.156386\textwidth-2\tabcolsep\relax}{\centering\vspace{3pt}\strut \textbf{\boldmath S}\strut\par\vspace{3pt}}
  & \parbox[c]{\dimexpr0.156386\textwidth-2\tabcolsep\relax}{\centering\vspace{3pt}\strut \textbf{\boldmath P}\strut\par\vspace{3pt}}
  & \parbox[c]{\dimexpr0.156386\textwidth-2\tabcolsep\relax}{\centering\vspace{3pt}\strut \textbf{\boldmath A}\strut\par\vspace{3pt}}
  & \parbox[c]{\dimexpr0.156198\textwidth-2\tabcolsep\relax}{\centering\vspace{3pt}\strut \textbf{\boldmath U}\strut\par\vspace{3pt}} \\
\midrule[0.5pt]
\parbox[c]{\dimexpr0.218258\textwidth-2\tabcolsep\relax}{\centering\vspace{3pt}\strut Random\strut\par\vspace{3pt}}
  & \parbox[c]{\dimexpr0.156386\textwidth-2\tabcolsep\relax}{\centering\vspace{3pt}\strut 51.89\ensuremath{\pm}3.64\strut\par\vspace{3pt}}
  & \parbox[c]{\dimexpr0.156386\textwidth-2\tabcolsep\relax}{\centering\vspace{3pt}\strut 55.39\ensuremath{\pm}8.00\strut\par\vspace{3pt}}
  & \parbox[c]{\dimexpr0.156386\textwidth-2\tabcolsep\relax}{\centering\vspace{3pt}\strut 38.71\ensuremath{\pm}1.69\strut\par\vspace{3pt}}
  & \parbox[c]{\dimexpr0.156386\textwidth-2\tabcolsep\relax}{\centering\vspace{3pt}\strut 38.34\ensuremath{\pm}3.85\strut\par\vspace{3pt}}
  & \parbox[c]{\dimexpr0.156198\textwidth-2\tabcolsep\relax}{\centering\vspace{3pt}\strut 47.80\ensuremath{\pm}5.26\strut\par\vspace{3pt}} \\
\parbox[c]{\dimexpr0.218258\textwidth-2\tabcolsep\relax}{\centering\vspace{3pt}\strut \textbf{\boldmath Semantic-anchor}\strut\par\vspace{3pt}}
  & \parbox[c]{\dimexpr0.156386\textwidth-2\tabcolsep\relax}{\centering\vspace{3pt}\strut \textbf{\boldmath 54.31\ensuremath{\pm}2.96}\strut\par\vspace{3pt}}
  & \parbox[c]{\dimexpr0.156386\textwidth-2\tabcolsep\relax}{\centering\vspace{3pt}\strut \textbf{\boldmath 60.11\ensuremath{\pm}4.64}\strut\par\vspace{3pt}}
  & \parbox[c]{\dimexpr0.156386\textwidth-2\tabcolsep\relax}{\centering\vspace{3pt}\strut \textbf{\boldmath 42.21\ensuremath{\pm}2.85}\strut\par\vspace{3pt}}
  & \parbox[c]{\dimexpr0.156386\textwidth-2\tabcolsep\relax}{\centering\vspace{3pt}\strut \textbf{\boldmath 39.83\ensuremath{\pm}2.22}\strut\par\vspace{3pt}}
  & \parbox[c]{\dimexpr0.156198\textwidth-2\tabcolsep\relax}{\centering\vspace{3pt}\strut \textbf{\boldmath 49.00\ensuremath{\pm}3.63}\strut\par\vspace{3pt}} \\
\bottomrule[1pt]
\end{tabular*}
\endgroup
\end{minipage}\par
\addvspace{6pt}

\subsection*{\textbf{\boldmath S6.6 Number of Expert Output Representations}}

\par\addvspace{6pt}
\noindent\begin{minipage}{\textwidth}
\centering
\begingroup
\fontsize{9.5}{9.975}\selectfont
\setlength{\tabcolsep}{3pt}
\renewcommand{\arraystretch}{1.05}
\setlength{\aboverulesep}{0pt}
\setlength{\belowrulesep}{0pt}
{\centering\fontsize{10}{11}\selectfont Table S12. Effect of the Number of Expert Output Representations on Cross-Domain Performance\par}\vspace{4pt}
\begin{tabular*}{\textwidth}{@{\extracolsep{\fill}}*{6}{c}@{}}
\toprule[1pt]
\parbox[c]{\dimexpr0.218258\textwidth-2\tabcolsep\relax}{\centering\vspace{3pt}\strut \textbf{\boldmath No. of representations}\strut\par\vspace{3pt}}
  & \parbox[c]{\dimexpr0.156386\textwidth-2\tabcolsep\relax}{\centering\vspace{3pt}\strut \textbf{\boldmath R}\strut\par\vspace{3pt}}
  & \parbox[c]{\dimexpr0.156386\textwidth-2\tabcolsep\relax}{\centering\vspace{3pt}\strut \textbf{\boldmath S}\strut\par\vspace{3pt}}
  & \parbox[c]{\dimexpr0.156386\textwidth-2\tabcolsep\relax}{\centering\vspace{3pt}\strut \textbf{\boldmath P}\strut\par\vspace{3pt}}
  & \parbox[c]{\dimexpr0.156386\textwidth-2\tabcolsep\relax}{\centering\vspace{3pt}\strut \textbf{\boldmath A}\strut\par\vspace{3pt}}
  & \parbox[c]{\dimexpr0.156198\textwidth-2\tabcolsep\relax}{\centering\vspace{3pt}\strut \textbf{\boldmath U}\strut\par\vspace{3pt}} \\
\midrule[0.5pt]
\parbox[c]{\dimexpr0.218258\textwidth-2\tabcolsep\relax}{\centering\vspace{3pt}\strut 2\strut\par\vspace{3pt}}
  & \parbox[c]{\dimexpr0.156386\textwidth-2\tabcolsep\relax}{\centering\vspace{3pt}\strut 50.91\ensuremath{\pm}4.97\strut\par\vspace{3pt}}
  & \parbox[c]{\dimexpr0.156386\textwidth-2\tabcolsep\relax}{\centering\vspace{3pt}\strut 56.68\ensuremath{\pm}5.91\strut\par\vspace{3pt}}
  & \parbox[c]{\dimexpr0.156386\textwidth-2\tabcolsep\relax}{\centering\vspace{3pt}\strut 39.36\ensuremath{\pm}4.81\strut\par\vspace{3pt}}
  & \parbox[c]{\dimexpr0.156386\textwidth-2\tabcolsep\relax}{\centering\vspace{3pt}\strut 38.71\ensuremath{\pm}3.15\strut\par\vspace{3pt}}
  & \parbox[c]{\dimexpr0.156198\textwidth-2\tabcolsep\relax}{\centering\vspace{3pt}\strut 47.71\ensuremath{\pm}5.04\strut\par\vspace{3pt}} \\
\parbox[c]{\dimexpr0.218258\textwidth-2\tabcolsep\relax}{\centering\vspace{3pt}\strut 4\strut\par\vspace{3pt}}
  & \parbox[c]{\dimexpr0.156386\textwidth-2\tabcolsep\relax}{\centering\vspace{3pt}\strut 50.10\ensuremath{\pm}5.88\strut\par\vspace{3pt}}
  & \parbox[c]{\dimexpr0.156386\textwidth-2\tabcolsep\relax}{\centering\vspace{3pt}\strut 60.19\ensuremath{\pm}3.33\strut\par\vspace{3pt}}
  & \parbox[c]{\dimexpr0.156386\textwidth-2\tabcolsep\relax}{\centering\vspace{3pt}\strut 39.93\ensuremath{\pm}1.74\strut\par\vspace{3pt}}
  & \parbox[c]{\dimexpr0.156386\textwidth-2\tabcolsep\relax}{\centering\vspace{3pt}\strut 38.29\ensuremath{\pm}2.32\strut\par\vspace{3pt}}
  & \parbox[c]{\dimexpr0.156198\textwidth-2\tabcolsep\relax}{\centering\vspace{3pt}\strut 46.62\ensuremath{\pm}6.01\strut\par\vspace{3pt}} \\
\parbox[c]{\dimexpr0.218258\textwidth-2\tabcolsep\relax}{\centering\vspace{3pt}\strut \textbf{\boldmath 6}\strut\par\vspace{3pt}}
  & \parbox[c]{\dimexpr0.156386\textwidth-2\tabcolsep\relax}{\centering\vspace{3pt}\strut \textbf{\boldmath 54.31\ensuremath{\pm}2.96}\strut\par\vspace{3pt}}
  & \parbox[c]{\dimexpr0.156386\textwidth-2\tabcolsep\relax}{\centering\vspace{3pt}\strut \textbf{\boldmath 60.11\ensuremath{\pm}4.64}\strut\par\vspace{3pt}}
  & \parbox[c]{\dimexpr0.156386\textwidth-2\tabcolsep\relax}{\centering\vspace{3pt}\strut \textbf{\boldmath 42.21\ensuremath{\pm}2.85}\strut\par\vspace{3pt}}
  & \parbox[c]{\dimexpr0.156386\textwidth-2\tabcolsep\relax}{\centering\vspace{3pt}\strut \textbf{\boldmath 39.83\ensuremath{\pm}2.22}\strut\par\vspace{3pt}}
  & \parbox[c]{\dimexpr0.156198\textwidth-2\tabcolsep\relax}{\centering\vspace{3pt}\strut \textbf{\boldmath 49.00\ensuremath{\pm}3.63}\strut\par\vspace{3pt}} \\
\bottomrule[1pt]
\end{tabular*}
\endgroup
\end{minipage}\par
\addvspace{6pt}

\subsection*{\textbf{\boldmath S6.7\quad Comparisons with other methods: 5-Shot}}

\par\addvspace{6pt}
\noindent\begin{minipage}{\textwidth}
\centering
\begingroup
\fontsize{9.5}{9.975}\selectfont
\setlength{\tabcolsep}{3pt}
\renewcommand{\arraystretch}{1.05}
\setlength{\aboverulesep}{0pt}
\setlength{\belowrulesep}{0pt}
{\centering\fontsize{10}{11}\selectfont Table S13\quad Complete comparisons with other methods under the 5-Shot Setting (Source Domain: EmoSet)\par}\vspace{4pt}
\begin{tabular*}{\textwidth}{@{\extracolsep{\fill}}*{8}{c}@{}}
\toprule[1pt]
\parbox[c]{\dimexpr0.194534\textwidth-2\tabcolsep\relax}{\centering\vspace{3pt}\strut \textbf{\boldmath Method}\strut\par\vspace{3pt}}
  & \parbox[c]{\dimexpr0.120516\textwidth-2\tabcolsep\relax}{\centering\vspace{3pt}\strut \textbf{\boldmath R}\strut\par\vspace{3pt}}
  & \parbox[c]{\dimexpr0.120516\textwidth-2\tabcolsep\relax}{\centering\vspace{3pt}\strut \textbf{\boldmath S}\strut\par\vspace{3pt}}
  & \parbox[c]{\dimexpr0.120516\textwidth-2\tabcolsep\relax}{\centering\vspace{3pt}\strut \textbf{\boldmath P}\strut\par\vspace{3pt}}
  & \parbox[c]{\dimexpr0.120516\textwidth-2\tabcolsep\relax}{\centering\vspace{3pt}\strut \textbf{\boldmath A}\strut\par\vspace{3pt}}
  & \parbox[c]{\dimexpr0.120516\textwidth-2\tabcolsep\relax}{\centering\vspace{3pt}\strut \textbf{\boldmath U}\strut\par\vspace{3pt}}
  & \parbox[c]{\dimexpr0.120516\textwidth-2\tabcolsep\relax}{\centering\vspace{3pt}\strut \textbf{\boldmath F}\strut\par\vspace{3pt}}
  & \parbox[c]{\dimexpr0.082370\textwidth-2\tabcolsep\relax}{\centering\vspace{3pt}\strut \textbf{\boldmath Avg}\strut\par\vspace{3pt}} \\
\midrule[0.5pt]
\parbox[c]{\dimexpr0.194534\textwidth-2\tabcolsep\relax}{\centering\vspace{3pt}\strut KCDP* (CVPR 2025)\strut\par\vspace{3pt}}
  & \parbox[c]{\dimexpr0.120516\textwidth-2\tabcolsep\relax}{\centering\vspace{3pt}\strut 55.75\strut\par\vspace{3pt}}
  & \parbox[c]{\dimexpr0.120516\textwidth-2\tabcolsep\relax}{\centering\vspace{3pt}\strut 57.71\strut\par\vspace{3pt}}
  & \parbox[c]{\dimexpr0.120516\textwidth-2\tabcolsep\relax}{\centering\vspace{3pt}\strut 35.84\strut\par\vspace{3pt}}
  & \parbox[c]{\dimexpr0.120516\textwidth-2\tabcolsep\relax}{\centering\vspace{3pt}\strut 47.14\strut\par\vspace{3pt}}
  & \parbox[c]{\dimexpr0.120516\textwidth-2\tabcolsep\relax}{\centering\vspace{3pt}\strut 47.84\strut\par\vspace{3pt}}
  & \parbox[c]{\dimexpr0.120516\textwidth-2\tabcolsep\relax}{\centering\vspace{3pt}\strut ---\strut\par\vspace{3pt}}
  & \parbox[c]{\dimexpr0.082370\textwidth-2\tabcolsep\relax}{\centering\vspace{3pt}\strut ---\strut\par\vspace{3pt}} \\
\parbox[c]{\dimexpr0.194534\textwidth-2\tabcolsep\relax}{\centering\vspace{3pt}\strut CLIP (ICML 2021)\strut\par\vspace{3pt}}
  & \parbox[c]{\dimexpr0.120516\textwidth-2\tabcolsep\relax}{\centering\vspace{3pt}\strut 42.40\strut\par\vspace{3pt}}
  & \parbox[c]{\dimexpr0.120516\textwidth-2\tabcolsep\relax}{\centering\vspace{3pt}\strut 47.30\strut\par\vspace{3pt}}
  & \parbox[c]{\dimexpr0.120516\textwidth-2\tabcolsep\relax}{\centering\vspace{3pt}\strut 18.20\strut\par\vspace{3pt}}
  & \parbox[c]{\dimexpr0.120516\textwidth-2\tabcolsep\relax}{\centering\vspace{3pt}\strut 35.70\strut\par\vspace{3pt}}
  & \parbox[c]{\dimexpr0.120516\textwidth-2\tabcolsep\relax}{\centering\vspace{3pt}\strut 41.60\strut\par\vspace{3pt}}
  & \parbox[c]{\dimexpr0.120516\textwidth-2\tabcolsep\relax}{\centering\vspace{3pt}\strut 46.00\strut\par\vspace{3pt}}
  & \parbox[c]{\dimexpr0.082370\textwidth-2\tabcolsep\relax}{\centering\vspace{3pt}\strut 38.53\strut\par\vspace{3pt}} \\
\parbox[c]{\dimexpr0.194534\textwidth-2\tabcolsep\relax}{\centering\vspace{3pt}\strut PromptSRC (ICCV 2023)\strut\par\vspace{3pt}}
  & \parbox[c]{\dimexpr0.120516\textwidth-2\tabcolsep\relax}{\centering\vspace{3pt}\strut 54.90\ensuremath{\pm}3.80\strut\par\vspace{3pt}}
  & \parbox[c]{\dimexpr0.120516\textwidth-2\tabcolsep\relax}{\centering\vspace{3pt}\strut 52.90\ensuremath{\pm}8.00\strut\par\vspace{3pt}}
  & \parbox[c]{\dimexpr0.120516\textwidth-2\tabcolsep\relax}{\centering\vspace{3pt}\strut 26.22\ensuremath{\pm}5.76\strut\par\vspace{3pt}}
  & \parbox[c]{\dimexpr0.120516\textwidth-2\tabcolsep\relax}{\centering\vspace{3pt}\strut 39.42\ensuremath{\pm}1.29\strut\par\vspace{3pt}}
  & \parbox[c]{\dimexpr0.120516\textwidth-2\tabcolsep\relax}{\centering\vspace{3pt}\strut 46.84\ensuremath{\pm}3.25\strut\par\vspace{3pt}}
  & \parbox[c]{\dimexpr0.120516\textwidth-2\tabcolsep\relax}{\centering\vspace{3pt}\strut 45.46\ensuremath{\pm}2.65\strut\par\vspace{3pt}}
  & \parbox[c]{\dimexpr0.082370\textwidth-2\tabcolsep\relax}{\centering\vspace{3pt}\strut 44.29\strut\par\vspace{3pt}} \\
\parbox[c]{\dimexpr0.194534\textwidth-2\tabcolsep\relax}{\centering\vspace{3pt}\strut SPG (ECCV 2024)\strut\par\vspace{3pt}}
  & \parbox[c]{\dimexpr0.120516\textwidth-2\tabcolsep\relax}{\centering\vspace{3pt}\strut 38.42\ensuremath{\pm}3.25\strut\par\vspace{3pt}}
  & \parbox[c]{\dimexpr0.120516\textwidth-2\tabcolsep\relax}{\centering\vspace{3pt}\strut 37.46\ensuremath{\pm}8.17\strut\par\vspace{3pt}}
  & \parbox[c]{\dimexpr0.120516\textwidth-2\tabcolsep\relax}{\centering\vspace{3pt}\strut 19.08\ensuremath{\pm}3.66\strut\par\vspace{3pt}}
  & \parbox[c]{\dimexpr0.120516\textwidth-2\tabcolsep\relax}{\centering\vspace{3pt}\strut 29.20\ensuremath{\pm}1.42\strut\par\vspace{3pt}}
  & \parbox[c]{\dimexpr0.120516\textwidth-2\tabcolsep\relax}{\centering\vspace{3pt}\strut 33.60\ensuremath{\pm}1.86\strut\par\vspace{3pt}}
  & \parbox[c]{\dimexpr0.120516\textwidth-2\tabcolsep\relax}{\centering\vspace{3pt}\strut 30.26\ensuremath{\pm}2.55\strut\par\vspace{3pt}}
  & \parbox[c]{\dimexpr0.082370\textwidth-2\tabcolsep\relax}{\centering\vspace{3pt}\strut 31.34\strut\par\vspace{3pt}} \\
\parbox[c]{\dimexpr0.194534\textwidth-2\tabcolsep\relax}{\centering\vspace{3pt}\strut MMA (CVPR 2024)\strut\par\vspace{3pt}}
  & \parbox[c]{\dimexpr0.120516\textwidth-2\tabcolsep\relax}{\centering\vspace{3pt}\strut 49.80\ensuremath{\pm}3.13\strut\par\vspace{3pt}}
  & \parbox[c]{\dimexpr0.120516\textwidth-2\tabcolsep\relax}{\centering\vspace{3pt}\strut 56.54\ensuremath{\pm}1.50\strut\par\vspace{3pt}}
  & \parbox[c]{\dimexpr0.120516\textwidth-2\tabcolsep\relax}{\centering\vspace{3pt}\strut 22.07\ensuremath{\pm}2.76\strut\par\vspace{3pt}}
  & \parbox[c]{\dimexpr0.120516\textwidth-2\tabcolsep\relax}{\centering\vspace{3pt}\strut 37.07\ensuremath{\pm}1.61\strut\par\vspace{3pt}}
  & \parbox[c]{\dimexpr0.120516\textwidth-2\tabcolsep\relax}{\centering\vspace{3pt}\strut 38.07\ensuremath{\pm}1.51\strut\par\vspace{3pt}}
  & \parbox[c]{\dimexpr0.120516\textwidth-2\tabcolsep\relax}{\centering\vspace{3pt}\strut 35.62\ensuremath{\pm}1.34\strut\par\vspace{3pt}}
  & \parbox[c]{\dimexpr0.082370\textwidth-2\tabcolsep\relax}{\centering\vspace{3pt}\strut 39.86\strut\par\vspace{3pt}} \\
\parbox[c]{\dimexpr0.194534\textwidth-2\tabcolsep\relax}{\centering\vspace{3pt}\strut LwEIB (IJCV 2025)\strut\par\vspace{3pt}}
  & \parbox[c]{\dimexpr0.120516\textwidth-2\tabcolsep\relax}{\centering\vspace{3pt}\strut 41.48\ensuremath{\pm}1.50\strut\par\vspace{3pt}}
  & \parbox[c]{\dimexpr0.120516\textwidth-2\tabcolsep\relax}{\centering\vspace{3pt}\strut 54.16\ensuremath{\pm}1.35\strut\par\vspace{3pt}}
  & \parbox[c]{\dimexpr0.120516\textwidth-2\tabcolsep\relax}{\centering\vspace{3pt}\strut 21.00\ensuremath{\pm}0.80\strut\par\vspace{3pt}}
  & \parbox[c]{\dimexpr0.120516\textwidth-2\tabcolsep\relax}{\centering\vspace{3pt}\strut \textbf{\boldmath 41.84\ensuremath{\pm}0.57}\strut\par\vspace{3pt}}
  & \parbox[c]{\dimexpr0.120516\textwidth-2\tabcolsep\relax}{\centering\vspace{3pt}\strut 42.31\ensuremath{\pm}0.89\strut\par\vspace{3pt}}
  & \parbox[c]{\dimexpr0.120516\textwidth-2\tabcolsep\relax}{\centering\vspace{3pt}\strut 39.07\ensuremath{\pm}1.18\strut\par\vspace{3pt}}
  & \parbox[c]{\dimexpr0.082370\textwidth-2\tabcolsep\relax}{\centering\vspace{3pt}\strut 39.98\strut\par\vspace{3pt}} \\
\parbox[c]{\dimexpr0.194534\textwidth-2\tabcolsep\relax}{\centering\vspace{3pt}\strut SkipT (CVPR 2025)\strut\par\vspace{3pt}}
  & \parbox[c]{\dimexpr0.120516\textwidth-2\tabcolsep\relax}{\centering\vspace{3pt}\strut 54.70\ensuremath{\pm}1.63\strut\par\vspace{3pt}}
  & \parbox[c]{\dimexpr0.120516\textwidth-2\tabcolsep\relax}{\centering\vspace{3pt}\strut 46.00\ensuremath{\pm}4.33\strut\par\vspace{3pt}}
  & \parbox[c]{\dimexpr0.120516\textwidth-2\tabcolsep\relax}{\centering\vspace{3pt}\strut 25.22\ensuremath{\pm}4.87\strut\par\vspace{3pt}}
  & \parbox[c]{\dimexpr0.120516\textwidth-2\tabcolsep\relax}{\centering\vspace{3pt}\strut 39.66\ensuremath{\pm}0.32\strut\par\vspace{3pt}}
  & \parbox[c]{\dimexpr0.120516\textwidth-2\tabcolsep\relax}{\centering\vspace{3pt}\strut 45.44\ensuremath{\pm}1.26\strut\par\vspace{3pt}}
  & \parbox[c]{\dimexpr0.120516\textwidth-2\tabcolsep\relax}{\centering\vspace{3pt}\strut 47.32\ensuremath{\pm}2.09\strut\par\vspace{3pt}}
  & \parbox[c]{\dimexpr0.082370\textwidth-2\tabcolsep\relax}{\centering\vspace{3pt}\strut 43.06\strut\par\vspace{3pt}} \\
\parbox[c]{\dimexpr0.194534\textwidth-2\tabcolsep\relax}{\centering\vspace{3pt}\strut MMRL++ (IJCV 2026)\strut\par\vspace{3pt}}
  & \parbox[c]{\dimexpr0.120516\textwidth-2\tabcolsep\relax}{\centering\vspace{3pt}\strut \textbf{\boldmath 55.04\ensuremath{\pm}2.67}\strut\par\vspace{3pt}}
  & \parbox[c]{\dimexpr0.120516\textwidth-2\tabcolsep\relax}{\centering\vspace{3pt}\strut 47.34\ensuremath{\pm}6.73\strut\par\vspace{3pt}}
  & \parbox[c]{\dimexpr0.120516\textwidth-2\tabcolsep\relax}{\centering\vspace{3pt}\strut 29.84\ensuremath{\pm}5.81\strut\par\vspace{3pt}}
  & \parbox[c]{\dimexpr0.120516\textwidth-2\tabcolsep\relax}{\centering\vspace{3pt}\strut 38.58\ensuremath{\pm}1.88\strut\par\vspace{3pt}}
  & \parbox[c]{\dimexpr0.120516\textwidth-2\tabcolsep\relax}{\centering\vspace{3pt}\strut 47.60\ensuremath{\pm}1.52\strut\par\vspace{3pt}}
  & \parbox[c]{\dimexpr0.120516\textwidth-2\tabcolsep\relax}{\centering\vspace{3pt}\strut 46.70\ensuremath{\pm}2.90\strut\par\vspace{3pt}}
  & \parbox[c]{\dimexpr0.082370\textwidth-2\tabcolsep\relax}{\centering\vspace{3pt}\strut 44.18\strut\par\vspace{3pt}} \\
\parbox[c]{\dimexpr0.194534\textwidth-2\tabcolsep\relax}{\centering\vspace{3pt}\strut Ours\strut\par\vspace{3pt}}
  & \parbox[c]{\dimexpr0.120516\textwidth-2\tabcolsep\relax}{\centering\vspace{3pt}\strut 54.31\ensuremath{\pm}2.96\strut\par\vspace{3pt}}
  & \parbox[c]{\dimexpr0.120516\textwidth-2\tabcolsep\relax}{\centering\vspace{3pt}\strut \textbf{\boldmath 60.11\ensuremath{\pm}4.64}\strut\par\vspace{3pt}}
  & \parbox[c]{\dimexpr0.120516\textwidth-2\tabcolsep\relax}{\centering\vspace{3pt}\strut \textbf{\boldmath 42.21\ensuremath{\pm}2.85}\strut\par\vspace{3pt}}
  & \parbox[c]{\dimexpr0.120516\textwidth-2\tabcolsep\relax}{\centering\vspace{3pt}\strut 39.83\ensuremath{\pm}2.22\strut\par\vspace{3pt}}
  & \parbox[c]{\dimexpr0.120516\textwidth-2\tabcolsep\relax}{\centering\vspace{3pt}\strut \textbf{\boldmath 49.00\ensuremath{\pm}3.63}\strut\par\vspace{3pt}}
  & \parbox[c]{\dimexpr0.120516\textwidth-2\tabcolsep\relax}{\centering\vspace{3pt}\strut \textbf{\boldmath 48.48\ensuremath{\pm}6.67}\strut\par\vspace{3pt}}
  & \parbox[c]{\dimexpr0.082370\textwidth-2\tabcolsep\relax}{\centering\vspace{3pt}\strut \textbf{\boldmath 48.99}\strut\par\vspace{3pt}} \\
\bottomrule[1pt]
\end{tabular*}
\par\vspace{3pt}{\centering\fontsize{10}{11}\selectfont Note: KCDP* reports the original domain generalization results with full source-domain training, included only for reference.\par}
\endgroup
\end{minipage}\par
\addvspace{6pt}

\subsection*{\textbf{\boldmath S6.8\quad Comparisons with other methods: 1-Shot}}

\par\addvspace{6pt}
\noindent\begin{minipage}{\textwidth}
\centering
\begingroup
\fontsize{9.5}{9.975}\selectfont
\setlength{\tabcolsep}{3pt}
\renewcommand{\arraystretch}{1.05}
\setlength{\aboverulesep}{0pt}
\setlength{\belowrulesep}{0pt}
{\centering\fontsize{10}{11}\selectfont Table S14\quad Complete comparisons with other methods under the 1-Shot Setting (Source Domain: EmoSet)\par}\vspace{4pt}
\begin{tabular*}{\textwidth}{@{\extracolsep{\fill}}*{8}{c}@{}}
\toprule[1pt]
\parbox[c]{\dimexpr0.194534\textwidth-2\tabcolsep\relax}{\centering\vspace{3pt}\strut \textbf{\boldmath Method}\strut\par\vspace{3pt}}
  & \parbox[c]{\dimexpr0.120516\textwidth-2\tabcolsep\relax}{\centering\vspace{3pt}\strut \textbf{\boldmath R}\strut\par\vspace{3pt}}
  & \parbox[c]{\dimexpr0.120516\textwidth-2\tabcolsep\relax}{\centering\vspace{3pt}\strut \textbf{\boldmath S}\strut\par\vspace{3pt}}
  & \parbox[c]{\dimexpr0.120516\textwidth-2\tabcolsep\relax}{\centering\vspace{3pt}\strut \textbf{\boldmath P}\strut\par\vspace{3pt}}
  & \parbox[c]{\dimexpr0.120516\textwidth-2\tabcolsep\relax}{\centering\vspace{3pt}\strut \textbf{\boldmath A}\strut\par\vspace{3pt}}
  & \parbox[c]{\dimexpr0.120516\textwidth-2\tabcolsep\relax}{\centering\vspace{3pt}\strut \textbf{\boldmath U}\strut\par\vspace{3pt}}
  & \parbox[c]{\dimexpr0.120516\textwidth-2\tabcolsep\relax}{\centering\vspace{3pt}\strut \textbf{\boldmath F}\strut\par\vspace{3pt}}
  & \parbox[c]{\dimexpr0.082370\textwidth-2\tabcolsep\relax}{\centering\vspace{3pt}\strut \textbf{\boldmath Avg}\strut\par\vspace{3pt}} \\
\midrule[0.5pt]
\parbox[c]{\dimexpr0.194534\textwidth-2\tabcolsep\relax}{\centering\vspace{3pt}\strut KCDP* (CVPR 2025)\strut\par\vspace{3pt}}
  & \parbox[c]{\dimexpr0.120516\textwidth-2\tabcolsep\relax}{\centering\vspace{3pt}\strut 55.75\strut\par\vspace{3pt}}
  & \parbox[c]{\dimexpr0.120516\textwidth-2\tabcolsep\relax}{\centering\vspace{3pt}\strut 57.71\strut\par\vspace{3pt}}
  & \parbox[c]{\dimexpr0.120516\textwidth-2\tabcolsep\relax}{\centering\vspace{3pt}\strut 35.84\strut\par\vspace{3pt}}
  & \parbox[c]{\dimexpr0.120516\textwidth-2\tabcolsep\relax}{\centering\vspace{3pt}\strut 47.14\strut\par\vspace{3pt}}
  & \parbox[c]{\dimexpr0.120516\textwidth-2\tabcolsep\relax}{\centering\vspace{3pt}\strut 47.84\strut\par\vspace{3pt}}
  & \parbox[c]{\dimexpr0.120516\textwidth-2\tabcolsep\relax}{\centering\vspace{3pt}\strut ---\strut\par\vspace{3pt}}
  & \parbox[c]{\dimexpr0.082370\textwidth-2\tabcolsep\relax}{\centering\vspace{3pt}\strut ---\strut\par\vspace{3pt}} \\
\parbox[c]{\dimexpr0.194534\textwidth-2\tabcolsep\relax}{\centering\vspace{3pt}\strut CLIP (ICML 2021)\strut\par\vspace{3pt}}
  & \parbox[c]{\dimexpr0.120516\textwidth-2\tabcolsep\relax}{\centering\vspace{3pt}\strut 42.40\strut\par\vspace{3pt}}
  & \parbox[c]{\dimexpr0.120516\textwidth-2\tabcolsep\relax}{\centering\vspace{3pt}\strut 47.30\strut\par\vspace{3pt}}
  & \parbox[c]{\dimexpr0.120516\textwidth-2\tabcolsep\relax}{\centering\vspace{3pt}\strut 18.20\strut\par\vspace{3pt}}
  & \parbox[c]{\dimexpr0.120516\textwidth-2\tabcolsep\relax}{\centering\vspace{3pt}\strut 35.70\strut\par\vspace{3pt}}
  & \parbox[c]{\dimexpr0.120516\textwidth-2\tabcolsep\relax}{\centering\vspace{3pt}\strut 41.60\strut\par\vspace{3pt}}
  & \parbox[c]{\dimexpr0.120516\textwidth-2\tabcolsep\relax}{\centering\vspace{3pt}\strut \textbf{\boldmath 46.00}\strut\par\vspace{3pt}}
  & \parbox[c]{\dimexpr0.082370\textwidth-2\tabcolsep\relax}{\centering\vspace{3pt}\strut 38.53\strut\par\vspace{3pt}} \\
\parbox[c]{\dimexpr0.194534\textwidth-2\tabcolsep\relax}{\centering\vspace{3pt}\strut PromptSRC (ICCV 2023)\strut\par\vspace{3pt}}
  & \parbox[c]{\dimexpr0.120516\textwidth-2\tabcolsep\relax}{\centering\vspace{3pt}\strut \textbf{\boldmath 47.92\ensuremath{\pm}2.77}\strut\par\vspace{3pt}}
  & \parbox[c]{\dimexpr0.120516\textwidth-2\tabcolsep\relax}{\centering\vspace{3pt}\strut 43.84\ensuremath{\pm}5.47\strut\par\vspace{3pt}}
  & \parbox[c]{\dimexpr0.120516\textwidth-2\tabcolsep\relax}{\centering\vspace{3pt}\strut 22.58\ensuremath{\pm}4.18\strut\par\vspace{3pt}}
  & \parbox[c]{\dimexpr0.120516\textwidth-2\tabcolsep\relax}{\centering\vspace{3pt}\strut 38.72\ensuremath{\pm}0.53\strut\par\vspace{3pt}}
  & \parbox[c]{\dimexpr0.120516\textwidth-2\tabcolsep\relax}{\centering\vspace{3pt}\strut \textbf{\boldmath 43.52\ensuremath{\pm}1.73}\strut\par\vspace{3pt}}
  & \parbox[c]{\dimexpr0.120516\textwidth-2\tabcolsep\relax}{\centering\vspace{3pt}\strut 38.48\ensuremath{\pm}1.33\strut\par\vspace{3pt}}
  & \parbox[c]{\dimexpr0.082370\textwidth-2\tabcolsep\relax}{\centering\vspace{3pt}\strut 39.18\strut\par\vspace{3pt}} \\
\parbox[c]{\dimexpr0.194534\textwidth-2\tabcolsep\relax}{\centering\vspace{3pt}\strut SPG (ECCV 2024)\strut\par\vspace{3pt}}
  & \parbox[c]{\dimexpr0.120516\textwidth-2\tabcolsep\relax}{\centering\vspace{3pt}\strut 39.12\ensuremath{\pm}3.00\strut\par\vspace{3pt}}
  & \parbox[c]{\dimexpr0.120516\textwidth-2\tabcolsep\relax}{\centering\vspace{3pt}\strut 37.16\ensuremath{\pm}6.81\strut\par\vspace{3pt}}
  & \parbox[c]{\dimexpr0.120516\textwidth-2\tabcolsep\relax}{\centering\vspace{3pt}\strut 24.64\ensuremath{\pm}7.74\strut\par\vspace{3pt}}
  & \parbox[c]{\dimexpr0.120516\textwidth-2\tabcolsep\relax}{\centering\vspace{3pt}\strut 28.50\ensuremath{\pm}3.11\strut\par\vspace{3pt}}
  & \parbox[c]{\dimexpr0.120516\textwidth-2\tabcolsep\relax}{\centering\vspace{3pt}\strut 34.80\ensuremath{\pm}5.53\strut\par\vspace{3pt}}
  & \parbox[c]{\dimexpr0.120516\textwidth-2\tabcolsep\relax}{\centering\vspace{3pt}\strut 32.06\ensuremath{\pm}5.88\strut\par\vspace{3pt}}
  & \parbox[c]{\dimexpr0.082370\textwidth-2\tabcolsep\relax}{\centering\vspace{3pt}\strut 32.71\strut\par\vspace{3pt}} \\
\parbox[c]{\dimexpr0.194534\textwidth-2\tabcolsep\relax}{\centering\vspace{3pt}\strut MMA (CVPR 2024)\strut\par\vspace{3pt}}
  & \parbox[c]{\dimexpr0.120516\textwidth-2\tabcolsep\relax}{\centering\vspace{3pt}\strut 41.68\ensuremath{\pm}0.13\strut\par\vspace{3pt}}
  & \parbox[c]{\dimexpr0.120516\textwidth-2\tabcolsep\relax}{\centering\vspace{3pt}\strut 54.12\ensuremath{\pm}0.29\strut\par\vspace{3pt}}
  & \parbox[c]{\dimexpr0.120516\textwidth-2\tabcolsep\relax}{\centering\vspace{3pt}\strut 13.36\ensuremath{\pm}0.62\strut\par\vspace{3pt}}
  & \parbox[c]{\dimexpr0.120516\textwidth-2\tabcolsep\relax}{\centering\vspace{3pt}\strut 33.20\ensuremath{\pm}0.20\strut\par\vspace{3pt}}
  & \parbox[c]{\dimexpr0.120516\textwidth-2\tabcolsep\relax}{\centering\vspace{3pt}\strut 34.78\ensuremath{\pm}0.22\strut\par\vspace{3pt}}
  & \parbox[c]{\dimexpr0.120516\textwidth-2\tabcolsep\relax}{\centering\vspace{3pt}\strut 28.73\ensuremath{\pm}0.31\strut\par\vspace{3pt}}
  & \parbox[c]{\dimexpr0.082370\textwidth-2\tabcolsep\relax}{\centering\vspace{3pt}\strut 34.31\strut\par\vspace{3pt}} \\
\parbox[c]{\dimexpr0.194534\textwidth-2\tabcolsep\relax}{\centering\vspace{3pt}\strut LwEIB (IJCV 2025)\strut\par\vspace{3pt}}
  & \parbox[c]{\dimexpr0.120516\textwidth-2\tabcolsep\relax}{\centering\vspace{3pt}\strut 41.38\ensuremath{\pm}1.50\strut\par\vspace{3pt}}
  & \parbox[c]{\dimexpr0.120516\textwidth-2\tabcolsep\relax}{\centering\vspace{3pt}\strut 53.68\ensuremath{\pm}1.28\strut\par\vspace{3pt}}
  & \parbox[c]{\dimexpr0.120516\textwidth-2\tabcolsep\relax}{\centering\vspace{3pt}\strut 21.29\ensuremath{\pm}0.53\strut\par\vspace{3pt}}
  & \parbox[c]{\dimexpr0.120516\textwidth-2\tabcolsep\relax}{\centering\vspace{3pt}\strut \textbf{\boldmath 41.81\ensuremath{\pm}0.51}\strut\par\vspace{3pt}}
  & \parbox[c]{\dimexpr0.120516\textwidth-2\tabcolsep\relax}{\centering\vspace{3pt}\strut 42.36\ensuremath{\pm}1.08\strut\par\vspace{3pt}}
  & \parbox[c]{\dimexpr0.120516\textwidth-2\tabcolsep\relax}{\centering\vspace{3pt}\strut 38.81\ensuremath{\pm}1.69\strut\par\vspace{3pt}}
  & \parbox[c]{\dimexpr0.082370\textwidth-2\tabcolsep\relax}{\centering\vspace{3pt}\strut 39.89\strut\par\vspace{3pt}} \\
\parbox[c]{\dimexpr0.194534\textwidth-2\tabcolsep\relax}{\centering\vspace{3pt}\strut SkipT (CVPR 2025)\strut\par\vspace{3pt}}
  & \parbox[c]{\dimexpr0.120516\textwidth-2\tabcolsep\relax}{\centering\vspace{3pt}\strut 44.42\ensuremath{\pm}0.69\strut\par\vspace{3pt}}
  & \parbox[c]{\dimexpr0.120516\textwidth-2\tabcolsep\relax}{\centering\vspace{3pt}\strut 45.04\ensuremath{\pm}1.12\strut\par\vspace{3pt}}
  & \parbox[c]{\dimexpr0.120516\textwidth-2\tabcolsep\relax}{\centering\vspace{3pt}\strut 17.06\ensuremath{\pm}2.21\strut\par\vspace{3pt}}
  & \parbox[c]{\dimexpr0.120516\textwidth-2\tabcolsep\relax}{\centering\vspace{3pt}\strut 36.86\ensuremath{\pm}0.59\strut\par\vspace{3pt}}
  & \parbox[c]{\dimexpr0.120516\textwidth-2\tabcolsep\relax}{\centering\vspace{3pt}\strut 41.48\ensuremath{\pm}0.52\strut\par\vspace{3pt}}
  & \parbox[c]{\dimexpr0.120516\textwidth-2\tabcolsep\relax}{\centering\vspace{3pt}\strut 45.58\ensuremath{\pm}1.35\strut\par\vspace{3pt}}
  & \parbox[c]{\dimexpr0.082370\textwidth-2\tabcolsep\relax}{\centering\vspace{3pt}\strut 38.41\strut\par\vspace{3pt}} \\
\parbox[c]{\dimexpr0.194534\textwidth-2\tabcolsep\relax}{\centering\vspace{3pt}\strut MMRL++ (IJCV 2026)\strut\par\vspace{3pt}}
  & \parbox[c]{\dimexpr0.120516\textwidth-2\tabcolsep\relax}{\centering\vspace{3pt}\strut 46.98\ensuremath{\pm}3.00\strut\par\vspace{3pt}}
  & \parbox[c]{\dimexpr0.120516\textwidth-2\tabcolsep\relax}{\centering\vspace{3pt}\strut 40.84\ensuremath{\pm}5.37\strut\par\vspace{3pt}}
  & \parbox[c]{\dimexpr0.120516\textwidth-2\tabcolsep\relax}{\centering\vspace{3pt}\strut 26.36\ensuremath{\pm}5.39\strut\par\vspace{3pt}}
  & \parbox[c]{\dimexpr0.120516\textwidth-2\tabcolsep\relax}{\centering\vspace{3pt}\strut 36.44\ensuremath{\pm}1.20\strut\par\vspace{3pt}}
  & \parbox[c]{\dimexpr0.120516\textwidth-2\tabcolsep\relax}{\centering\vspace{3pt}\strut 42.60\ensuremath{\pm}3.06\strut\par\vspace{3pt}}
  & \parbox[c]{\dimexpr0.120516\textwidth-2\tabcolsep\relax}{\centering\vspace{3pt}\strut 43.62\ensuremath{\pm}1.22\strut\par\vspace{3pt}}
  & \parbox[c]{\dimexpr0.082370\textwidth-2\tabcolsep\relax}{\centering\vspace{3pt}\strut 39.47\strut\par\vspace{3pt}} \\
\parbox[c]{\dimexpr0.194534\textwidth-2\tabcolsep\relax}{\centering\vspace{3pt}\strut Ours\strut\par\vspace{3pt}}
  & \parbox[c]{\dimexpr0.120516\textwidth-2\tabcolsep\relax}{\centering\vspace{3pt}\strut 45.45\ensuremath{\pm}4.19\strut\par\vspace{3pt}}
  & \parbox[c]{\dimexpr0.120516\textwidth-2\tabcolsep\relax}{\centering\vspace{3pt}\strut \textbf{\boldmath 54.27\ensuremath{\pm}7.53}\strut\par\vspace{3pt}}
  & \parbox[c]{\dimexpr0.120516\textwidth-2\tabcolsep\relax}{\centering\vspace{3pt}\strut \textbf{\boldmath 38.21\ensuremath{\pm}2.29}\strut\par\vspace{3pt}}
  & \parbox[c]{\dimexpr0.120516\textwidth-2\tabcolsep\relax}{\centering\vspace{3pt}\strut 34.94\ensuremath{\pm}1.25\strut\par\vspace{3pt}}
  & \parbox[c]{\dimexpr0.120516\textwidth-2\tabcolsep\relax}{\centering\vspace{3pt}\strut 41.42\ensuremath{\pm}3.10\strut\par\vspace{3pt}}
  & \parbox[c]{\dimexpr0.120516\textwidth-2\tabcolsep\relax}{\centering\vspace{3pt}\strut 43.52\ensuremath{\pm}5.30\strut\par\vspace{3pt}}
  & \parbox[c]{\dimexpr0.082370\textwidth-2\tabcolsep\relax}{\centering\vspace{3pt}\strut \textbf{\boldmath 42.97}\strut\par\vspace{3pt}} \\
\bottomrule[1pt]
\end{tabular*}
\par\vspace{3pt}{\centering\fontsize{10}{11}\selectfont Note: KCDP* reports the original domain generalization results with full source-domain training, included only for reference.\par}
\endgroup
\end{minipage}\par
\addvspace{6pt}

\section*{\textbf{\boldmath S7\quad Replacing Aspect Priors with Generic Descriptions}}

The original ablation on the number of aspects simultaneously changed the number of input features and model capacity, making it difficult to isolate the effect of the specified semantic priors. With the architecture fixed, this experiment examines the added value of the six aspect priors over generic visual descriptions. Specifically, we retain the six branches for facial expression, objects, scenes, human actions, brightness, and colorfulness, together with all auxiliary objectives, and replace only the original aspect descriptions with generic descriptions of texture, contours, composition, viewpoint, repeating patterns, and sharpness. Both the query anchors and the aspect text anchors concatenated downstream are replaced accordingly; all other class texts, attribute priors, and the training budget remain unchanged. Both sets contain 24 descriptions, with matching text token lengths in each slot. The complete descriptions are provided in S7.1.

\subsection*{\textbf{\boldmath S7.1\quad Complete Generic Descriptions}}

All 24 English descriptions are listed below in configuration order, with 4 descriptions per group. The parameter keys of the original six aspects serve only as slot identifiers and are not encoded as text; in this control, each group is defined by its generic visual theme.

\par\addvspace{6pt}
\noindent\begin{minipage}{\textwidth}
\centering
\begingroup
\fontsize{9.5}{9.975}\selectfont
\setlength{\tabcolsep}{3pt}
\renewcommand{\arraystretch}{1.05}
\setlength{\aboverulesep}{0pt}
\setlength{\belowrulesep}{0pt}
{\centering\fontsize{10}{11}\selectfont Table S16\quad Cross-domain accuracy with specified aspect priors and generic descriptions\par}\vspace{4pt}
\begin{tabular*}{\textwidth}{@{\extracolsep{\fill}}*{4}{c}@{}}
\toprule[1pt]
\parbox[c]{\dimexpr0.208768\textwidth-2\tabcolsep\relax}{\centering\vspace{3pt}\strut \textbf{\boldmath Target domain}\strut\par\vspace{3pt}}
  & \parbox[c]{\dimexpr0.265705\textwidth-2\tabcolsep\relax}{\centering\vspace{3pt}\strut \textbf{\boldmath Generic descriptions}\strut\par\vspace{3pt}}
  & \parbox[c]{\dimexpr0.265705\textwidth-2\tabcolsep\relax}{\centering\vspace{3pt}\strut \textbf{\boldmath Original six aspect priors}\strut\par\vspace{3pt}}
  & \parbox[c]{\dimexpr0.259822\textwidth-2\tabcolsep\relax}{\centering\vspace{3pt}\strut \textbf{\boldmath Difference (percentage points)}\strut\par\vspace{3pt}} \\
\midrule[0.5pt]
\parbox[c]{\dimexpr0.208768\textwidth-2\tabcolsep\relax}{\centering\vspace{3pt}\strut Abstract\strut\par\vspace{3pt}}
  & \parbox[c]{\dimexpr0.265705\textwidth-2\tabcolsep\relax}{\centering\vspace{3pt}\strut 37.93\ensuremath{\pm}5.71\strut\par\vspace{3pt}}
  & \parbox[c]{\dimexpr0.265705\textwidth-2\tabcolsep\relax}{\centering\vspace{3pt}\strut \textbf{\boldmath 42.21\ensuremath{\pm}2.85}\strut\par\vspace{3pt}}
  & \parbox[c]{\dimexpr0.259822\textwidth-2\tabcolsep\relax}{\centering\vspace{3pt}\strut +4.29\strut\par\vspace{3pt}} \\
\parbox[c]{\dimexpr0.208768\textwidth-2\tabcolsep\relax}{\centering\vspace{3pt}\strut ArtPhoto\strut\par\vspace{3pt}}
  & \parbox[c]{\dimexpr0.265705\textwidth-2\tabcolsep\relax}{\centering\vspace{3pt}\strut 38.39\ensuremath{\pm}2.59\strut\par\vspace{3pt}}
  & \parbox[c]{\dimexpr0.265705\textwidth-2\tabcolsep\relax}{\centering\vspace{3pt}\strut \textbf{\boldmath 39.83\ensuremath{\pm}2.22}\strut\par\vspace{3pt}}
  & \parbox[c]{\dimexpr0.259822\textwidth-2\tabcolsep\relax}{\centering\vspace{3pt}\strut +1.44\strut\par\vspace{3pt}} \\
\parbox[c]{\dimexpr0.208768\textwidth-2\tabcolsep\relax}{\centering\vspace{3pt}\strut EmotionROI\strut\par\vspace{3pt}}
  & \parbox[c]{\dimexpr0.265705\textwidth-2\tabcolsep\relax}{\centering\vspace{3pt}\strut 53.47\ensuremath{\pm}3.63\strut\par\vspace{3pt}}
  & \parbox[c]{\dimexpr0.265705\textwidth-2\tabcolsep\relax}{\centering\vspace{3pt}\strut \textbf{\boldmath 54.31\ensuremath{\pm}2.96}\strut\par\vspace{3pt}}
  & \parbox[c]{\dimexpr0.259822\textwidth-2\tabcolsep\relax}{\centering\vspace{3pt}\strut +0.84\strut\par\vspace{3pt}} \\
\parbox[c]{\dimexpr0.208768\textwidth-2\tabcolsep\relax}{\centering\vspace{3pt}\strut Emo8\strut\par\vspace{3pt}}
  & \parbox[c]{\dimexpr0.265705\textwidth-2\tabcolsep\relax}{\centering\vspace{3pt}\strut 47.93\ensuremath{\pm}2.36\strut\par\vspace{3pt}}
  & \parbox[c]{\dimexpr0.265705\textwidth-2\tabcolsep\relax}{\centering\vspace{3pt}\strut \textbf{\boldmath 49.00\ensuremath{\pm}3.63}\strut\par\vspace{3pt}}
  & \parbox[c]{\dimexpr0.259822\textwidth-2\tabcolsep\relax}{\centering\vspace{3pt}\strut +1.07\strut\par\vspace{3pt}} \\
\parbox[c]{\dimexpr0.208768\textwidth-2\tabcolsep\relax}{\centering\vspace{3pt}\strut FI\strut\par\vspace{3pt}}
  & \parbox[c]{\dimexpr0.265705\textwidth-2\tabcolsep\relax}{\centering\vspace{3pt}\strut 44.99\ensuremath{\pm}6.05\strut\par\vspace{3pt}}
  & \parbox[c]{\dimexpr0.265705\textwidth-2\tabcolsep\relax}{\centering\vspace{3pt}\strut \textbf{\boldmath 48.48\ensuremath{\pm}6.67}\strut\par\vspace{3pt}}
  & \parbox[c]{\dimexpr0.259822\textwidth-2\tabcolsep\relax}{\centering\vspace{3pt}\strut +3.49\strut\par\vspace{3pt}} \\
\parbox[c]{\dimexpr0.208768\textwidth-2\tabcolsep\relax}{\centering\vspace{3pt}\strut SER30K\strut\par\vspace{3pt}}
  & \parbox[c]{\dimexpr0.265705\textwidth-2\tabcolsep\relax}{\centering\vspace{3pt}\strut 54.28\ensuremath{\pm}7.09\strut\par\vspace{3pt}}
  & \parbox[c]{\dimexpr0.265705\textwidth-2\tabcolsep\relax}{\centering\vspace{3pt}\strut \textbf{\boldmath 60.11\ensuremath{\pm}4.64}\strut\par\vspace{3pt}}
  & \parbox[c]{\dimexpr0.259822\textwidth-2\tabcolsep\relax}{\centering\vspace{3pt}\strut +5.83\strut\par\vspace{3pt}} \\
\parbox[c]{\dimexpr0.208768\textwidth-2\tabcolsep\relax}{\centering\vspace{3pt}\strut \textbf{\boldmath average}\strut\par\vspace{3pt}}
  & \parbox[c]{\dimexpr0.265705\textwidth-2\tabcolsep\relax}{\centering\vspace{3pt}\strut \textbf{\boldmath 46.17}\strut\par\vspace{3pt}}
  & \parbox[c]{\dimexpr0.265705\textwidth-2\tabcolsep\relax}{\centering\vspace{3pt}\strut \textbf{\boldmath 48.99}\strut\par\vspace{3pt}}
  & \parbox[c]{\dimexpr0.259822\textwidth-2\tabcolsep\relax}{\centering\vspace{3pt}\strut \textbf{\boldmath +2.82}\strut\par\vspace{3pt}} \\
\bottomrule[1pt]
\end{tabular*}
\endgroup
\end{minipage}\par
\addvspace{6pt}

Results and analysis. The specified aspect priors achieve higher mean accuracy in all six target domains. The six-domain average rises from 46.1654\% to 48.9899\%, a gain of 2.8245 percentage points; the gains on SER30K and Abstract are 5.8268 and 4.2857 percentage points, respectively. With architectural capacity, the number of fusion inputs, and auxiliary objectives held constant, these results support the additional task-specific value of the specified aspect priors over this set of generic descriptions. The gains cannot be explained solely by an increase in the number of branches or features.

\par\addvspace{6pt}
\noindent\begin{minipage}{\textwidth}
\centering
\begingroup
\fontsize{9.5}{9.975}\selectfont
\setlength{\tabcolsep}{3pt}
\renewcommand{\arraystretch}{1.05}
\setlength{\aboverulesep}{0pt}
\setlength{\belowrulesep}{0pt}
{\centering\fontsize{10}{11}\selectfont Table S15\quad All original English descriptions used in the generic-description replacement experiment\par}\vspace{4pt}
\begin{tabular*}{\textwidth}{@{\extracolsep{\fill}}*{2}{c}@{}}
\toprule[1pt]
\parbox[c]{\dimexpr0.256216\textwidth-2\tabcolsep\relax}{\centering\vspace{3pt}\strut \textbf{\boldmath Slot and generic theme}\strut\par\vspace{3pt}}
  & \parbox[c]{\dimexpr0.743784\textwidth-2\tabcolsep\relax}{\centering\vspace{3pt}\strut \textbf{\boldmath Original description}\strut\par\vspace{3pt}} \\
\midrule[0.5pt]
\parbox[c]{\dimexpr0.256216\textwidth-2\tabcolsep\relax}{\centering\vspace{3pt}\strut Slot 1\\facial\_expression\\Texture and surface details\strut\par\vspace{3pt}}
  & \parbox[c]{\dimexpr0.743784\textwidth-2\tabcolsep\relax}{\centering\vspace{3pt}\strut 1.1\hspace*{0.5em}A textured and intricate visible surface.\\1.2\hspace*{0.5em}A rough surface with visible grain and tiny scratches.\\1.3\hspace*{0.5em}A smooth surface with soft folds and fine wrinkles.\\1.4\hspace*{0.5em}An uneven surface covered in cracks and grooves.\strut\par\vspace{3pt}} \\
\parbox[c]{\dimexpr0.256216\textwidth-2\tabcolsep\relax}{\centering\vspace{3pt}\strut Slot 2\\object\\Geometric contours\strut\par\vspace{3pt}}
  & \parbox[c]{\dimexpr0.743784\textwidth-2\tabcolsep\relax}{\centering\vspace{3pt}\strut 2.1\hspace*{0.5em}The silhouette of geometric forms with sharply defined boundaries.\\2.2\hspace*{0.5em}Straight lines meeting at sharp corners.\\2.3\hspace*{0.5em}Curved outlines and irregular shapes within the picture.\\2.4\hspace*{0.5em}The symmetry of matching forms on both sides.\strut\par\vspace{3pt}} \\
\parbox[c]{\dimexpr0.256216\textwidth-2\tabcolsep\relax}{\centering\vspace{3pt}\strut Slot 3\\scene\\Composition and spatial layout\strut\par\vspace{3pt}}
  & \parbox[c]{\dimexpr0.743784\textwidth-2\tabcolsep\relax}{\centering\vspace{3pt}\strut 3.1\hspace*{0.5em}A composition with large areas of blank space.\\3.2\hspace*{0.5em}A tightly cropped visual composition.\\3.3\hspace*{0.5em}A loosely arranged composition with off center focus.\\3.4\hspace*{0.5em}The visual elements positioned near the frame edges.\strut\par\vspace{3pt}} \\
\parbox[c]{\dimexpr0.256216\textwidth-2\tabcolsep\relax}{\centering\vspace{3pt}\strut Slot 4\\human\_action\\Viewpoint and layering\strut\par\vspace{3pt}}
  & \parbox[c]{\dimexpr0.743784\textwidth-2\tabcolsep\relax}{\centering\vspace{3pt}\strut 4.1\hspace*{0.5em}A photograph taken from a tilted viewpoint.\\4.2\hspace*{0.5em}A close view of partially hidden layers.\\4.3\hspace*{0.5em}A distant view of layered forms.\\4.4\hspace*{0.5em}A top down view with strong perspective distortion.\strut\par\vspace{3pt}} \\
\parbox[c]{\dimexpr0.256216\textwidth-2\tabcolsep\relax}{\centering\vspace{3pt}\strut Slot 5\\brightness\\Repeating patterns\strut\par\vspace{3pt}}
  & \parbox[c]{\dimexpr0.743784\textwidth-2\tabcolsep\relax}{\centering\vspace{3pt}\strut 5.1\hspace*{0.5em}An orderly pattern of repeated visual marks.\\5.2\hspace*{0.5em}Breaks interrupting a regular visual sequence.\\5.3\hspace*{0.5em}A complex design with many recurring motifs.\\5.4\hspace*{0.5em}Stripes forming a continuous repeating visual pattern.\strut\par\vspace{3pt}} \\
\parbox[c]{\dimexpr0.256216\textwidth-2\tabcolsep\relax}{\centering\vspace{3pt}\strut Slot 6\\colorfulness\\Sharpness and image quality\strut\par\vspace{3pt}}
  & \parbox[c]{\dimexpr0.743784\textwidth-2\tabcolsep\relax}{\centering\vspace{3pt}\strut 6.1\hspace*{0.5em}A blurred photograph with indistinct details.\\6.2\hspace*{0.5em}An image with clearly visible digital noise.\\6.3\hspace*{0.5em}A picture with crisp focus and sharp edges.\\6.4\hspace*{0.5em}Fine detail lost in a low resolution picture.\strut\par\vspace{3pt}} \\
\bottomrule[1pt]
\end{tabular*}
\endgroup
\end{minipage}\par
\addvspace{6pt}

\section*{\textbf{\boldmath S8\quad Removing Top-k Auxiliary Losses while Retaining Dense Fusion}}

The full model applies auxiliary supervision to a sparsely aggregated Top-k representation, while its final predictions always use dense fusion of all six experts. Keeping the prediction path unchanged, this experiment tests whether Top-k-related auxiliary training provides additional gains. Specifically, during training, the sparsely aggregated representation of the experts selected by Top-k (k = 2) is used for fusion-level supervised contrastive learning, and selection frequencies are used for load balancing. At prediction time, all six experts are densely fused using global softmax weights. The control sets only amdre\_fused\_supcon\_weight and moe\_balance\_loss\_weight to 0, disabling these two auxiliary objectives. The six experts, router, dense fusion, and all other objectives, including per-aspect contrastive learning, decorrelation, and query residual regularization, are retained.

\par\addvspace{6pt}
\noindent\begin{minipage}{\textwidth}
\centering
\begingroup
\fontsize{9.5}{9.975}\selectfont
\setlength{\tabcolsep}{3pt}
\renewcommand{\arraystretch}{1.05}
\setlength{\aboverulesep}{0pt}
\setlength{\belowrulesep}{0pt}
{\centering\fontsize{10}{11}\selectfont Table S17\quad Ablation of Top-k-related auxiliary objectives with dense fusion retained \par}\vspace{4pt}
\begin{tabular*}{\textwidth}{@{\extracolsep{\fill}}*{4}{c}@{}}
\toprule[1pt]
\parbox[c]{\dimexpr0.208768\textwidth-2\tabcolsep\relax}{\centering\vspace{3pt}\strut \textbf{\boldmath Target domain}\strut\par\vspace{3pt}}
  & \parbox[c]{\dimexpr0.284684\textwidth-2\tabcolsep\relax}{\centering\vspace{3pt}\strut \textbf{\boldmath Both auxiliary objectives removed}\strut\par\vspace{3pt}}
  & \parbox[c]{\dimexpr0.256216\textwidth-2\tabcolsep\relax}{\centering\vspace{3pt}\strut \textbf{\boldmath Full model}\strut\par\vspace{3pt}}
  & \parbox[c]{\dimexpr0.250332\textwidth-2\tabcolsep\relax}{\centering\vspace{3pt}\strut \textbf{\boldmath Difference (percentage points)}\strut\par\vspace{3pt}} \\
\midrule[0.5pt]
\parbox[c]{\dimexpr0.208768\textwidth-2\tabcolsep\relax}{\centering\vspace{3pt}\strut Abstract\strut\par\vspace{3pt}}
  & \parbox[c]{\dimexpr0.284684\textwidth-2\tabcolsep\relax}{\centering\vspace{3pt}\strut 37.43\ensuremath{\pm}6.62\strut\par\vspace{3pt}}
  & \parbox[c]{\dimexpr0.256216\textwidth-2\tabcolsep\relax}{\centering\vspace{3pt}\strut \textbf{\boldmath 42.21\ensuremath{\pm}2.85}\strut\par\vspace{3pt}}
  & \parbox[c]{\dimexpr0.250332\textwidth-2\tabcolsep\relax}{\centering\vspace{3pt}\strut +4.79\strut\par\vspace{3pt}} \\
\parbox[c]{\dimexpr0.208768\textwidth-2\tabcolsep\relax}{\centering\vspace{3pt}\strut ArtPhoto\strut\par\vspace{3pt}}
  & \parbox[c]{\dimexpr0.284684\textwidth-2\tabcolsep\relax}{\centering\vspace{3pt}\strut 39.06\ensuremath{\pm}3.07\strut\par\vspace{3pt}}
  & \parbox[c]{\dimexpr0.256216\textwidth-2\tabcolsep\relax}{\centering\vspace{3pt}\strut \textbf{\boldmath 39.83\ensuremath{\pm}2.22}\strut\par\vspace{3pt}}
  & \parbox[c]{\dimexpr0.250332\textwidth-2\tabcolsep\relax}{\centering\vspace{3pt}\strut +0.77\strut\par\vspace{3pt}} \\
\parbox[c]{\dimexpr0.208768\textwidth-2\tabcolsep\relax}{\centering\vspace{3pt}\strut EmotionROI\strut\par\vspace{3pt}}
  & \parbox[c]{\dimexpr0.284684\textwidth-2\tabcolsep\relax}{\centering\vspace{3pt}\strut 53.57\ensuremath{\pm}3.58\strut\par\vspace{3pt}}
  & \parbox[c]{\dimexpr0.256216\textwidth-2\tabcolsep\relax}{\centering\vspace{3pt}\strut \textbf{\boldmath 54.31\ensuremath{\pm}2.96}\strut\par\vspace{3pt}}
  & \parbox[c]{\dimexpr0.250332\textwidth-2\tabcolsep\relax}{\centering\vspace{3pt}\strut +0.74\strut\par\vspace{3pt}} \\
\parbox[c]{\dimexpr0.208768\textwidth-2\tabcolsep\relax}{\centering\vspace{3pt}\strut Emo8\strut\par\vspace{3pt}}
  & \parbox[c]{\dimexpr0.284684\textwidth-2\tabcolsep\relax}{\centering\vspace{3pt}\strut 48.16\ensuremath{\pm}2.16\strut\par\vspace{3pt}}
  & \parbox[c]{\dimexpr0.256216\textwidth-2\tabcolsep\relax}{\centering\vspace{3pt}\strut \textbf{\boldmath 49.00\ensuremath{\pm}3.63}\strut\par\vspace{3pt}}
  & \parbox[c]{\dimexpr0.250332\textwidth-2\tabcolsep\relax}{\centering\vspace{3pt}\strut +0.84\strut\par\vspace{3pt}} \\
\parbox[c]{\dimexpr0.208768\textwidth-2\tabcolsep\relax}{\centering\vspace{3pt}\strut FI\strut\par\vspace{3pt}}
  & \parbox[c]{\dimexpr0.284684\textwidth-2\tabcolsep\relax}{\centering\vspace{3pt}\strut \textbf{\boldmath 48.85\ensuremath{\pm}8.58}\strut\par\vspace{3pt}}
  & \parbox[c]{\dimexpr0.256216\textwidth-2\tabcolsep\relax}{\centering\vspace{3pt}\strut 48.48\ensuremath{\pm}6.67\strut\par\vspace{3pt}}
  & \parbox[c]{\dimexpr0.250332\textwidth-2\tabcolsep\relax}{\centering\vspace{3pt}\strut -0.37\strut\par\vspace{3pt}} \\
\parbox[c]{\dimexpr0.208768\textwidth-2\tabcolsep\relax}{\centering\vspace{3pt}\strut SER30K\strut\par\vspace{3pt}}
  & \parbox[c]{\dimexpr0.284684\textwidth-2\tabcolsep\relax}{\centering\vspace{3pt}\strut 57.60\ensuremath{\pm}6.34\strut\par\vspace{3pt}}
  & \parbox[c]{\dimexpr0.256216\textwidth-2\tabcolsep\relax}{\centering\vspace{3pt}\strut \textbf{\boldmath 60.11\ensuremath{\pm}4.64}\strut\par\vspace{3pt}}
  & \parbox[c]{\dimexpr0.250332\textwidth-2\tabcolsep\relax}{\centering\vspace{3pt}\strut +2.51\strut\par\vspace{3pt}} \\
\parbox[c]{\dimexpr0.208768\textwidth-2\tabcolsep\relax}{\centering\vspace{3pt}\strut \textbf{\boldmath Six-domain average}\strut\par\vspace{3pt}}
  & \parbox[c]{\dimexpr0.284684\textwidth-2\tabcolsep\relax}{\centering\vspace{3pt}\strut \textbf{\boldmath 47.44}\strut\par\vspace{3pt}}
  & \parbox[c]{\dimexpr0.256216\textwidth-2\tabcolsep\relax}{\centering\vspace{3pt}\strut \textbf{\boldmath 48.99}\strut\par\vspace{3pt}}
  & \parbox[c]{\dimexpr0.250332\textwidth-2\tabcolsep\relax}{\centering\vspace{3pt}\strut \textbf{\boldmath +1.55}\strut\par\vspace{3pt}} \\
\bottomrule[1pt]
\end{tabular*}
\endgroup
\end{minipage}\par
\addvspace{6pt}

Results and analysis. The full model achieves a six-domain average of 48.9899\%, exceeding the ablated model's 47.4439\% by 1.5460 percentage points. Mean accuracy improves in five of the six domains, with gains of 4.7857 and 2.5094 percentage points on Abstract and SER30K, respectively; on FI, the ablated model is slightly higher by 0.3735 percentage points. Because both models use the same dense adaptive prediction path, these results support the additional training value of the two Top-k-related auxiliary objectives, consistent with their motivation of constraining the discriminability of expert combinations and routing allocation.

\section*{\textbf{\boldmath S9\quad Linear Probing across Six Branches and Six Attributes}}

To directly examine the intended attribute information in the six branches, we freeze the main model, extract 512-dimensional visual summaries before concatenation with the fixed text anchors, and train linear probes using the original EmoSet attribute annotations. Attribute supervision is used solely for post hoc diagnosis and neither updates nor selects the main model. We use logistic regression for categorical attributes, per-class binary classification for objects, and ridge regression for continuous attributes. For each attribute, all representations share the same data splits, standardization procedure, and hyperparameter selection rules. Only the training set is used for standardization and fitting; the validation set is used to select the regularization parameter, and the test set is used for scoring. In total, 54 predictors are fitted across the six branches and three reference representations.

\par\addvspace{6pt}
\noindent\begin{minipage}{\textwidth}
\centering
\begingroup
\fontsize{9.5}{9.975}\selectfont
\setlength{\tabcolsep}{3pt}
\renewcommand{\arraystretch}{1.05}
\setlength{\aboverulesep}{0pt}
\setlength{\belowrulesep}{0pt}
{\centering\fontsize{10}{11}\selectfont Table S18\quad Dataset sizes and evaluation metrics for the attribute tasks\par}\vspace{4pt}
\begin{tabular*}{\textwidth}{@{\extracolsep{\fill}}*{5}{c}@{}}
\toprule[1pt]
\parbox[c]{\dimexpr0.313152\textwidth-2\tabcolsep\relax}{\centering\vspace{3pt}\strut \textbf{\boldmath Attribute}\strut\par\vspace{3pt}}
  & \parbox[c]{\dimexpr0.151831\textwidth-2\tabcolsep\relax}{\centering\vspace{3pt}\strut \textbf{\boldmath Training images}\strut\par\vspace{3pt}}
  & \parbox[c]{\dimexpr0.151831\textwidth-2\tabcolsep\relax}{\centering\vspace{3pt}\strut \textbf{\boldmath Validation images}\strut\par\vspace{3pt}}
  & \parbox[c]{\dimexpr0.151831\textwidth-2\tabcolsep\relax}{\centering\vspace{3pt}\strut \textbf{\boldmath Test images}\strut\par\vspace{3pt}}
  & \parbox[c]{\dimexpr0.231355\textwidth-2\tabcolsep\relax}{\centering\vspace{3pt}\strut \textbf{\boldmath Evaluation metric}\strut\par\vspace{3pt}} \\
\midrule[0.5pt]
\parbox[c]{\dimexpr0.313152\textwidth-2\tabcolsep\relax}{\centering\vspace{3pt}\strut Facial expression (4 classes)\strut\par\vspace{3pt}}
  & \parbox[c]{\dimexpr0.151831\textwidth-2\tabcolsep\relax}{\centering\vspace{3pt}\strut 915\strut\par\vspace{3pt}}
  & \parbox[c]{\dimexpr0.151831\textwidth-2\tabcolsep\relax}{\centering\vspace{3pt}\strut 174\strut\par\vspace{3pt}}
  & \parbox[c]{\dimexpr0.151831\textwidth-2\tabcolsep\relax}{\centering\vspace{3pt}\strut 227\strut\par\vspace{3pt}}
  & \parbox[c]{\dimexpr0.231355\textwidth-2\tabcolsep\relax}{\centering\vspace{3pt}\strut Macro-F1\strut\par\vspace{3pt}} \\
\parbox[c]{\dimexpr0.313152\textwidth-2\tabcolsep\relax}{\centering\vspace{3pt}\strut Objects (20 classes)\strut\par\vspace{3pt}}
  & \parbox[c]{\dimexpr0.151831\textwidth-2\tabcolsep\relax}{\centering\vspace{3pt}\strut 5607\strut\par\vspace{3pt}}
  & \parbox[c]{\dimexpr0.151831\textwidth-2\tabcolsep\relax}{\centering\vspace{3pt}\strut 1066\strut\par\vspace{3pt}}
  & \parbox[c]{\dimexpr0.151831\textwidth-2\tabcolsep\relax}{\centering\vspace{3pt}\strut 1515\strut\par\vspace{3pt}}
  & \parbox[c]{\dimexpr0.231355\textwidth-2\tabcolsep\relax}{\centering\vspace{3pt}\strut mAP\strut\par\vspace{3pt}} \\
\parbox[c]{\dimexpr0.313152\textwidth-2\tabcolsep\relax}{\centering\vspace{3pt}\strut Scenes (8 classes)\strut\par\vspace{3pt}}
  & \parbox[c]{\dimexpr0.151831\textwidth-2\tabcolsep\relax}{\centering\vspace{3pt}\strut 1553\strut\par\vspace{3pt}}
  & \parbox[c]{\dimexpr0.151831\textwidth-2\tabcolsep\relax}{\centering\vspace{3pt}\strut 280\strut\par\vspace{3pt}}
  & \parbox[c]{\dimexpr0.151831\textwidth-2\tabcolsep\relax}{\centering\vspace{3pt}\strut 485\strut\par\vspace{3pt}}
  & \parbox[c]{\dimexpr0.231355\textwidth-2\tabcolsep\relax}{\centering\vspace{3pt}\strut Macro-F1\strut\par\vspace{3pt}} \\
\parbox[c]{\dimexpr0.313152\textwidth-2\tabcolsep\relax}{\centering\vspace{3pt}\strut Human actions (6 classes)\strut\par\vspace{3pt}}
  & \parbox[c]{\dimexpr0.151831\textwidth-2\tabcolsep\relax}{\centering\vspace{3pt}\strut 998\strut\par\vspace{3pt}}
  & \parbox[c]{\dimexpr0.151831\textwidth-2\tabcolsep\relax}{\centering\vspace{3pt}\strut 224\strut\par\vspace{3pt}}
  & \parbox[c]{\dimexpr0.151831\textwidth-2\tabcolsep\relax}{\centering\vspace{3pt}\strut 263\strut\par\vspace{3pt}}
  & \parbox[c]{\dimexpr0.231355\textwidth-2\tabcolsep\relax}{\centering\vspace{3pt}\strut Macro-F1\strut\par\vspace{3pt}} \\
\parbox[c]{\dimexpr0.313152\textwidth-2\tabcolsep\relax}{\centering\vspace{3pt}\strut Brightness (8 levels)\strut\par\vspace{3pt}}
  & \parbox[c]{\dimexpr0.151831\textwidth-2\tabcolsep\relax}{\centering\vspace{3pt}\strut 5405\strut\par\vspace{3pt}}
  & \parbox[c]{\dimexpr0.151831\textwidth-2\tabcolsep\relax}{\centering\vspace{3pt}\strut 1091\strut\par\vspace{3pt}}
  & \parbox[c]{\dimexpr0.151831\textwidth-2\tabcolsep\relax}{\centering\vspace{3pt}\strut 1737\strut\par\vspace{3pt}}
  & \parbox[c]{\dimexpr0.231355\textwidth-2\tabcolsep\relax}{\centering\vspace{3pt}\strut Spearman \ensuremath{\rho}\strut\par\vspace{3pt}} \\
\parbox[c]{\dimexpr0.313152\textwidth-2\tabcolsep\relax}{\centering\vspace{3pt}\strut Colorfulness (11 levels)\strut\par\vspace{3pt}}
  & \parbox[c]{\dimexpr0.151831\textwidth-2\tabcolsep\relax}{\centering\vspace{3pt}\strut 3052\strut\par\vspace{3pt}}
  & \parbox[c]{\dimexpr0.151831\textwidth-2\tabcolsep\relax}{\centering\vspace{3pt}\strut 496\strut\par\vspace{3pt}}
  & \parbox[c]{\dimexpr0.151831\textwidth-2\tabcolsep\relax}{\centering\vspace{3pt}\strut 792\strut\par\vspace{3pt}}
  & \parbox[c]{\dimexpr0.231355\textwidth-2\tabcolsep\relax}{\centering\vspace{3pt}\strut Spearman \ensuremath{\rho}\strut\par\vspace{3pt}} \\
\bottomrule[1pt]
\end{tabular*}
\par\vspace{3pt}{\centering\fontsize{10}{11}\selectfont Note: Object prediction is a multilabel task, and mAP is the macro-average of per-class AP. The numbers of brightness and colorfulness levels indicate the numbers of distinct annotation values; both attributes are still evaluated as regression tasks. Higher values are better for all metrics.\par}
\endgroup
\end{minipage}\par
\addvspace{6pt}

\subsection*{\textbf{\boldmath S9.1\quad Probe Results and Analysis}}

\par\addvspace{6pt}
\noindent\begin{minipage}{\textwidth}
\centering
\begingroup
\fontsize{9.5}{9.975}\selectfont
\setlength{\tabcolsep}{3pt}
\renewcommand{\arraystretch}{1.05}
\setlength{\aboverulesep}{0pt}
\setlength{\belowrulesep}{0pt}
{\centering\fontsize{10}{11}\selectfont Table S19\quad Probe rankings across six branches \ensuremath{\times} six attributes and reference representation scores\par}\vspace{4pt}
\begin{tabular*}{\textwidth}{@{\extracolsep{\fill}}*{7}{c}@{}}
\toprule[1pt]
\parbox[c]{\dimexpr0.227747\textwidth-2\tabcolsep\relax}{\centering\vspace{3pt}\strut \textbf{\boldmath Input representation branch}\strut\par\vspace{3pt}}
  & \parbox[c]{\dimexpr0.128677\textwidth-2\tabcolsep\relax}{\centering\vspace{3pt}\strut \textbf{\boldmath Expression}\\\textbf{\boldmath Macro-F1}\strut\par\vspace{3pt}}
  & \parbox[c]{\dimexpr0.128677\textwidth-2\tabcolsep\relax}{\centering\vspace{3pt}\strut \textbf{\boldmath Objects}\\\textbf{\boldmath mAP}\strut\par\vspace{3pt}}
  & \parbox[c]{\dimexpr0.128677\textwidth-2\tabcolsep\relax}{\centering\vspace{3pt}\strut \textbf{\boldmath Scenes}\\\textbf{\boldmath Macro-F1}\strut\par\vspace{3pt}}
  & \parbox[c]{\dimexpr0.128677\textwidth-2\tabcolsep\relax}{\centering\vspace{3pt}\strut \textbf{\boldmath Actions}\\\textbf{\boldmath Macro-F1}\strut\par\vspace{3pt}}
  & \parbox[c]{\dimexpr0.128677\textwidth-2\tabcolsep\relax}{\centering\vspace{3pt}\strut \textbf{\boldmath Brightness}\\\textbf{\boldmath Spearman \ensuremath{\rho}}\strut\par\vspace{3pt}}
  & \parbox[c]{\dimexpr0.128868\textwidth-2\tabcolsep\relax}{\centering\vspace{3pt}\strut \textbf{\boldmath Color richness}\\\textbf{\boldmath Spearman \ensuremath{\rho}}\strut\par\vspace{3pt}} \\
\midrule[0.5pt]
\parbox[c]{\dimexpr0.227747\textwidth-2\tabcolsep\relax}{\centering\vspace{3pt}\strut Facial expression \strut\par\vspace{3pt}}
  & \parbox[c]{\dimexpr0.128677\textwidth-2\tabcolsep\relax}{\centering\vspace{3pt}\strut 3\strut\par\vspace{3pt}}
  & \parbox[c]{\dimexpr0.128677\textwidth-2\tabcolsep\relax}{\centering\vspace{3pt}\strut 4\strut\par\vspace{3pt}}
  & \parbox[c]{\dimexpr0.128677\textwidth-2\tabcolsep\relax}{\centering\vspace{3pt}\strut 3\strut\par\vspace{3pt}}
  & \parbox[c]{\dimexpr0.128677\textwidth-2\tabcolsep\relax}{\centering\vspace{3pt}\strut 1\strut\par\vspace{3pt}}
  & \parbox[c]{\dimexpr0.128677\textwidth-2\tabcolsep\relax}{\centering\vspace{3pt}\strut 4\strut\par\vspace{3pt}}
  & \parbox[c]{\dimexpr0.128868\textwidth-2\tabcolsep\relax}{\centering\vspace{3pt}\strut 4\strut\par\vspace{3pt}} \\
\parbox[c]{\dimexpr0.227747\textwidth-2\tabcolsep\relax}{\centering\vspace{3pt}\strut Object \strut\par\vspace{3pt}}
  & \parbox[c]{\dimexpr0.128677\textwidth-2\tabcolsep\relax}{\centering\vspace{3pt}\strut 2\strut\par\vspace{3pt}}
  & \parbox[c]{\dimexpr0.128677\textwidth-2\tabcolsep\relax}{\centering\vspace{3pt}\strut \textbf{\boldmath 1}\strut\par\vspace{3pt}}
  & \parbox[c]{\dimexpr0.128677\textwidth-2\tabcolsep\relax}{\centering\vspace{3pt}\strut 3\strut\par\vspace{3pt}}
  & \parbox[c]{\dimexpr0.128677\textwidth-2\tabcolsep\relax}{\centering\vspace{3pt}\strut 1\strut\par\vspace{3pt}}
  & \parbox[c]{\dimexpr0.128677\textwidth-2\tabcolsep\relax}{\centering\vspace{3pt}\strut 2\strut\par\vspace{3pt}}
  & \parbox[c]{\dimexpr0.128868\textwidth-2\tabcolsep\relax}{\centering\vspace{3pt}\strut 3\strut\par\vspace{3pt}} \\
\parbox[c]{\dimexpr0.227747\textwidth-2\tabcolsep\relax}{\centering\vspace{3pt}\strut Scene \strut\par\vspace{3pt}}
  & \parbox[c]{\dimexpr0.128677\textwidth-2\tabcolsep\relax}{\centering\vspace{3pt}\strut 3\strut\par\vspace{3pt}}
  & \parbox[c]{\dimexpr0.128677\textwidth-2\tabcolsep\relax}{\centering\vspace{3pt}\strut 2\strut\par\vspace{3pt}}
  & \parbox[c]{\dimexpr0.128677\textwidth-2\tabcolsep\relax}{\centering\vspace{3pt}\strut \textbf{\boldmath 1}\strut\par\vspace{3pt}}
  & \parbox[c]{\dimexpr0.128677\textwidth-2\tabcolsep\relax}{\centering\vspace{3pt}\strut 1\strut\par\vspace{3pt}}
  & \parbox[c]{\dimexpr0.128677\textwidth-2\tabcolsep\relax}{\centering\vspace{3pt}\strut 3\strut\par\vspace{3pt}}
  & \parbox[c]{\dimexpr0.128868\textwidth-2\tabcolsep\relax}{\centering\vspace{3pt}\strut \textbf{\boldmath 1}\strut\par\vspace{3pt}} \\
\parbox[c]{\dimexpr0.227747\textwidth-2\tabcolsep\relax}{\centering\vspace{3pt}\strut Human action \strut\par\vspace{3pt}}
  & \parbox[c]{\dimexpr0.128677\textwidth-2\tabcolsep\relax}{\centering\vspace{3pt}\strut \textbf{\boldmath 1}\strut\par\vspace{3pt}}
  & \parbox[c]{\dimexpr0.128677\textwidth-2\tabcolsep\relax}{\centering\vspace{3pt}\strut 3\strut\par\vspace{3pt}}
  & \parbox[c]{\dimexpr0.128677\textwidth-2\tabcolsep\relax}{\centering\vspace{3pt}\strut 2\strut\par\vspace{3pt}}
  & \parbox[c]{\dimexpr0.128677\textwidth-2\tabcolsep\relax}{\centering\vspace{3pt}\strut 1\strut\par\vspace{3pt}}
  & \parbox[c]{\dimexpr0.128677\textwidth-2\tabcolsep\relax}{\centering\vspace{3pt}\strut 5\strut\par\vspace{3pt}}
  & \parbox[c]{\dimexpr0.128868\textwidth-2\tabcolsep\relax}{\centering\vspace{3pt}\strut 6\strut\par\vspace{3pt}} \\
\parbox[c]{\dimexpr0.227747\textwidth-2\tabcolsep\relax}{\centering\vspace{3pt}\strut Brightness \strut\par\vspace{3pt}}
  & \parbox[c]{\dimexpr0.128677\textwidth-2\tabcolsep\relax}{\centering\vspace{3pt}\strut 3\strut\par\vspace{3pt}}
  & \parbox[c]{\dimexpr0.128677\textwidth-2\tabcolsep\relax}{\centering\vspace{3pt}\strut 5\strut\par\vspace{3pt}}
  & \parbox[c]{\dimexpr0.128677\textwidth-2\tabcolsep\relax}{\centering\vspace{3pt}\strut 6\strut\par\vspace{3pt}}
  & \parbox[c]{\dimexpr0.128677\textwidth-2\tabcolsep\relax}{\centering\vspace{3pt}\strut 1\strut\par\vspace{3pt}}
  & \parbox[c]{\dimexpr0.128677\textwidth-2\tabcolsep\relax}{\centering\vspace{3pt}\strut 6\strut\par\vspace{3pt}}
  & \parbox[c]{\dimexpr0.128868\textwidth-2\tabcolsep\relax}{\centering\vspace{3pt}\strut 2\strut\par\vspace{3pt}} \\
\parbox[c]{\dimexpr0.227747\textwidth-2\tabcolsep\relax}{\centering\vspace{3pt}\strut Colorfulness \strut\par\vspace{3pt}}
  & \parbox[c]{\dimexpr0.128677\textwidth-2\tabcolsep\relax}{\centering\vspace{3pt}\strut 3\strut\par\vspace{3pt}}
  & \parbox[c]{\dimexpr0.128677\textwidth-2\tabcolsep\relax}{\centering\vspace{3pt}\strut 6\strut\par\vspace{3pt}}
  & \parbox[c]{\dimexpr0.128677\textwidth-2\tabcolsep\relax}{\centering\vspace{3pt}\strut 3\strut\par\vspace{3pt}}
  & \parbox[c]{\dimexpr0.128677\textwidth-2\tabcolsep\relax}{\centering\vspace{3pt}\strut 1\strut\par\vspace{3pt}}
  & \parbox[c]{\dimexpr0.128677\textwidth-2\tabcolsep\relax}{\centering\vspace{3pt}\strut \textbf{\boldmath 1}\strut\par\vspace{3pt}}
  & \parbox[c]{\dimexpr0.128868\textwidth-2\tabcolsep\relax}{\centering\vspace{3pt}\strut 5\strut\par\vspace{3pt}} \\
\parbox[c]{\dimexpr0.227747\textwidth-2\tabcolsep\relax}{\centering\vspace{3pt}\strut CLIP global representation\strut\par\vspace{3pt}}
  & \parbox[c]{\dimexpr0.128677\textwidth-2\tabcolsep\relax}{\centering\vspace{3pt}\strut 0.7749\strut\par\vspace{3pt}}
  & \parbox[c]{\dimexpr0.128677\textwidth-2\tabcolsep\relax}{\centering\vspace{3pt}\strut 0.5094\strut\par\vspace{3pt}}
  & \parbox[c]{\dimexpr0.128677\textwidth-2\tabcolsep\relax}{\centering\vspace{3pt}\strut 0.9169\strut\par\vspace{3pt}}
  & \parbox[c]{\dimexpr0.128677\textwidth-2\tabcolsep\relax}{\centering\vspace{3pt}\strut 0.9039\strut\par\vspace{3pt}}
  & \parbox[c]{\dimexpr0.128677\textwidth-2\tabcolsep\relax}{\centering\vspace{3pt}\strut 0.8525\strut\par\vspace{3pt}}
  & \parbox[c]{\dimexpr0.128868\textwidth-2\tabcolsep\relax}{\centering\vspace{3pt}\strut 0.9242\strut\par\vspace{3pt}} \\
\parbox[c]{\dimexpr0.227747\textwidth-2\tabcolsep\relax}{\centering\vspace{3pt}\strut Model global representation\strut\par\vspace{3pt}}
  & \parbox[c]{\dimexpr0.128677\textwidth-2\tabcolsep\relax}{\centering\vspace{3pt}\strut 0.7935\strut\par\vspace{3pt}}
  & \parbox[c]{\dimexpr0.128677\textwidth-2\tabcolsep\relax}{\centering\vspace{3pt}\strut 0.5055\strut\par\vspace{3pt}}
  & \parbox[c]{\dimexpr0.128677\textwidth-2\tabcolsep\relax}{\centering\vspace{3pt}\strut 0.9173\strut\par\vspace{3pt}}
  & \parbox[c]{\dimexpr0.128677\textwidth-2\tabcolsep\relax}{\centering\vspace{3pt}\strut 0.9217\strut\par\vspace{3pt}}
  & \parbox[c]{\dimexpr0.128677\textwidth-2\tabcolsep\relax}{\centering\vspace{3pt}\strut 0.8571\strut\par\vspace{3pt}}
  & \parbox[c]{\dimexpr0.128868\textwidth-2\tabcolsep\relax}{\centering\vspace{3pt}\strut 0.9261\strut\par\vspace{3pt}} \\
\parbox[c]{\dimexpr0.227747\textwidth-2\tabcolsep\relax}{\centering\vspace{3pt}\strut Emotion-label reference\strut\par\vspace{3pt}}
  & \parbox[c]{\dimexpr0.128677\textwidth-2\tabcolsep\relax}{\centering\vspace{3pt}\strut 0.7801\strut\par\vspace{3pt}}
  & \parbox[c]{\dimexpr0.128677\textwidth-2\tabcolsep\relax}{\centering\vspace{3pt}\strut 0.1296\strut\par\vspace{3pt}}
  & \parbox[c]{\dimexpr0.128677\textwidth-2\tabcolsep\relax}{\centering\vspace{3pt}\strut 0.4348\strut\par\vspace{3pt}}
  & \parbox[c]{\dimexpr0.128677\textwidth-2\tabcolsep\relax}{\centering\vspace{3pt}\strut 0.5614\strut\par\vspace{3pt}}
  & \parbox[c]{\dimexpr0.128677\textwidth-2\tabcolsep\relax}{\centering\vspace{3pt}\strut 0.3228\strut\par\vspace{3pt}}
  & \parbox[c]{\dimexpr0.128868\textwidth-2\tabcolsep\relax}{\centering\vspace{3pt}\strut 0.3758\strut\par\vspace{3pt}} \\
\bottomrule[1pt]
\end{tabular*}
\par\vspace{3pt}{\centering\fontsize{10}{11}\selectfont Note: The first six rows report rankings. Bold indicates first place. The last three rows report raw scores; the emotion-label reference uses one-hot encodings of the eight class labels.\par}
\endgroup
\end{minipage}\par
\addvspace{6pt}

The scene branch achieves a Macro-F1 of 0.9086, with F1 scores for all eight classes ranging from 0.8000--0.9895; the correlation coefficients for brightness and colorfulness are 0.8476 and 0.8349, respectively. Of particular interest, the object and scene branches, as well as the action attribute, attain the top ranks on their corresponding tasks. Except for facial expression, all five corresponding branches outperform the emotion-label reference, supporting the retention of the intended attributes and visual information beyond the predictive capacity of that reference.

\section*{\textbf{\boldmath S10\quad Quantitative Validation of Target-Domain Fisher Ratios}}

To examine the geometry of emotion classes after representation enhancement, we compare frozen CLIP, the baseline model, and the full model on the same images used for analysis. We compute target-domain Fisher ratios using 512-dimensional features, L2-normalized per image, under a unified six-class label scheme. Labels are used only for post hoc statistics and do not participate in model updates or weight selection.

The Fisher ratio is the ratio of between-class scatter to within-class scatter. Between-class scatter is the mean squared deviation of the six class centroids from their macro-average centroid. Within-class scatter is computed by first averaging the squared deviations of samples from their own class centroid within each class, and then averaging equally across the six classes:

\[
F =\frac{\operatorname{tr}({S}_{B})}{\operatorname{tr}({S}_{W})}
\]

A higher ratio indicates greater between-class differences relative to within-class variation. For each seed, we first average equally across the six domains, then compute the mean and sample standard deviation across seeds 42-46. Frozen CLIP serves as a single deterministic reference.

\par\addvspace{6pt}
\noindent\begin{minipage}{\textwidth}
\centering
\begingroup
\fontsize{9.5}{9.975}\selectfont
\setlength{\tabcolsep}{3pt}
\renewcommand{\arraystretch}{1.05}
\setlength{\aboverulesep}{0pt}
\setlength{\belowrulesep}{0pt}
{\centering\fontsize{10}{11}\selectfont Table S20\quad Fisher ratios in six target domains (mean \ensuremath{\pm} standard deviation; higher is better)\par}\vspace{4pt}
\begin{tabular*}{\textwidth}{@{\extracolsep{\fill}}*{4}{c}@{}}
\toprule[1pt]
\parbox[c]{\dimexpr0.265705\textwidth-2\tabcolsep\relax}{\centering\vspace{3pt}\strut \textbf{\boldmath Target domain }\strut\par\vspace{3pt}}
  & \parbox[c]{\dimexpr0.170810\textwidth-2\tabcolsep\relax}{\centering\vspace{3pt}\strut \textbf{\boldmath Frozen CLIP}\strut\par\vspace{3pt}}
  & \parbox[c]{\dimexpr0.281837\textwidth-2\tabcolsep\relax}{\centering\vspace{3pt}\strut \textbf{\boldmath Closed-set OSLoPrompt}\strut\par\vspace{3pt}}
  & \parbox[c]{\dimexpr0.281648\textwidth-2\tabcolsep\relax}{\centering\vspace{3pt}\strut \textbf{\boldmath Full model}\strut\par\vspace{3pt}} \\
\midrule[0.5pt]
\parbox[c]{\dimexpr0.265705\textwidth-2\tabcolsep\relax}{\centering\vspace{3pt}\strut EmotionROI\makebox[1em][c]{(}1200\makebox[1em][c]{)}\strut\par\vspace{3pt}}
  & \parbox[c]{\dimexpr0.170810\textwidth-2\tabcolsep\relax}{\centering\vspace{3pt}\strut 0.09649\strut\par\vspace{3pt}}
  & \parbox[c]{\dimexpr0.281837\textwidth-2\tabcolsep\relax}{\centering\vspace{3pt}\strut 0.09545\ensuremath{\pm}0.00318\strut\par\vspace{3pt}}
  & \parbox[c]{\dimexpr0.281648\textwidth-2\tabcolsep\relax}{\centering\vspace{3pt}\strut 0.10637\ensuremath{\pm}0.00568\strut\par\vspace{3pt}} \\
\parbox[c]{\dimexpr0.265705\textwidth-2\tabcolsep\relax}{\centering\vspace{3pt}\strut SER30K\makebox[1em][c]{(}1007\makebox[1em][c]{)}\strut\par\vspace{3pt}}
  & \parbox[c]{\dimexpr0.170810\textwidth-2\tabcolsep\relax}{\centering\vspace{3pt}\strut 0.05148\strut\par\vspace{3pt}}
  & \parbox[c]{\dimexpr0.281837\textwidth-2\tabcolsep\relax}{\centering\vspace{3pt}\strut 0.04967\ensuremath{\pm}0.00196\strut\par\vspace{3pt}}
  & \parbox[c]{\dimexpr0.281648\textwidth-2\tabcolsep\relax}{\centering\vspace{3pt}\strut 0.05409\ensuremath{\pm}0.00790\strut\par\vspace{3pt}} \\
\parbox[c]{\dimexpr0.265705\textwidth-2\tabcolsep\relax}{\centering\vspace{3pt}\strut Abstract\makebox[1em][c]{(}280\makebox[1em][c]{)}\strut\par\vspace{3pt}}
  & \parbox[c]{\dimexpr0.170810\textwidth-2\tabcolsep\relax}{\centering\vspace{3pt}\strut 0.07036\strut\par\vspace{3pt}}
  & \parbox[c]{\dimexpr0.281837\textwidth-2\tabcolsep\relax}{\centering\vspace{3pt}\strut 0.07442\ensuremath{\pm}0.00498\strut\par\vspace{3pt}}
  & \parbox[c]{\dimexpr0.281648\textwidth-2\tabcolsep\relax}{\centering\vspace{3pt}\strut 0.07763\ensuremath{\pm}0.00739\strut\par\vspace{3pt}} \\
\parbox[c]{\dimexpr0.265705\textwidth-2\tabcolsep\relax}{\centering\vspace{3pt}\strut ArtPhoto\makebox[1em][c]{(}799\makebox[1em][c]{)}\strut\par\vspace{3pt}}
  & \parbox[c]{\dimexpr0.170810\textwidth-2\tabcolsep\relax}{\centering\vspace{3pt}\strut 0.06034\strut\par\vspace{3pt}}
  & \parbox[c]{\dimexpr0.281837\textwidth-2\tabcolsep\relax}{\centering\vspace{3pt}\strut 0.06234\ensuremath{\pm}0.00274\strut\par\vspace{3pt}}
  & \parbox[c]{\dimexpr0.281648\textwidth-2\tabcolsep\relax}{\centering\vspace{3pt}\strut 0.06662\ensuremath{\pm}0.00422\strut\par\vspace{3pt}} \\
\parbox[c]{\dimexpr0.265705\textwidth-2\tabcolsep\relax}{\centering\vspace{3pt}\strut Emo8\makebox[1em][c]{(}868\makebox[1em][c]{)}\strut\par\vspace{3pt}}
  & \parbox[c]{\dimexpr0.170810\textwidth-2\tabcolsep\relax}{\centering\vspace{3pt}\strut 0.06589\strut\par\vspace{3pt}}
  & \parbox[c]{\dimexpr0.281837\textwidth-2\tabcolsep\relax}{\centering\vspace{3pt}\strut 0.06693\ensuremath{\pm}0.00105\strut\par\vspace{3pt}}
  & \parbox[c]{\dimexpr0.281648\textwidth-2\tabcolsep\relax}{\centering\vspace{3pt}\strut 0.07042\ensuremath{\pm}0.00659\strut\par\vspace{3pt}} \\
\parbox[c]{\dimexpr0.265705\textwidth-2\tabcolsep\relax}{\centering\vspace{3pt}\strut FI\makebox[1em][c]{(}1200\makebox[1em][c]{)}\strut\par\vspace{3pt}}
  & \parbox[c]{\dimexpr0.170810\textwidth-2\tabcolsep\relax}{\centering\vspace{3pt}\strut 0.06674\strut\par\vspace{3pt}}
  & \parbox[c]{\dimexpr0.281837\textwidth-2\tabcolsep\relax}{\centering\vspace{3pt}\strut 0.06766\ensuremath{\pm}0.00199\strut\par\vspace{3pt}}
  & \parbox[c]{\dimexpr0.281648\textwidth-2\tabcolsep\relax}{\centering\vspace{3pt}\strut 0.07182\ensuremath{\pm}0.00400\strut\par\vspace{3pt}} \\
\parbox[c]{\dimexpr0.265705\textwidth-2\tabcolsep\relax}{\centering\vspace{3pt}\strut \textbf{\boldmath average}\strut\par\vspace{3pt}}
  & \parbox[c]{\dimexpr0.170810\textwidth-2\tabcolsep\relax}{\centering\vspace{3pt}\strut \textbf{\boldmath 0.06855}\strut\par\vspace{3pt}}
  & \parbox[c]{\dimexpr0.281837\textwidth-2\tabcolsep\relax}{\centering\vspace{3pt}\strut \textbf{\boldmath 0.06941\ensuremath{\pm}0.00061}\strut\par\vspace{3pt}}
  & \parbox[c]{\dimexpr0.281648\textwidth-2\tabcolsep\relax}{\centering\vspace{3pt}\strut \textbf{\boldmath 0.07449\ensuremath{\pm}0.00488}\strut\par\vspace{3pt}} \\
\bottomrule[1pt]
\end{tabular*}
\endgroup
\end{minipage}\par
\addvspace{6pt}

\subsection*{\textbf{\boldmath S10.1\quad Results and Analysis}}

The full model has higher mean Fisher ratios than frozen CLIP and the closed-set baseline in all six domains. The six-domain average increases from 0.06941 to 0.07449, a relative improvement of approximately7.32\%; the six-domain average difference is positive for all five seeds. This consistent direction of the mean trends provides supplementary evidence of an improvement in the relative geometric separability of emotion classes.

\endgroup

\end{document}